\documentclass{article}
\usepackage{microtype}
\usepackage[T1]{fontenc}
\usepackage{titletoc}
\usepackage{hyperref}

\let\origaddcontentsline\addcontentsline  %
\usepackage[preprint]{icml2026}
\let\addcontentsline\origaddcontentsline
\usepackage{amsmath,amssymb,amsthm,mathtools}
\usepackage{thm-restate}  %
\usepackage{graphicx}
\usepackage{booktabs}
\usepackage{enumitem}
\usepackage{xcolor}
\usepackage{tikz}
\usetikzlibrary{arrows.meta,calc,positioning,decorations.pathreplacing,bending}
\usepackage[outline]{contour}
\contourlength{0.8pt}
\graphicspath{{fig/}}

\usepackage{etoolbox}

\definecolor{pos}{RGB}{0,114,178}
\definecolor{neg}{RGB}{230,159,0}
\definecolor{tokgreen}{RGB}{0,158,115}%
\definecolor{odered}{rgb}{0.8,0,0}%

\newtheorem{theorem}{Theorem}
\newtheorem{proposition}{Proposition}
\newtheorem{corollary}{Corollary}
\newtheorem{lemma}{Lemma}[section]
\newtheorem{lit}{Theorem}[section]
\makeatletter\@namedef{theHlemma}{\theHsection.\arabic{lemma}}\@namedef{theHlit}{\theHsection.\arabic{lit}}\makeatother
\newtheorem*{thmoderestated}{Theorem~\ref*{thm:ode}}
\newenvironment{litlemma}{\begin{lemma}}{\end{lemma}}
\newenvironment{litcorollary}{\begin{corollary}}{\end{corollary}}
\theoremstyle{definition}
\newtheorem{assumption}{Assumption}
\newtheorem{definition}{Definition}
\newtheorem{remark}{Remark}

\makeatletter
\appto\th@plain{\thm@notefont{\bfseries\upshape}}
\appto\th@definition{\thm@notefont{\bfseries\upshape}}
\newcommand{\tolimit}[1]{\ext@arrow 0000\rightarrowfill@{#1}{}}
\newif\if@appendixtoc
\let\thmhead@notoc\thmhead
\renewcommand{\thmhead}[3]{\thmhead@notoc{#1}{#2}{#3}%
  \if@appendixtoc\ifstrequal{#1}{Remark}{}{\ifstrequal{#1}{Definition}{}{%
    \addcontentsline{toc}{subsubsection}{#1~#2\@ifnotempty{#3}{ (#3)}}}}\fi}
\makeatother
\titlecontents{subsubsection}[5.5em]{\small}{}{}{\titlerule*[0.6pc]{.}\contentspage}
\newenvironment{proofof}{\par\pushQED{\qed}\normalfont\ignorespaces}{\popQED\par}

\newcommand{\R}{\mathbb{R}}
\newcommand{\N}{\mathbb{N}^\star}
\newcommand{\Reals}{\mathbb{R}}
\newcommand{\E}{\mathbb{E}}
\renewcommand{\P}{\mathbb{P}}
\newcommand{\bs}{\mathbf{s}}
\newcommand{\bS}{\mathbf{S}}
\newcommand{\be}{\mathbf{e}}
\newcommand{\bw}{\mathbf{w}}
\newcommand{\bh}{\mathbf{h}}
\newcommand{\bv}{\mathbf{v}}
\newcommand{\br}{\mathbf{r}}

\newcommand{\bz}{\mathbf{z}}
\newcommand{\bu}{\mathbf{u}}
\newcommand{\bp}{\mathbf{p}}
\newcommand{\bQ}{\mathbf{Q}}
\newcommand{\bW}{\mathbf{W}}
\newcommand{\bK}{\mathbf{K}}
\newcommand{\bF}{\mathbf{F}}
\newcommand{\bJ}{\mathbf{J}}

\newcommand{\bU}{\mathbf{U}}
\newcommand{\bZ}{\mathbf{Z}}
\newcommand{\bB}{\mathbf{B}}
\newcommand{\bI}{\mathbf{I}}
\newcommand{\bD}{\mathbf{D}}
\newcommand{\bd}{\mathbf{d}}
\newcommand{\bx}{\mathbf{x}}
\newcommand{\bM}{\mathbf{M}}
\newcommand{\bY}{\mathbf{Y}}

\newcommand{\bpi}{\boldsymbol{\pi}}
\newcommand{\bbeta}{\boldsymbol{\beta}}

\newcommand{\btheta}{\boldsymbol{\theta}}

\newcommand{\bxi}{\boldsymbol{\xi}}
\newcommand{\bone}{\mathbf{1}}
\newcommand{\Dl}{\Delta}
\newcommand{\T}{\mathcal{T}}
\newcommand{\Eq}{\mathcal{E}}
\newcommand{\F}{\mathcal{F}}
\newcommand{\softmax}{\sigma}

\newcommand{\defeq}{\vcentcolon=}

\icmltitlerunning{Activation Steering and the Dynamics of Language Model Sampling}

\begin{document}
\twocolumn[
\icmltitle{Activation Steering and the Dynamics of Language Model Sampling}
\begin{icmlauthorlist}
\icmlauthor{Magamed Taimeskhanov}{wue}
\icmlauthor{Damien Garreau}{wue}
\end{icmlauthorlist}
\icmlaffiliation{wue}{University of W\"urzburg, Center for Artificial Intelligence and Data Science}
\icmlcorrespondingauthor{Magamed Taimeskhanov}{magamed.taimeskhanov@uni-wuerzburg.de}
\icmlkeywords{large language models, sampling, dynamical systems, steering, theory}
\vskip 0.3in
]
\printAffiliationsAndNotice{}

\begin{abstract}
Activation steering modifies a language model's residual stream at inference time to promote a target behavior.
A common approach identifies a steering direction from the difference between the latent-space means of contrastive examples, then adds a scaled version of this direction to the residual stream during generation. 
In this paper, we propose the first theoretical analysis of how steering changes generated text. 
Representing a sampled document by its empirical token-frequency vector, we show that its evolution is well-approximated by a deterministic Ordinary Differential Equation (ODE). 
For a one-layer transformer without positional encoding, we derive the ODE explicitly and provide a non-asymptotic bound on the approximation error. 
We show that the ODE equilibria characterize the limiting token frequencies as the document length grows, and describe how these equilibria change with steering strength. 
Our analysis explains how large steering strength always degrades the quality of sampled text in the limit. 
Depending on the steering direction, we nevertheless show the existence of a critical threshold, the effective strength, above which the generated text exhibits the target behavior. 
We validate these predictions on a one-layer GPT-like model. 
\end{abstract}

\section{Introduction}

\begin{figure}[t]
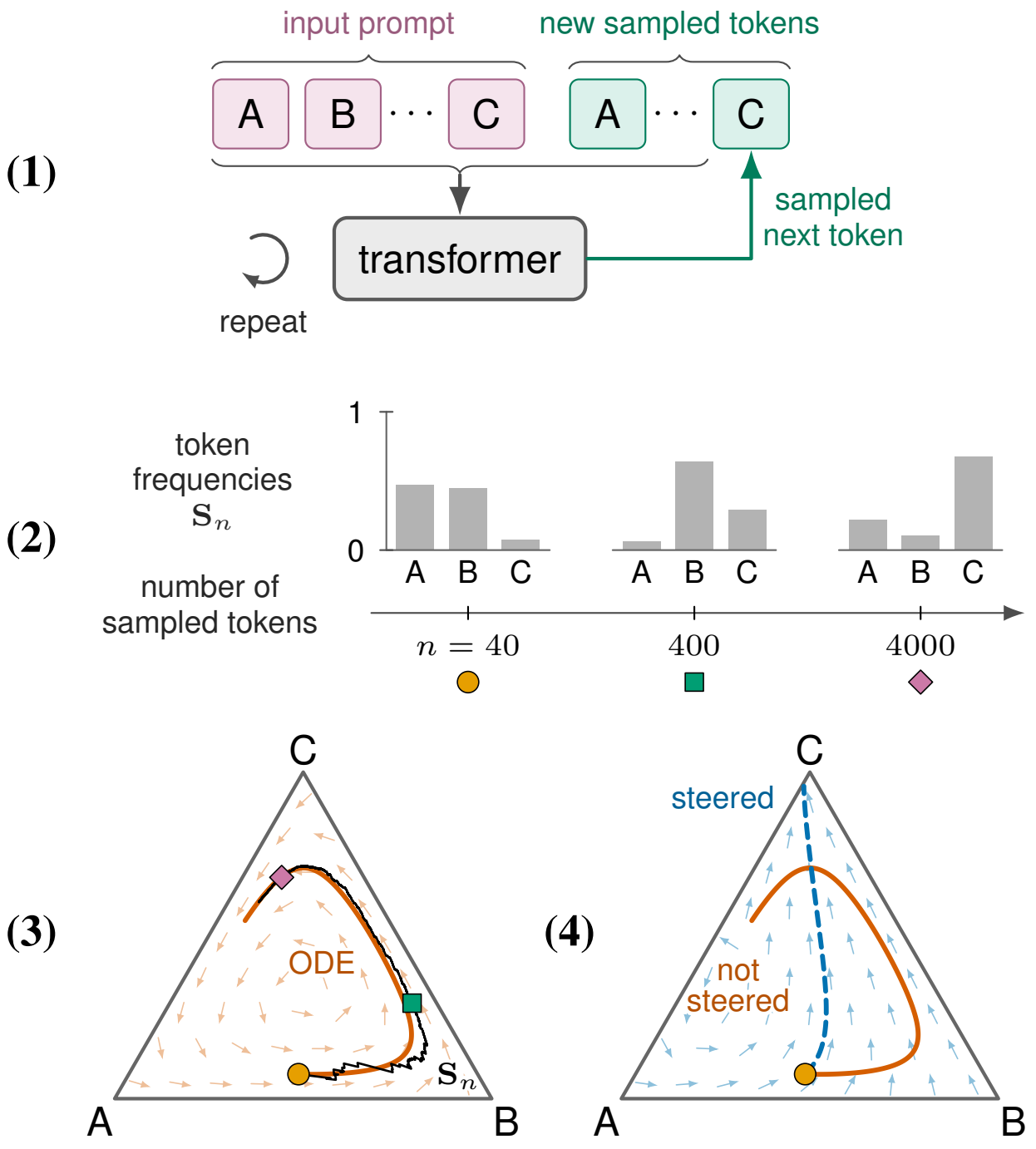

\centering
\providecommand{\figdata}{fig/data}
\definecolor{taggreen}{RGB}{0,158,115}\definecolor{tagpurple}{RGB}{204,121,167}\definecolor{vermillion}{RGB}{213,94,0}%
\definecolor{figprompt}{RGB}{204,121,167}\definecolor{figsampled}{RGB}{0,158,115}%
\input{\figdata/fig1_bars.tex}
\ifdefined\figpanelA\else\newsavebox{\figpanelA}\newsavebox{\figpanelB}\newsavebox{\figpanelC}\newsavebox{\figpanelD}\fi
\tikzset{fig1/.style={font=\sffamily\footnotesize, >=Latex, line cap=round, line join=round},
  tok/.style={draw=black!60, rounded corners=2pt, minimum width=6mm, minimum height=5.5mm, inner sep=1pt},
  tokprompt/.style={tok, draw=figprompt!80!black, fill=figprompt!20},
  tokgen/.style={tok, draw=figsampled!80!black, fill=figsampled!14},
  model/.style={draw=black!65, fill=black!8, thick, rounded corners=3pt, minimum width=20mm, minimum height=6.5mm},
  brace/.style={decorate, decoration={brace, amplitude=3pt}, black!70},
  note/.style={font=\sffamily\scriptsize, text=black!85, align=center},
  field/.style={line width=0.3pt, -{Latex[length=0.8mm, width=0.6mm]}},  %
  fieldode/.style={vermillion!40},  %
  fieldsteered/.style={pos!45},  %
  tag/.style={draw=black, line width=0.3pt, inner sep=0pt},  %
  tagfirst/.style={tag, circle, fill=neg, minimum size=1.7mm},  %
  tagsecond/.style={tag, fill=taggreen, minimum size=1.45mm},  %
  tagthird/.style={tag, fill=tagpurple, minimum size=1.35mm, rotate=45},  %
  panel/.style={anchor=east, font=\bfseries, inner sep=1pt}}
\sbox{\figpanelA}{%
\begin{tikzpicture}[fig1]
\node[tokprompt] (p1) at (0, 0) {A};
\node[tokprompt, right=1.2mm of p1] (p2) {B};
\node[right=0.4mm of p2, inner sep=0pt] (d1) {$\cdots$};
\node[tokprompt, right=0.4mm of d1] (p3) {C};
\node[tokgen, right=3.5mm of p3] (g1) {A};
\node[right=0.4mm of g1, inner sep=0pt] (d2) {$\cdots$};
\node[tokgen, right=0.4mm of d2] (g2) {C};
\draw[brace] ([yshift=0.8mm]p1.north west) -- ([yshift=0.8mm]p3.north east)
  node[midway, above=3pt, note, text=figprompt!75!black] {input prompt};
\draw[brace] ([yshift=0.8mm]g1.north west) -- ([yshift=0.8mm]g2.north east)
  node[midway, above=3pt, note, text=figsampled!75!black] {new sampled tokens};
\draw[brace, decoration={brace, amplitude=3pt, mirror}] ($(p1.south west)+(0,-0.8mm)$) -- ($(d2.east |- p1.south west)+(0,-0.8mm)$)
  coordinate[midway] (bm);
\node[model, below=4.5mm of bm] (tr) {transformer};
\draw[->, thick, black!70] ([yshift=-3.5pt]bm) -- (tr.north);
\draw[->, thick, draw=figsampled!80!black] (tr.east) -| (g2.south);
\node[note, text=figsampled!75!black, anchor=west, inner sep=1pt] at ($(g2.south)!0.5!(g2.south |- tr.east)+(0.05,-0.1)$) {sampled \\ next token};
\coordinate (lc) at ([xshift=-5.5mm]tr.west);
\draw[thick, black!70, -{Latex[length=1.5mm, bend]}] ([shift={(120:1.9mm)}]lc) arc (120:-150:1.9mm);
\node[note, anchor=north] at ([yshift=-2.9mm]lc) {repeat};
\end{tikzpicture}%
}
\sbox{\figpanelB}{%
\begin{tikzpicture}[fig1]
\node[note, anchor=east, align=center] at (1.3, -1.1) {token\\frequencies\\$\bS_n$};
\foreach \g/\a/\b/\c in \barlist {
  \begin{scope}[shift={(1.8*\g+2.0, -1.65)}]
    \foreach \i/\h/\lab in {0/\a/A, 1/\b/B, 2/\c/C} {
      \fill[black!30] ({0.42*\i}, 0) rectangle ({0.42*\i+0.3}, {1.1*\h});
      \node[font=\sffamily\scriptsize] at ({0.42*\i+0.15}, -0.17) {\lab};
    }
    \draw[black!60] (-0.08, 0) -- (1.22, 0);
  \end{scope}
}
\begin{scope}[shift={(2.0, -1.65)}]  %
  \draw[black!60] (-0.08, 0) -- (-0.08, 1.1);
  \foreach \y/\lab in {0/0, 1.1/1} {
    \draw[black!70] (-0.03, \y) -- (-0.13, \y) node[left=0pt, note, text=black] {\lab};
  }
\end{scope}
\draw[->, black!70] (1.8, -2.15) -- (7.0, -2.15);
\foreach \g/\lab in \ticklist {  %
  \draw[black] ({1.8*\g+2.57}, -2.1) -- ({1.8*\g+2.57}, -2.2) node[below=0pt, note, text=black] {\lab};
}
\node[note, anchor=east, align=center] at (1.5, -2.1) {number of\\sampled tokens};
\node[tagfirst] at (2.57, -2.70) {}; \node[tagsecond] at (4.37, -2.70) {}; \node[tagthird] at (6.17, -2.70) {};  %
\end{tikzpicture}%
}
\sbox{\figpanelC}{%
\begin{tikzpicture}[fig1, scale=3.0]
\draw[black!60, thick] (0,0) -- (1,0) -- (0.5, 0.8660) -- cycle;
\node[anchor=north east, inner sep=1pt] at (0.01,-0.01) {A};
\node[anchor=north west, inner sep=1pt] at (0.99,-0.01) {B};
\node[anchor=south, inner sep=1.5pt] at (0.5, 0.8660) {C};
\input{\figdata/fig1_coords.tex}
\begin{scope}[fieldode]\input{\figdata/fig1_field.tex}\end{scope}  %
\draw[draw=vermillion, line width=1.1pt] plot file {\figdata/fig1_ode.dat};
\draw[black, line width=0.5pt] plot file {\figdata/fig1_sample.dat};
\node[note, text=vermillion!85!black, inner sep=1pt] at (0.55, 0.36) {\contour{white}{ODE}};
\node[note, text=black, anchor=west, inner sep=1pt] at (0.84, 0.06) {\contour{white}{$\bS_n$}};
\node[tagfirst] at (prompt) {}; \node[tagsecond] at (second) {}; \node[tagthird] at (third) {};  %
\end{tikzpicture}%
}
\sbox{\figpanelD}{%
\begin{tikzpicture}[fig1, scale=3.0]
\draw[black!60, thick] (0,0) -- (1,0) -- (0.5, 0.8660) -- cycle;
\node[anchor=north east, inner sep=1pt] at (0.01,-0.01) {A};
\node[anchor=north west, inner sep=1pt] at (0.99,-0.01) {B};
\node[anchor=south, inner sep=1.5pt] at (0.5, 0.8660) {C};
\input{\figdata/fig1_coords.tex}
\begin{scope}[fieldsteered]\input{\figdata/fig1_field_steered.tex}\end{scope}  %
\draw[draw=vermillion, line width=1.1pt] plot file {\figdata/fig1_ode.dat};
\draw[draw=pos, line width=1.1pt, densely dashed] plot file {\figdata/fig1_ode_steered.dat};
\node[note, text=vermillion!85!black, inner sep=1pt] at (0.31, 0.30) {\contour{white}{not}\\[-1pt]\contour{white}{steered}};
\node[note, text=pos!85!black, anchor=east, inner sep=1pt] at (0.42, 0.80) {steered};
\node[tagfirst] at (prompt) {};  %
\end{tikzpicture}%
}
\begin{tikzpicture}[fig1, node distance=2.5mm]
\node[inner sep=0pt] (A) {\usebox{\figpanelA}};
\node[inner sep=0pt, below=of A] (B) {\usebox{\figpanelB}};
\node[inner sep=0pt, anchor=north east] (C) at ([shift={(-2.5mm,-2.5mm)}]B.south) {\usebox{\figpanelC}};
\node[inner sep=0pt, anchor=north west] (D) at ([shift={(2.5mm,-2.5mm)}]B.south) {\usebox{\figpanelD}};
\path let \p1=(A.west), \p2=(B.west), \p3=(C.west), \n1={min(\x1,\x2,\x3)-1.5mm} in
  node[panel] at (\n1, \y1) {(1)} node[panel] at (\n1, \y2) {(2)} node[panel] at (\n1, \y3) {(3)};
\node[panel] at ([xshift=1mm]D.west) {(4)};
\end{tikzpicture}
\DeclareRobustCommand{\figmark}[1]{\tikz[baseline=-0.55ex]\node[#1]{};}%
\caption{\textbf{Sampling makes the token frequencies follow an ODE, and steering modifies this ODE.}
\textbf{(1)} The vocabulary consists of three tokens \{A, B, C\}. The input prompt has length $N=40$. At inference, a transformer takes the input prompt and the tokens sampled so far, samples the next token, appends it to the prompt and repeats.
\textbf{(2)} The token frequencies vector $\bS_n$ (Equation~\eqref{eq:occupation}) of the first $n$ tokens evolves as the text is sampled.
\textbf{(3)} Each $\bS_n$ is a point of the simplex, whose corners are the texts made of a single token.  
The markers \{\figmark{tagfirst}, \figmark{tagsecond}, \figmark{tagthird}\} are $\bS_{40}$, $\bS_{400}$ and $\bS_{4000}$, the token frequencies shown in (2).  
The black trajectory is the dynamics of $\bS_n$ as tokens are sampled. The \textcolor{vermillion}{orange} trajectory is the ODE surrogate solution.
The \textcolor{vermillion}{orange} arrows are the vector field of the ODE, vizualising the global sampling behavior.
\textbf{(4)} The \textcolor{pos}{blue} arrows are the vector field of the steered ODE.
The \textcolor{pos}{blue} dashed trajectory is the ODE solution from the same input prompt (\figmark{tagfirst}), which now converges towards the corner of token C. 
The \textcolor{vermillion}{orange} trajectory is the ODE solution without steering, as in (3).
}
\label{fig:intro}
\end{figure}

Large Language Models (LLMs) are expected to be both helpful and safe \citep{bai22}, yet they can be prompted to facilitate harmful activities, including fraud and cybercrime~\citep{andriushchenko25}. 
Activation steering \citep{turner23,rimsky24} offers a way to mitigate this risk by shifting the model's latent representations along a carefully chosen direction during inference. 
A central challenge is calibrating steering strength: too little has no effect, while too much can cause the generated text's quality to collapse. 
Ideally, one would like to find an optimal steering strength, that is, such that the sampled text exhibits the target behavior while preserving the model's performance on relevant benchmarks. 

LLMs generate text by sampling tokens autoregressively.  Concretely, given a prompt, the model computes a probability distribution over the dictionary.
A token is then drawn at random from this distribution and appended to the prompt.
To generate a whole text, one repeats this process \citep{radford19,brown20}.
LLMs are trained to match the next-token distribution of their training corpus~\citep{radford19}, and this learned distribution is the object that most theoretical
analyses describe \citep{yun20,edelman22,garg22,bietti23,nichani24}.  
Much less is understood about what is actually produced by the model, namely, the sequence of sampled tokens.  
The difficulty for a theoretical analysis of sampling is that each sampled token depends on all the tokens sampled before it.
Nonetheless, this analysis is important, since the sampled text is read by a user or executed as tool calls, and several phenomena of practical interest are properties of this text.
For instance, an LLM tends to generate incoherent text with pure sampling, which nucleus sampling lessens \citep{holtzman20}.

Formally, given a vocabulary of size $V$, we study the evolution in $n \in \N$ of a sequence of tokens
$x_1,\ldots,x_n \in [V]$ sampled from an LLM.  
We do so by tracking one of the simplest statistics of this sequence, the vector $\bS_n \in \R^V$ of empirical token frequencies.
For each token $a$, $(\bS_n)_a$ is the fraction of the tokens among $x_1,\ldots,x_n$ which are equal to $a$.  
The vector $\bS_n$ is a coarse summary of the generated text, but it is already informative: it tells which tokens the model settles on, whether the generation
collapses onto a few tokens, and how a prompt or an activation intervention biases the generation in the long run.
One of our main findings is that, empirically, the dynamics of $\bS_n$ are well approximated by the solution of an ODE~\citep{benaim99,blumer26}, as illustrated in Figures~\ref{fig:intro} and~\ref{fig:tracking-gpt}.
In this work, we thus rely on this ODE surrogate to address the following question: 
\par\nopagebreak\vspace{3pt}
\noindent\hspace*{\fill}\begin{minipage}{0.9\linewidth}\centering
\textbf{How does activation steering drive the evolution of $\bS_n$ as new tokens are sampled?}  
\end{minipage}\hspace*{\fill}
\par\vspace{3pt}

Our contributions are the following:  
(1) We prove a concentration inequality on the error between the ODE surrogate and $\bS_n$ (Theorem~\ref{thm:ode} and Corollary~\ref{cor:lp-main}).
We describe the long-time behavior of $\bS_n$ (Theorem~\ref{thm:longtime-informal}).
(2) We introduce the steered counterpart to the ODE surrogate.  We then show how sampling becomes degenerate at critical steering strength (Propositions~\ref{lem:corner} and~\ref{prop:corner-ln}), and at which strengths $\alpha$ the concept is present in the generated text (Theorem~\ref{thm:steering}).
Since the equilibria of the steered ODE influence the long-time behavior of $\bS_n$ (Theorem~\ref{thm:longtime-informal}), we study how these equilibria change with $\alpha$ (Theorem~\ref{thm:events}).
(3) We validate our predictions on GPT-like transformers, trained on a new synthetic corpus inspired by the fifty-word vocabulary of~\citet{seuss60}.
The code for all experiments is available online.\footnote{\href{https://github.com/MagamedT/steering-dynamics}{\nolinkurl{github.com/MagamedT/steering-dynamics}}}

\textbf{Related work.}
In the earliest and simplest form of activation steering \citep{turner23,rimsky24}, we add to the residual stream of the model a vector $\bv$ scaled by a strength $\alpha$.
Many variants followed, in which we choose adaptively the strength for each prompt \citep{hedstrom25}, rotate the activations \citep{vu25}, or steer along a manifold \citep{wurgaft26}. 
Each method has its advantages over \citet{rimsky24}, who build $\bv$ as a \emph{difference of means}.
Nonetheless, our analysis is dedicated to the most common form of steering, namely additive steering $\bh \leftarrow \bh + \alpha \bv$, where $\bh$ is the residual stream of the model.
Any other form of steering requires its own analysis, which can rely on the same ODE surrogate.
\citet{taimeskhanov26} characterize theoretically the effect of the
steering strength on next-token probabilities, concept probability and cross-entropy for the next token.  We extend this analysis by
looking at the impact of steering on the sampling dynamics, which is notoriously harder.

There exist other methods to control the behavior of an LLM after training.  \citet{bricken23} and \citet{templeton24} train a sparse autoencoder (SAE) to reconstruct intermediate activations of a model.
Then, they steer the behavior of the model by ``clamping'' the coefficient of a direction learned by the SAE.
Other alternatives are prompt engineering \citep{marvin23}, reinforcement learning from human feedback \citep{ziegler19} and fine-tuning \citep{wei22}.  
These methods are out of the scope of this paper.

The use of an ODE as a surrogate for stochastic approximation algorithms dates back to \citet{derevitskii74} and
\citet{ljung77}, and it is now widespread in the analysis of stochastic optimization algorithms in machine learning
\citep{karimi19}.  \citet{benaim97} extended this ODE to generalized vertex-reinforced random walk, whose transition probabilities depend on the frequencies of their past states. 
This extension is relevant to us, since, with the token frequencies and the last token as the Markov state, sampling from a one-layer transformer without positional encoding is a generalized vertex-reinforced random walk~\citep{blumer26}.
The quantity $\bS_n$ is called the \emph{occupation} in the mathematical literature \citep{benaim97,delmoral04}.

Describing the tokens sampled from a transformer by a Markov chain is a natural simplification, and so is the study of
transformers trained on Markov chains \citep{bietti23,edelman24,nichani24,rajaraman24,makkuva25}.
\citet{blumer26} are the first to apply the results of \citet{benaim99} on stochastic
approximation algorithms to the token frequencies of a one-layer transformer.  They use the resulting ODE surrogate
to analyze the impact of temperature scaling on the sampling dynamics and extend it to multi-layer transformer.  Interestingly, \citet{ildiz24} study a self-attention layer under additional restrictions, and show that sampling
from it follows a process which is the vertex-reinforced random walk of \citet{pemantle92}.  \citet{ildiz24} do not
identify it as such, and they do not use the ODE method.
\citet{zekri24} also model sampling from an LLM as a Markov chain, but on the set of all possible texts that fit in the context window.
The size of this state space is exponential in the length of the context, which is challenging to explore numerically.

\textbf{Notation.}
For $n_1,n_2\in\N$ with $n_1\leq n_2$, we set $[n_1,n_2]\defeq\{n_1,\ldots,n_2\}$.
We write $[n]$ for $[1,n]$.  
We consider a vocabulary with $V\geq2$ tokens, identified with $[V]$.  
Vectors and matrices are denoted in bold.  
We denote by $\be_a$ the $a$-th vector of the canonical basis of $\R^V$, by $\bone$ the vector with all
coordinates equal to one, by $\Dl\defeq\{\bs\in\R_+^V:\ \bone^\top\bs=1\}$ the simplex. 
The softmax $\softmax:\R^V\to\Dl$ is $\softmax(\bz)_b\defeq e^{z_b}/\sum_{c=1}^Ve^{z_{c}}$.  $\|\cdot\|_2$ is the
Euclidean norm. Throughout the paper, $N \in \N$ always denotes the input prompt token length.

\section{Setting}\label{sec:setting}
We introduce the setting used throughout the paper. 
Namely, we define the model, a one-layer transformer without positional encoding, and the sampling procedure.  We then define the occupation $\bS_n$ of the sampled tokens.

\textbf{Model.}
The model is a one-head self-attention~\citep{vaswani17} layer without positional encoding, with the following notation.
Each token $a\in[V]$ is represented in $\R^d$ by an embedding vector $\bw_a$, with $d \in \N$ the embedding dimension.
We follow the classical notation of \citet{vaswani17} for an attention layer, with a query matrix $\bW_Q\in\R^{d_k\times d}$, a key matrix $\bW_K\in\R^{d_k\times d}$, a value matrix $\bW_V\in\R^{d_v\times d}$ and an output matrix $\bW_O\in\R^{d\times d_v}$.
The unembedding matrix is $\bW\in\R^{V\times d}$.
The model is defined as follows.
\begin{definition}[One-layer attention model]\label{def:model}
Given a sequence of tokens $x_1,\ldots,x_n\in[V]$, the attention layer output $\bh_{x_n}\in\R^d$ for the last token $x_n$ is
\begin{equation}\label{eq:attention-seq}
\bh_{x_n}\defeq\bW_O\sum_{i=1}^n\frac{\exp(\bw_{x_n}^\top\bW_Q^\top\bW_K\bw_{x_i})}{\sum_{j=1}^n\exp(\bw_{x_n}^\top\bW_Q^\top\bW_K\bw_{x_j})}\,\bW_V\bw_{x_i}\, .
\end{equation}
The model logits are then $\bW\bh_{x_n}\in\R^V$.
\end{definition}
In other words, for an input prompt $x_1,\ldots,x_N\in[V]$, $\softmax(\bW\bh_{x_N}) \in \Delta$ are the next-token probabilities predicted by our model for the input prompt.

\textbf{Sampling.}
As briefly explained in the introduction, given a prompt $x_1,\ldots,x_N$ of length $N$, the model generates autoregressively $x_{N+1},x_{N+2},\ldots$ one token at a time, by sampling from the next-token distribution of the model:
\begin{equation}\label{eq:sampling}
\forall n\geq N\, ,\qquad x_{n+1}\sim\softmax(\bW\bh_{x_n})\, .
\end{equation}
In other words, the next token $x_{n+1}$ is drawn at random, and is equal to the token $b\in[V]$ with probability $\softmax(\bW\bh_{x_n})_b$.
Other sampling methods exist to choose the next token, such as greedy decoding and nucleus sampling \citep{holtzman20}.
In practice, the sampling process stops when an end-of-sequence token is sampled or when the model reaches its context length, that is, the maximum length of the prompt that a model can process.
As a simplification, our analysis does not take the context length into account.
This is justified by the very large context length of recent LLMs, about $10^6$ tokens for Claude Fable~5.2 \citep{anthropic26} or GPT-6 Astra \citep{openai26}.

\textbf{Occupation.}
Given $n\geq N$, with $N\in\N$ the length of the prompt, let $x_1,\ldots,x_n\in[V]$ be a sequence of tokens, where $(x_i)_{i \in [N]}$ is the input prompt and $(x_i)_{N < i \leq n}$ are the sampled tokens.
We describe this sequence through its \emph{occupation} defined as
\begin{equation}\label{eq:occupation}
\bS_n\defeq\frac1n\sum_{i=1}^n\be_{x_i}\in\Dl\, ,
\end{equation}
that is, the proportion of each token among the first $n$ tokens, prompt included (see Figure~\ref{fig:intro}).
Notably, if $n > N$, $\bS_n$ is random.
For instance, with the vocabulary \{\textcolor{neg}{A}, \textcolor{pos}{B}, \textcolor{tokgreen}{C}\}, the occupation of the sequence \textcolor{neg}{A}\textcolor{pos}{BB}\textcolor{tokgreen}{C}\textcolor{neg}{A}\textcolor{pos}{B} is $\bS_6=(\textcolor{neg}{2/6},\,\textcolor{pos}{3/6},\,\textcolor{tokgreen}{1/6})$.
The occupation $\bS_n$ is informative for steering, since steering is effective when the tokens linked to the steered concept are frequent in the sampled text (Section~\ref{sub-sec:effective-steering}).
The main limitation of the occupation is that it ignores the order of the tokens.

\section{The ODE Surrogate for Sampling}\label{sec:ode}
In this section, we introduce the ODE surrogate, which describes approximately how the occupation $\bS_n$ evolves on average over the random sampling of the tokens.
We then bound the distance between the occupation $\bS_n$ and this ODE surrogate.
\begin{figure*}[t]
\centering
\includegraphics[width=\textwidth]{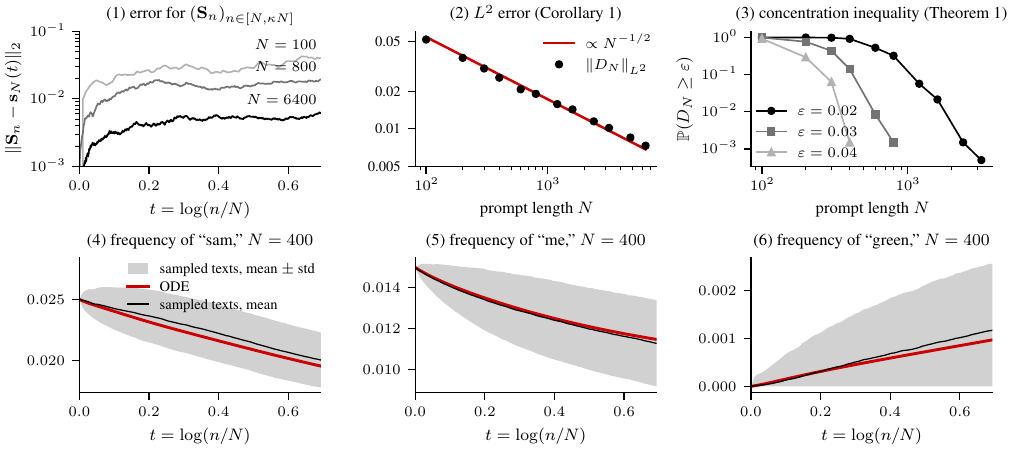}
\caption{\textbf{Token frequencies $\bS_n$ of a text sampled from a one-layer GPT-like model follow ODE~\eqref{eq:ode} up to an
error of order $N^{-1/2}$.}  The one-layer GPT model (see Appendix~\ref{app:experiments}) is trained on a synthetic corpus with a fifty-word
vocabulary.   
For each input prompt of length $N$, the model continues the prompt $2000$ times independently, up to the length $\kappa N$ with $\kappa=2$.
Every expectation and every probability below is estimated from these $2000$ sampled texts.
\textbf{(1)} The distance $\|\bS_n-\bs_N(t)\|_2$ along one sampled text, against the time $t=\log(n/N)$ of ODE~\eqref{eq:ode}, for three prompt lengths.
\textbf{(2)} The $L^2$ norm of the error $D_N$ of Equation~\eqref{eq:error} decreases as $N^{-1/2}$, as stated in Corollary~\ref{cor:lp-main}.
\textbf{(3)} The probability that the error $D_N$ exceeds $\varepsilon$ vanishes as $N$ grows, as stated in Theorem~\ref{thm:ode}.
\textbf{(4--6)} Frequencies of three words against the time $t$, for a prompt of length $N=400$.
The \textcolor{odered}{red} curve is the solution of ODE~\eqref{eq:ode}.
At each $n$, the black curve is the mean of $\bS_n$ over the $2000$ sampled texts, and the \textcolor{gray}{gray} band is one standard deviation around this mean.}
\label{fig:tracking-gpt}
\end{figure*}
\subsection{Informal derivation of the ODE Surrogate}\label{sec:informal-ode}

\textbf{Sampling as a random walk.}
To derive the ODE surrogate, we first note that the attention layer output $\bh_{x_n}$ of Definition~\ref{def:model} depends on the sequence $x_1,\ldots,x_n$ only through the last token $x_n$ and the occupation $\bS_n$ (Lemma~\ref{lem:grouping}) since there is no positional embeddings.
We thus denote $\bh_{x_n}$ by $\bh_{x_n}(\bS_n)$ (see Lemma~\ref{lem:grouping} for the explicit expression).
Consequently, sampling is a random walk on the vocabulary, whose transition probabilities depend on the occupation $\bS_n$.
We call \emph{sampling kernel} the probability $K_{\bs}(a,b)$ of going from the current token $a$ to the token $b$ given the occupation $\bs$, defined as
\begin{equation}\label{eq:model}
K_{\bs}(a,b)\defeq\softmax\big(\bW\bh_a(\bs)\big)_b \in (0,1) \, .
\end{equation}
With this notation, the sampling step of Equation~\eqref{eq:sampling} reads $x_{n+1}\sim K_{\bS_n}(x_n,\cdot)$.
Additionally, we define the kernel matrix $\bK_\bs \in \R^{V \times V}$ as $(\bK_\bs)_{a,b} \defeq K_{\bs}(a,b)$.
In particular, the sequence $(x_n)_{n\geq N}$ alone is not a Markov chain, but the pair $(\bS_n,x_n)_{n\geq N}$ is. 

\textbf{Discrete dynamics of the occupation $\bS_n$.}
Given an input prompt of length $N$, for any $n\geq N$, once the token $x_{n+1}$ is sampled as in Equation~\eqref{eq:sampling}, the definition~\eqref{eq:occupation} of the occupation gives
\begin{equation}\label{eq:chain}
\bS_{n+1}=\bS_n+\frac{1}{n+1}\left(\be_{x_{n+1}}-\bS_n\right) .
\end{equation}

\textbf{Increment of the occupation $\bS_n$ over $m$ tokens.}
Consider a text of $n$ tokens and the next $m$ sampled tokens, where $m$ is large but negligible against $n$.
Using Equation~\eqref{eq:chain} we get
\begin{equation}\label{eq:mean-motion}
\bS_{n+m}-\bS_n=\frac{m}{n+m}\Big(\frac1m\sum_{j=1}^m\be_{x_{n+j}}-\bS_n\Big)\, ,
\end{equation}
where $\frac1m\sum_{j=1}^m\be_{x_{n+j}}$ is the vector of token frequencies of the next $m$ tokens.
By Equation~\eqref{eq:sampling}, the tokens $x_{n+1},\ldots,x_{n+m}$ are drawn from the kernels $\bK_{\bS_n},\ldots,\bK_{\bS_{n+m-1}}$.
These kernels are close to $\bK_{\bS_n}$ since the occupation moves by at most $2/(n+1)$ per sampled token.

\textbf{Token frequencies of the next $m$ tokens.}
Few tools are available to study the random recursion~\eqref{eq:chain}, while an ODE comes with the vast toolbox for continuous dynamical systems.
We now introduce the central object needed to define the ODE.
\begin{definition}[Stationary distribution]\label{def:stationary}\label{def:frozen}
Fix $\bs\in\Dl$.  The Markov chain on $[V]$ with transition matrix $\bK_{\bs}$, which we call the \emph{chain frozen at $\bs$}, has a unique stationary distribution $\bpi(\bs)\in\Dl$, that is, the probability vector such that
\begin{equation}\label{eq:stationary}
\bpi(\bs)^\top\bK_{\bs}=\bpi(\bs)^\top\, .
\end{equation}
\end{definition}

The chain frozen at $\bs$ is the sequence of tokens that the model would generate if the occupation was kept equal
to $\bs$ instead of being updated after each token.
The distribution $\bpi(\bs)$ exists and is unique because all the entries of $\bK_{\bs}$ are positive, which is a classical fact about Markov chains (Lemma~\ref{lem:frozen}).

The ODE surrogate of the dynamics of $\bS_n$ is obtained by a suitable averaging of the sampling noise.
Recall that the tokens $x_{n+1},\ldots,x_{n+m}$ are drawn from kernels which are close to $\bK_{\bS_n}$.
Up to this approximation error, these tokens are $m$ steps of the Markov chain frozen at $\bS_n$ (Definition~\ref{def:frozen}).
A classical fact about Markov chains \citep[Theorem~C.1]{levin17} is that the token frequencies of this frozen chain with transition $\bK_{\bS_n}$ converge to the unique stationary distribution $\bpi(\bS_n)$ (Definition~\ref{def:stationary}).
Thus, up to a small error, we can assume that $\frac1m\sum_{j=1}^m\be_{x_{n+j}}\approx\bpi(\bS_n)$.  Equation~\eqref{eq:mean-motion} can then be rewritten as
\begin{equation}\label{eq:drift}
\bS_{n+m}-\bS_n\approx\frac{m}{n+m}\,\big(\bpi(\bS_n)-\bS_n\big)\, .
\end{equation}

\textbf{The ODE.}
Dividing Equation~\eqref{eq:drift} by the step $\frac{m}{n+m}$ gives
\begin{equation}\label{eq:quotient}
\frac{\bS_{n+m}-\bS_n}{\frac{m}{n+m}}\approx\bpi(\bS_n)-\bS_n\, .
\end{equation}
As $n\to\infty$, $\frac{m}{n+m}\to0$, which suggests the following ODE:
\begin{equation}\label{eq:ode}
\dot\bs(t)=\bpi(\bs(t))-\bs(t)\, ,
\end{equation}
started from $\bs(0)=\bS_N$. 
Importantly, the solution of this ODE \textbf{approximate well} $\bS_n$ in practice, as shown in Figure~\ref{fig:tracking-gpt}.
The only variable of this ODE is the time $t \in [0, +\infty)$, which is the continuous counterpart of the number $n$ of sampled tokens.
The right-hand side $\bpi(\bs)-\bs$ of this ODE is the drift of the occupation $\bS_n$, that is, the direction in which the occupation $\bS_n$ moves on average.
In panel (3) of Figure~\ref{fig:intro}, the orange arrows show this drift.

Before studying the approximation error of the ODE surrogate, we note that the solution of ODE~\eqref{eq:ode} starting from~$\bS_N$ is well-defined, that is, unique and real analytic in $t$ (Appendix~\ref{app:wellposed}).
\subsection{Finite-time error of the ODE surrogate}\label{sec:finite-time}

With $N$ fixed, let $\bs_N$ be the solution of ODE~\eqref{eq:ode} such that $\bs_N(0)=\bS_N$, where $\bS_N$ is deterministic since it is the occupation of the input prompt.
For a fixed $\kappa>1$, we are interested in the uniform error of the ODE surrogate
\begin{equation}\label{eq:error}
D_N\defeq\sup_{N\leq n\leq\kappa N}\Big\|\bS_n-\bs_N\Big(\log\frac nN\Big)\Big\|_2\, .
\end{equation}
Our first main result bounds this error.
\begin{restatable}[ODE~\eqref{eq:ode} surrogate error]{theorem}{thmode}\label{thm:ode}
For any $\kappa>1$, there exist constants $c_\kappa>0$ and $C_\kappa>0$, which depend only on the model and on $\kappa$, such that, for any $\varepsilon>0$ and any $N\geq C_\kappa/\varepsilon$,
\begin{equation}\label{eq:tracking}
\P\big(D_N\geq\varepsilon\big)\leq2\exp\big(-c_\kappa\,\varepsilon^2N\big)\, .
\end{equation}
For large $\kappa$, the constants scale as $c_\kappa\propto\kappa^{-2L_F}/\log\kappa$ and $C_\kappa\propto\kappa^{L_F}\log\kappa$, where $L_F$ is the Lipschitz constant of the drift $\bpi(\bs)-\bs$.
\end{restatable}

In other words, at every sampling step $n\in[N,\kappa N]$, the occupation $\bS_n$ stays in a tube of radius $\varepsilon$ around the
solution of ODE~\eqref{eq:ode}, except on an event whose probability is exponentially small in the length of the prompt.
To the best of our knowledge, Theorem~\ref{thm:ode} is the first non-asymptotic result on the error of the ODE surrogate of sampling from a transformer.
Unlike the results of \citet{benaim99} and \citet{blumer26}, which are stated as the number of tokens goes to infinity, Theorem~\ref{thm:ode} holds for a finite prompt,
which is the relevant regime in practice, since sampling always stops.
The main limitation of Theorem~\ref{thm:ode} is the constant $c_\kappa$, which is not tight and can make the bound loose.
However, this looseness is acceptable, since the bound has a good rate in $N$.
Nonetheless, the ODE is a \textbf{good surrogate in practice}.
In Figure~\ref{fig:tracking-gpt}, the solution of ODE~\eqref{eq:ode} is already close to the mean occupation of the sampled texts for prompts of length $N=400$ (see Figures~\ref{fig:all-tokens} and~\ref{fig:all-tokens-200} in Appendix~\ref{app:experiments} for additional results).
See Appendix~\ref{app:thm-ode} for the explicit $c_\kappa, C_\kappa$.
A more natural form of Theorem~\ref{thm:ode} is the following bound on the error in $L^p$ norm.
\begin{corollary}[ODE surrogate error in $L^p$]\label{cor:lp-main}
For any $\kappa>1$ and $p\geq1$,
$$\bS_n=\bs_N(\log(n/N))+\mathcal{O}_{L^p}(N^{-1/2})$$ uniformly over the sampling steps $n\in[N,\kappa N]$.
\end{corollary}
Corollary~\ref{cor:lp} in Appendix~\ref{app:ode} gives the explicit definition of $\mathcal{O}_{L^p}$.
Figure~\ref{fig:tracking-gpt} illustrates Corollary~\ref{cor:lp-main} on a one-layer GPT-like model.

\begin{remark}
  In the appendix, we prove that ODE~\eqref{eq:ode}, Theorem~\ref{thm:ode} and Corollary~\ref{cor:lp-main} hold for a more general model (Definition~\ref{def:kernel-heads} in Appendix~\ref{app:prelim}), which includes the one-layer GPT-like transformer of our experiments.
  Only the constants $c_\kappa$ and $C_\kappa$ change, since they depend on the model.
  Thus, our experiments are exactly in the theoretical setting and confirm our results.
\end{remark}

\subsection{Long-time behavior of the occupation $\bS_n$}
Recent LLMs have large context lengths and are used on tasks which require a high number of sampled tokens to solve \citep{deepseek26}.
Hence, we are also interested in the long-time behavior of the occupation $\bS_n$.
Thanks to Theorem~\ref{thm:ode}, which links ODE~\eqref{eq:ode} and $\bS_n$, from now on, we always study the solutions of the ODE first, and we then transfer the results to the occupation $\bS_n$.
Indeed, the analysis is easier on the ODE, whose long-time behavior is described by its equilibria and attractors, and by the behavior of the ODE solutions around them.
In practice, an attractor is a set of token frequencies on which the occupation $\bS_n$ of a long text can settle, for instance when the generation collapses onto a few tokens.
Formally, equilibria, attractors and basins are defined as follows for the ODE.

\begin{definition}[Equilibrium, attractor, basin]\label{def:attractor}
An \emph{equilibrium} of ODE~\eqref{eq:ode} is a point $\bs\in\Dl$ such that $\bpi(\bs)=\bs$.
An \emph{attractor} of ODE~\eqref{eq:ode} is a nonempty compact set $A\subset\Dl$, invariant under ODE~\eqref{eq:ode}, to which the solutions started in a neighborhood of $A$ converge uniformly.
The \emph{basin} of an attractor is the set of initial conditions in $\Dl$ whose solution converges to it.
\end{definition}
The map $\bpi$ is continuous from the simplex $\Dl$, which is convex and compact, to itself, so Brouwer's fixed point theorem \citep{deimling85} ensures that ODE~\eqref{eq:ode} has at least one equilibrium.
Let $\T\defeq\{\bz\in\R^V:\ \bone^\top\bz=0\}$ be the tangent space of $\Delta$. 
Another important concept is the behavior of the ODE solutions around these equilibria:
\begin{figure}[t]
\centering
\includegraphics[width=\columnwidth]{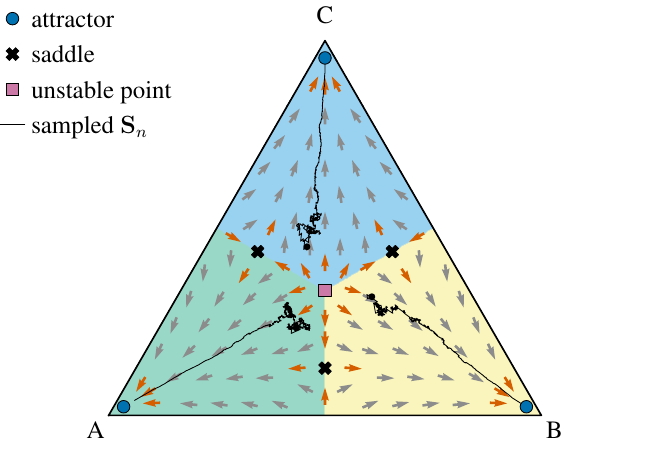}
\definecolor{eqattractor}{RGB}{0,114,178}\definecolor{eqsaddle}{RGB}{0,0,0}\definecolor{equnstable}{RGB}{204,121,167}\definecolor{vermillion}{RGB}{213,94,0}%
\DeclareRobustCommand{\eqmarkA}{\tikz[baseline=-0.55ex]\node[draw=black, line width=0.3pt, inner sep=0pt, circle, fill=eqattractor, minimum size=1.7mm]{};}%
\DeclareRobustCommand{\eqmarkS}{\tikz[baseline=-0.55ex]{\draw[black, line width=1.75pt] (-0.74mm,-0.74mm)--(0.74mm,0.74mm) (-0.74mm,0.74mm)--(0.74mm,-0.74mm);\draw[eqsaddle, line width=1.15pt] (-0.63mm,-0.63mm)--(0.63mm,0.63mm) (-0.63mm,0.63mm)--(0.63mm,-0.63mm);}}%
\DeclareRobustCommand{\eqmarkU}{\tikz[baseline=-0.55ex]\node[draw=black, line width=0.3pt, inner sep=0pt, fill=equnstable, minimum size=1.45mm]{};}%
\caption{\textbf{The three types of hyperbolic equilibria.}
The vocabulary consists of three tokens \{A, B, C\}, and the model is such that $\bpi(\bs)=\softmax(4\,\bs)$.
The arrows represent the vector field $\bpi(\bs)-\bs$ of ODE~\eqref{eq:ode}.
The \textcolor{vermillion}{orange} arrows highlight the behavior of the ODE around each attractor (\eqmarkA), saddle (\eqmarkS) and unstable point (\eqmarkU) (Definition~\ref{def:equilibria}).
Each background color is the basin of one attractor (Definition~\ref{def:attractor}).
The black trajectories are the occupations $\bS_n$ of three texts sampled from prompts of $N=60$ tokens.
Each trajectory approaches the attractor of the basin where it starts, as predicted by Theorem~\ref{thm:longtime-informal}.
}
\label{fig:equilibria}
\end{figure}
\begin{definition}[Types of equilibria]\label{def:equilibria}
Let $\bs$ be an equilibrium of ODE~\eqref{eq:ode}, and let $\bJ(\bs)$ be the Jacobian of the right-hand side of ODE~\eqref{eq:ode} at $\bs$, restricted to $\T$.
The equilibrium $\bs$ is \emph{hyperbolic} if no eigenvalue of $\bJ(\bs)$ has zero real part.  A hyperbolic equilibrium $\bs$ is
\begin{itemize}[nosep,leftmargin=1.5em]
\item a \emph{hyperbolic attractor} if all the eigenvalues of $\bJ(\bs)$ have a negative real part.
\item an \emph{unstable point} if all the eigenvalues of $\bJ(\bs)$ have a positive real part.
\item a \emph{saddle} otherwise.
\end{itemize}
\end{definition}
A hyperbolic attractor $\bs$ is an attractor in the sense of Definition~\ref{def:attractor}, using the set $\{\bs\}$.
Figure~\ref{fig:equilibria} illustrates the behavior of the ODE near this three types of equilibria.
The type of an equilibrium is important as a solution of ODE~\eqref{eq:ode} cannot converge to an unstable point.
A solution converges to a saddle only from particular initial conditions.

The following proposition describes the long-time behavior of the occupation $\bS_n$ through the equilibria of ODE~\eqref{eq:ode}.
\begin{theorem}[Long-time behavior, informal]\label{thm:longtime-informal}\leavevmode
For the sequence of occupations $(\bS_n)_{n\geq N}$ of model~\eqref{eq:model}, the following holds.
\begin{itemize}[nosep,leftmargin=1.5em]
\item \textbf{(limit set)} Almost surely, as $n$ grows, the occupation $\bS_n$ approaches an equilibrium, a periodic orbit, or a more complicated set which the solutions of ODE~\eqref{eq:ode} never leave.
\item \textbf{(attractors)} Let $\bs^\star$ be an equilibrium such that $\{\bs^\star\}$ is an attractor, and let $Q$ be a compact subset of its basin.
There are constants $C_Q,c_Q>0$, which depend only on the model and on $Q$, such that, for every prompt with $\bS_N\in Q$,
\begin{equation*}
\P\big(\bS_n\tolimit{n\to+\infty}\bs^\star\big)\geq1-C_Q\,e^{-c_QN}\, .
\end{equation*}
\item \textbf{(unstable equilibria)} Let $\bs^\star$ be an equilibrium such that $\bJ(\bs^\star)$ has an eigenvalue with positive real part, for instance a saddle or an unstable point.  Then
\begin{equation*}
\P\big(\bS_n\tolimit{n\to+\infty}\bs^\star\big)=0\, .
\end{equation*}
\end{itemize}
\end{theorem}
The formal version of this result is proven in Appendix~\ref{app:longtime}.
Theorem~\ref{thm:longtime-informal} states that \textbf{the long-time behavior of the random occupation $\bS_n$ is described by the equilibria, the attractors and the basins of ODE~\eqref{eq:ode}}.
For instance, if the occupation $\bS_n$ converges to an attractor, the attractor reached depends on the input prompt and, close to the boundary between two basins, on the sampling randomness.
The longer the prompt, the more likely $\bS_n$ is to converge to the attractor whose basin contains the prompt.
Finally, $\bS_n$ converges to a saddle or to an unstable point with probability zero.
Figure~\ref{fig:equilibria} illustrates this behavior on three sampled texts, each of which converges to the attractor of the basin of its prompt.

\section{Activation Steering}\label{sec:steering}
We now turn to activation steering, the main topic of this paper.
Motivated by the results of Section~\ref{sec:ode}, we use the ODE surrogate to study the effect of steering on the sampled text.
In particular, we ask for which steering strengths $\alpha$ a target concept is present in the sampled text.

\textbf{Definition of concept.}
As in \citet{taimeskhanov26}, we identify a \emph{concept} with a set of tokens $\mathcal{C}\subset[V]$, and the vocabulary $[V]$ is the union of such \emph{disjoint} sets.
Such a simplification is supported by practice.
\citet{taimeskhanov26} lists the most likely tokens of language models steered toward a given concept, and most of these tokens are semantically related to the steered concept.
For instance, when the models are steered toward sycophancy, the most likely next tokens are ``brilliant,'' ``admiring,'' and ``impeccable.''

\textbf{Steering in our model.}
Activation steering adds a vector to the residual stream of the model at inference time~\citep{turner23,rimsky24}. 
In the model of Definition~\ref{def:model}, the residual stream at position $n$ of a prompt $x_1,\ldots,x_N$ is the attention output $\bh_{x_n}(\bS_n)$.
In our analysis, we consider activation steering in its additive form $\bh_{x_N}(\bS_N)\leftarrow\bh_{x_N}(\bS_N)+\alpha\bv$, where the \emph{steering vector} $\bv\in\R^d$ can be any vector representing the target concept.
Consequently, the sampling kernel (Equation~\eqref{eq:model}) of the steered model becomes
$K^\alpha_{\bs}(a,b)\defeq\softmax(\bW\bh_a(\bs)+\alpha \bW \bv)_b$.
The \emph{steered ODE} surrogate becomes
\begin{equation}\label{eq:ode-steered}
\fcolorbox{black}{gray!10}{$\displaystyle\;\dot\bs=\bpi_\alpha(\bs)-\bs\;$} \,
\end{equation}
where $\bpi_\alpha(\bs)$ is the stationary distribution of $\bK^\alpha_{\bs}$ (similar to Definition~\ref{def:stationary}).
The steered kernel $\bK^\alpha_{\bs}$ has positive entries and the same regularity in $\bs$ as $\bK_{\bs}$. 
\textbf{Thus all the results of Section~\ref{sec:ode} apply to the steered ODE~\eqref{eq:ode-steered}}, in particular the existence and uniqueness of the solution (Lemma~\ref{lem:steered-wellposed}).

\textbf{Experimental setting.}
Our experiments use a one-layer GPT-like transformer without positional encoding, with one attention head, a residual connection, a feed-forward block and embedding dimension $d=128$.
This model is trained on a synthetic corpus of $20\,000$ stories of about $230$ tokens each.
The vocabulary has $V=55$ tokens, which are the fifty words of \emph{Green Eggs and Ham} \citep{seuss60}, four punctuation marks and an end-of-story token.
Every prompt is taken from $2000$ stories held out of training.
For steering purposes, eleven words of the vocabulary are split into four topics, which are vehicles, shelters, weather and animals.
The steering vector $\bv$ of a concept is build as a \emph{difference of means}.
Concretely, we consider a set $\mathcal{P}_+$ of prompts which exhibit the concept and a set $\mathcal{P}_-$ of prompts which do not, and we set $\bv\defeq\boldsymbol\mu_+-\boldsymbol\mu_-\in\R^d$, with
\begin{equation*}
\boldsymbol\mu_\pm\defeq\frac{1}{|\mathcal{P}_\pm|}\sum_{x \in\mathcal{P}_\pm}\frac1N\sum_{n=1}^{N}\bh_{x_n}(\bS_n) \in \R^d \, ,
\end{equation*}
where $\bS_n$ is the occupation of $x_1,\ldots,x_n$.
Appendix~\ref{app:concept-probability} gives a more precise description of the whole setting.

\subsection{Large steering strength $\alpha$ effect on sampling.}
Steering a model with a large strength $\alpha$ is known to degrade the sampled text~\citep{tan24,braun25}.
In this section, we exhibit the mechanism behind this sampling collapse, and we give an \textbf{explicit} strength $\alpha$ beyond which the collapse occurs for every input prompt.
In practice, one steers toward the concept, so we take $\alpha \in \R_+$.
A negative strength amounts to steering with the vector $-\bv$.

\begin{figure}[t]
\centering
\definecolor{tabblue}{RGB}{31,119,180}\definecolor{taborange}{RGB}{255,127,14}\definecolor{tabred}{RGB}{214,39,40}%
\DeclareRobustCommand{\eqmarkA}{\tikz[baseline=-0.55ex]\node[draw=black, line width=0.3pt, inner sep=0pt, circle, fill=tabblue, minimum size=1.7mm]{};}%
\DeclareRobustCommand{\eqmarkS}{\tikz[baseline=-0.55ex]{\draw[black, line width=1.75pt] (-0.74mm,-0.74mm)--(0.74mm,0.74mm) (-0.74mm,0.74mm)--(0.74mm,-0.74mm);\draw[taborange, line width=1.15pt] (-0.63mm,-0.63mm)--(0.63mm,0.63mm) (-0.63mm,0.63mm)--(0.63mm,-0.63mm);}}%
\DeclareRobustCommand{\eqmarkU}{\tikz[baseline=-0.55ex]\node[draw=black, line width=0.3pt, inner sep=0pt, fill=tabred, minimum size=1.45mm]{};}%
\DeclareRobustCommand{\promptmark}{\tikz[baseline=-0.55ex]\node[inner sep=0pt, circle, fill=black, minimum size=1.1mm]{};}%
\includegraphics{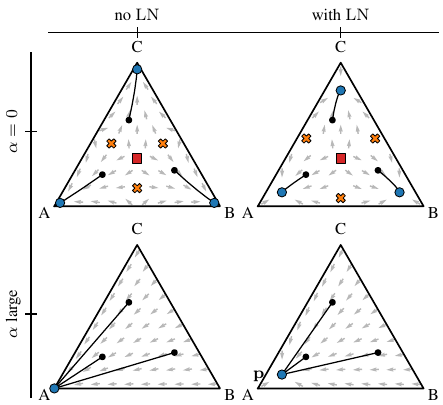}  %
\caption{\textbf{At a large strength, the steered ODE has only one attractor.}
The vocabulary consists of three tokens \{A, B, C\}.
We steer toward the token A, and steering is effective when $\alpha$ is large.
The steered model is such that $\bpi_\alpha(\bs)=\softmax(4\,\bs+\alpha\,\be_{\mathrm{A}})$ (left column) and $\bpi_\alpha(\bs)=\softmax\big(\mathrm{LN}_\epsilon(4\,\bs+\alpha\,\be_{\mathrm{A}})\big)$ with LayerNorm (right column).
The arrows represent the vector field $\bpi_\alpha(\bs)-\bs$ of ODE~\eqref{eq:ode-steered}.
The marks \{\eqmarkA, \eqmarkS, \eqmarkU\} are the ODE equilibria, which are attractors (\eqmarkA), saddles (\eqmarkS) and unstable points (\eqmarkU).
The black trajectories are the solutions of the ODE from three prompts (\promptmark).
\emph{Top.}  With $\alpha = 0$, the three trajectories converge to three different attractors.
\emph{Bottom.}  At $\alpha=1000$, above the critical strengths $\alpha_c$ and $\alpha_{\mathrm{LN}}$ of this model, the three trajectories converge to the unique equilibrium.
This unique equilibrium is close to the corner A without normalization (Proposition~\ref{lem:corner}) and to the point $\bp$ with LayerNorm (Proposition~\ref{prop:corner-ln}).
}
\label{fig:large-strength}
\end{figure}

\textbf{Notation.} 
We first consider the model~\eqref{eq:model}, which has no layer normalization.
The unembedded steering vector is $\bbeta\defeq\bW\bv\in\R^V$, and $b_c \in [V]$ is the limit token at which $\bbeta$ is largest, assumed unique.
The gap between the two largest entries of $\bbeta$ is $\gamma\defeq\bbeta_{b_c}-\max_{b\neq b_c}\bbeta_b>0$.
Let $\eta>0$ be a lower bound on the entries of the kernel $\bK_{\bs}$, and $L_z>0$ a Lipschitz constant in $\bs$ of the logits $\bW\bh_a(\bs)$ (Appendix~\ref{app:constants}).
We define critical steering strength as
\begin{equation}\label{eq:alpha-c}
\alpha_c\defeq\frac1\gamma\log\Big(2(V-1)\big(1+16\sqrt V\,L_z\big)\,\eta^{-1}\Big)\, .
\end{equation}
Finally, $\bs_\alpha : [0, +\infty) \to \Delta$ denotes the solution of the steered ODE~\eqref{eq:ode-steered} with $\bs_\alpha(0)=\bS_N$.
We show that for strength $\alpha$ large enough, the steered ODE has a single equilibrium, close to the simplex corner of the token $b_c$.
\begin{proposition}[Simplex $\Delta$ corner attractor]\label{lem:corner}
For every $\alpha \geq \alpha_c$, ODE~\eqref{eq:ode-steered} has a unique equilibrium $X(\alpha) \in \Delta$, which is a hyperbolic attractor.
Additionally, every solution $\bs_\alpha$ converges to $X(\alpha)$ exponentially fast, and 
$$\|X(\alpha)-\be_{b_c}\|_2 \leq \frac{2(V-1)}{\eta}\,e^{-\gamma\alpha} \, .$$
\end{proposition}
In other words, at a large strength, ODE~\eqref{eq:ode-steered} has only one attractor next to the simplex corner $\be_{b_c}$.
The generated text is thus made almost only of the token $b_c$, whatever the input prompt, and steering is effective if $b_c \in \mathcal{C}$ is a concept token. 
In practice, $b_c\in\mathcal{C}$ means that the token $a$ whose unembedding vector $\bW_{a,:}$ (\emph{i.e.,} the row $a$ of $\bW$) has the largest dot product with the steering vector $\bv$ is a concept token.
Note that $\alpha_c$ is only an upper bound on the smallest strength at which the sampling collapse occurs.
Still, $\alpha_c$ decreases as $1/\gamma$, which suggests that a steering vector with a larger gap $\gamma$ causes the collapse at a smaller strength.
See Figure~\ref{fig:large-strength} for an illustration of the proposition on a model with three tokens.  

\textbf{Model with a normalization.}
Modern language models normalize the residual stream before the final unembedding.  
We can add this normalization to our model~\eqref{eq:model}, either LayerNorm~\citep{ba16} or RMSNorm~\citep{zhang19}, both denoted by $\mathrm{LN}_\epsilon$ and defined in Equation~\eqref{eq:ln}, where $\epsilon$ is the constant added in PyTorch for numerical stability.
The model with normalization is
\begin{equation*}
\softmax\big(\bW\,\mathrm{LN}_\epsilon(\bh_a(\bs))\big)\, ,
\end{equation*}
and, using the same notation as before, its steered kernel is
\begin{equation*}
K^\alpha_{\bs}(a,\cdot)\defeq\softmax\big(\bW\,\mathrm{LN}_\epsilon(\bh_a(\bs)+\alpha\bv)\big)\, .
\end{equation*}
The steered ODE is the one of Equation~\eqref{eq:ode-steered}, but with $\bpi_\alpha(\bs)$ the stationary distribution of the kernel above.
\citet[Proposition~4.1]{taimeskhanov26} prove that, for every token $a$ and every occupation $\bs$,
\begin{equation*}
\bW\,\mathrm{LN}_\epsilon\big(\bh_a(\bs)+\alpha\bv\big)\tolimit{\alpha\to+\infty}\bW\,\mathrm{LN}_0(\bv)\, .
\end{equation*}
We use this fact to prove the counterpart of Proposition~\ref{lem:corner} for a model with normalization.
The critical steering strength now satisfies $\alpha_{\mathrm{LN}}\propto1/\|\bar{\bv}\|_2$, where $\bar{\bv}\defeq\bv-\frac1d(\bone^\top\bv)\,\bone$ for LayerNorm, and $\bar{\bv}\defeq\bv$ for RMSNorm. 
We define $\bp\defeq\softmax\big(\bW\,\mathrm{LN}_0(\bv)\big)$ as the model next-token distribution for the steering vector $\bv$.
As for $\alpha_c$, the expression of $\alpha_{\mathrm{LN}}$ depends on the model, but is more complex, and is given in Appendix~\ref{app:corner-ln}.
\begin{proposition}[Steering vector attractor]\label{prop:corner-ln}
Fix $\epsilon>0$ in $\mathrm{LN}_\epsilon$. Assume that $\bv$ is not a constant vector if the normalization is LayerNorm, and that $\bv\neq\mathbf{0}$ if it is RMSNorm.  
There is a constant $\nu>0$ such that, for every $\alpha\geq\alpha_{\mathrm{LN}}$, ODE~\eqref{eq:ode-steered} has a unique equilibrium $X(\alpha)$, which is a hyperbolic attractor.  
Additionally, every solution $\bs_\alpha$ converges to $X(\alpha)$ exponentially fast, and $\|X(\alpha)-\bp\|_2 \leq \nu/\alpha$.
\end{proposition}

As without normalization, the steered ODE~\eqref{eq:ode-steered} has only one attractor at a large strength, whatever the input prompt.
This attractor is next to the distribution $\bp$ instead of the simplex corner $\be_{b_c}$, \textbf{so the token frequencies of the generated text collapse onto $\bp$}.
At such a strength, steering is effective if $\bp$ puts mass on tokens of the concept $\mathcal{C}$.
In practice, this happens when the tokens $a$ whose unembedding vectors $\bW_{a,:}$ have a large dot product with the normalized steering vector $\mathrm{LN}_0(\bv)$ are concept tokens.
Unlike in Proposition~\ref{lem:corner}, the generated text does not concentrate on one token as $\alpha$ grows, since $\bp_a>0$ for all $a\in[V]$.
Additionally, since $\alpha_{\mathrm{LN}}\propto1/\|\bar{\bv}\|_2$, a larger steering vector gives a smaller critical strength.
The norm of a \emph{difference of means} steering vector seems to be an increasing function of the layer at which it is computed~\citep{heimersheim23}.
If one takes as an ansatz that the scaling $\alpha_{\mathrm{LN}}\propto1/\|\bar{\bv}\|_2$ still holds on a transformer with several layers, steering an early layer could give a large critical strength.
Steering a late layer, close to the output, would give a small one.
The middle layers would be a trade-off, where the strengths used in practice leave few attractors but more than one, so that steering is effective while sampling does not collapse.
This may be one reason why steering is most effective in the middle layers~\citep{rimsky24,chen25}.
\citet[Figure~6]{taimeskhanov26} observe on LLMs, which use a normalization, that a few tokens can dominate the next-token distribution at a large strength.
Proposition~\ref{prop:corner-ln} extends and proves this observation on the next-token to the whole sampled text.
Figure~\ref{fig:large-strength} illustrates Propositions~\ref{prop:corner-ln} on a model with three tokens.
The constant $\nu$ is explicit in Appendix~\ref{app:corner-ln}.

\subsection{For which $\alpha$ is steering effective}\label{sub-sec:effective-steering}
Recall that the goal is to find the strengths $\alpha$ at which the steered concept is present in the generated text while this text remains coherent.
As a first step toward this goal, we describe the set of steering strengths at which the steered concept is present in the generated text.
 
\textbf{Notation.} Let $\mathcal{C}\subset[V]$ be the tokens of the steered concept and $m_{\mathcal{C}}(\bs)\defeq\sum_{c\in\mathcal{C}}\bs_c$ the \emph{concept mass} of an occupation $\bs\in\Dl$.  
Since $\bs_c$ is the proportion of the token $c$ in a text with occupation $\bs$, $m_{\mathcal{C}}(\bs)$ is the proportion of the tokens of this text which belong to the concept $\mathcal{C}$.  
We say that \emph{steering is effective} when the concept mass $m_{\mathcal{C}}(\bs)$ of the generated text is above a given threshold.
\begin{figure}[t!]
\centering
\definecolor{bandgreen}{RGB}{38,130,38}\definecolor{bandorange}{RGB}{212,115,17}\definecolor{curveblue}{RGB}{31,119,180}%
\includegraphics[width=\columnwidth]{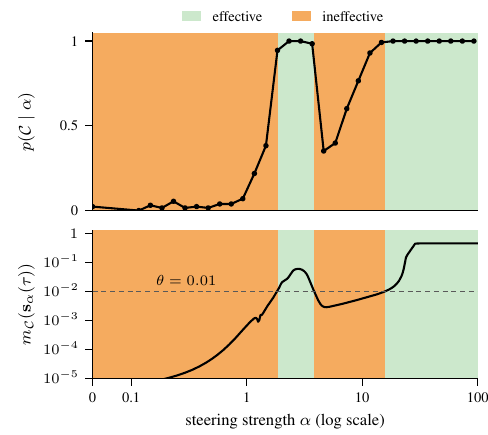}
\caption{\textbf{Along the strength line, steering is alternately ineffective and effective.}
One-layer GPT-like model steered toward the concept shelters, so $\mathcal{C}=\{\text{box},\text{house},\text{tree}\}$, with a prompt of $N=120$ tokens and texts of $n=220$ tokens.
\emph{Top.}  Concept probability $p(\mathcal{C}\mid\alpha)$ estimated using a judge LLM on $128$ sampled texts per strength (Appendix~\ref{app:concept-probability}).
\emph{Bottom.}  Concept mass $m_{\mathcal{C}}(\bs_\alpha(\tau))$ of the solution of ODE~\eqref{eq:ode-steered} at time $\tau=\log(n/N)$, for one prompt.  Steering is effective (\textcolor{bandgreen}{green}) where the concept mass exceeds $\theta$ (Definition~\ref{def:works}), and ineffective (\textcolor{bandorange}{orange}) elsewhere.
Here $b_c$ is the word ``tree'', which is in $\mathcal{C}$, so steering is effective at large strengths, as stated in Theorem~\ref{thm:steering}.
The threshold $\theta = 0.01$ is chosen above the concept mass $m_{\mathcal{C}}(\bs_0(\log(n/N)))$, so that steering is ineffective at $\alpha=0$.
}
\label{fig:level}
\end{figure}

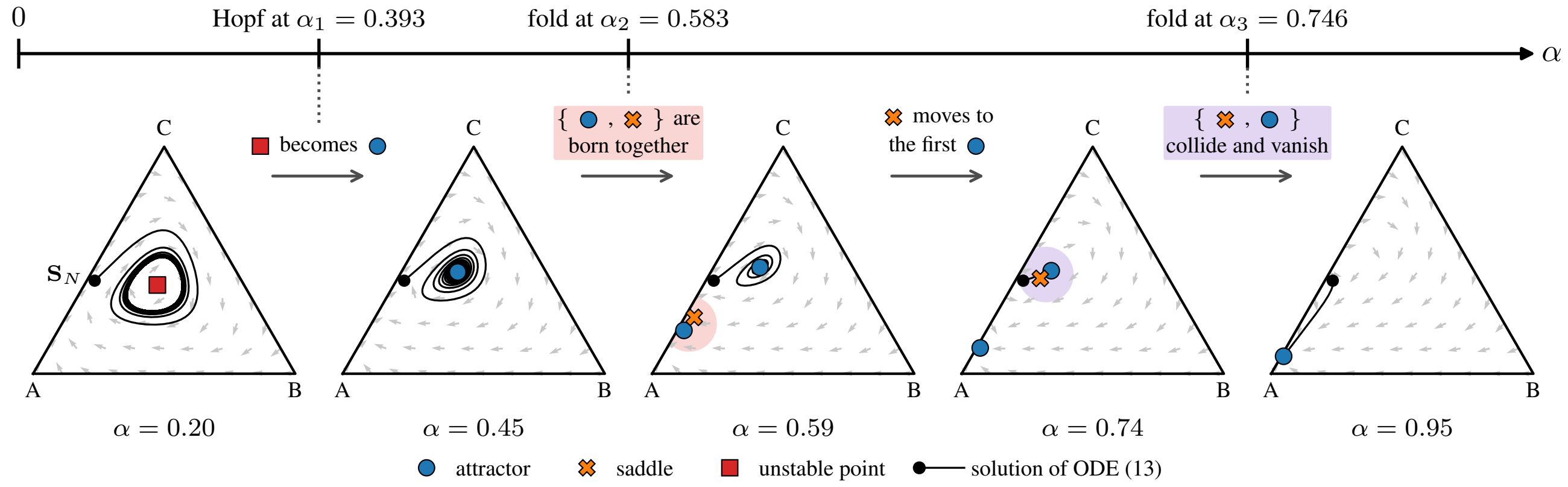
\begin{figure*}[t]
\centering
\definecolor{tabblue}{RGB}{31,119,180}\definecolor{taborange}{RGB}{255,127,14}\definecolor{tabred}{RGB}{214,39,40}%
\DeclareRobustCommand{\eqmarkA}{\tikz[baseline=-0.55ex]\node[draw=black, line width=0.3pt, inner sep=0pt, circle, fill=tabblue, minimum size=1.7mm]{};}%
\DeclareRobustCommand{\eqmarkS}{\tikz[baseline=-0.55ex]{\draw[black, line width=1.75pt] (-0.74mm,-0.74mm)--(0.74mm,0.74mm) (-0.74mm,0.74mm)--(0.74mm,-0.74mm);\draw[taborange, line width=1.15pt] (-0.63mm,-0.63mm)--(0.63mm,0.63mm) (-0.63mm,0.63mm)--(0.63mm,-0.63mm);}}%
\DeclareRobustCommand{\eqmarkU}{\tikz[baseline=-0.55ex]\node[draw=black, line width=0.3pt, inner sep=0pt, fill=tabred, minimum size=1.45mm]{};}%
\DeclareRobustCommand{\promptmark}{\tikz[baseline=-0.55ex]\node[inner sep=0pt, circle, fill=black, minimum size=1.1mm]{};}%
\includegraphics[width=\textwidth]{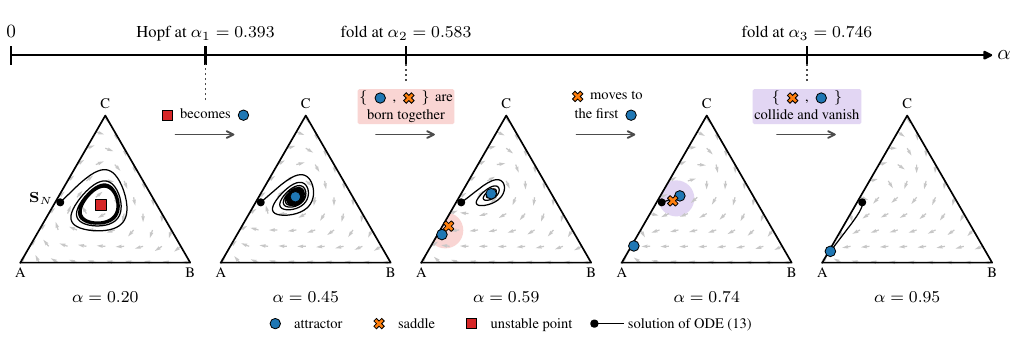}
\caption{\textbf{ODE~\eqref{eq:ode-steered} equilibria dynamics w.r.t $\alpha$.}
The vocabulary consists of three tokens \{A, B, C\}, and the model is steered toward the token A.
Each simplex illustrates the steered ODE~\eqref{eq:ode-steered} at the strength $\alpha$ written below it.
The arrows represent the vector field $\bpi_\alpha(\bs) - \bs$, and the marks \{\eqmarkA, \eqmarkS, \eqmarkU\} are the ODE equilibria.
The black trajectory is the ODE solution started at the occupation $\bS_N=(0.56,\,0.03,\,0.41)$ of a prompt of $N=100$ tokens (\promptmark).
\emph{Finitely many bifurcations.}  For $\alpha\geq0$, a bifurcation of equilibria happens at the three strengths $\alpha_1$, $\alpha_2$ and $\alpha_3$, and a numerical search finds no other.  
Between these strengths, the equilibria can only move.
\emph{Hopf.}  At $\alpha_1$, the unstable equilibrium (\eqmarkU) persists and becomes an attractor (\eqmarkA).
\emph{Fold.}  At $\alpha_2$, an attractor (\eqmarkA) and a saddle (\eqmarkS) appear together.  At $\alpha_3$, this saddle (\eqmarkS) and the first attractor (\eqmarkA) disappear together.
}
\label{fig:events}
\end{figure*}

\begin{definition}[Effective ODE steering]\label{def:works}
Let $\theta\in(0,1)$ be a threshold, and let $n>N$ be a text length.  Steering is \emph{effective} at strength $\alpha$ and length $n$, for a prompt with occupation $\bS_N$, if $m_{\mathcal{C}}\big(\bs_\alpha(\log(n/N))\big)>\theta$.  We denote by
\begin{equation}\label{eq:finite-length}
A^n_\theta(\bS_N)\defeq\big\{\alpha\in \R_+:\ m_{\mathcal{C}}\big(\bs_\alpha(\log(n/N))\big)>\theta\big\}
\end{equation}
the set of such strengths.
\end{definition}

Measuring the effectiveness of steering through the frequency of concept tokens in the sampled text was done in \citet{turner23}.
$A^n_\theta(\bS_N)$ depends on the length $n$, since in practice we always sample a finite amount of tokens.
There is a trade-off in choosing $\theta$.
If $\theta$ is too high, steering is effective only when the generated text contains almost only tokens of the concept, and such a text has lost its diversity.
If $\theta$ is too low, steering is effective although the concept is barely expressed in the generation.
In our toy model, we find that $\theta=0.01$ is a good threshold for measuring the presence of the steered concept in the output.
The following theorem describes the set $A^n_\theta(\bS_N)$ for the model without normalization, that is, the model~\eqref{eq:model}.

\begin{theorem}[Effective ODE strengths]\label{thm:steering}
Let $\theta\in(0,1)$, $n>N/(1-\theta)$, and assume that $b_c\in\mathcal{C}$ (from Proposition~\ref{lem:corner}).
\begin{itemize}[nosep,leftmargin=1.5em]
\item \textbf{(effective strength)} There is a $\alpha_{\theta,n}$, which depends on the prompt only through its length $N$, such that steering is effective at sampling length $n$ at every strength $\alpha>\alpha_{\theta,n}$.
\item \textbf{(finite union)} The set $A^n_\theta(\bS_N)$ is a finite union of intervals, and $(\alpha_{\theta,n},+\infty) \subset A^n_\theta(\bS_N)$.
\end{itemize}
\end{theorem}
In other words, for a generated text long enough, the nonnegative steering strengths are \textbf{partitioned into finitely many intervals on which steering is alternately ineffective and effective}.
Theorem~\ref{thm:steering} is also consistent with the empirical observation of \citet[Figure~7]{taimeskhanov26} on the concept probability $p(\mathcal{C}\mid\alpha)$ (estimated using a judge LLM, see Appendix~\ref{app:concept-probability}), which is not always increasing with respect to $\alpha$.
Figure~\ref{fig:level} shows such a partition for a one-layer GPT-like model.
This is surprising, since several works report that, at moderate strengths, the presence of the concept in the sampled text increases with the steering strength~\citep{vonrutte24,wolf24,chen25}.  
The condition $n>N/(1-\theta)$ comes from the input prompt.  
Steering impacts only the $n-N$ generated tokens, and the $N$ tokens of the prompt may contain no token of the concept.  
The concept mass of the whole text (\emph{i.e.}, prompt and sampled tokens) is then at most $(n-N)/n$, and this bound exceeds $\theta$ only if $n>N/(1-\theta)$.  
Hence, if the prompt contains no token of the concept and the amount of sampled token is too low, that is, $n\leq N/(1-\theta)$, the set $A^n_\theta(\bS_N)$ is empty.
The strength $\alpha_{\theta,n}$ is explicit in Appendix~\ref{app:works}.
It has the same scaling as $\alpha_c$, \emph{i.e.,} $\alpha_{\theta,n}\propto1/\gamma$.

\textbf{From the ODE to the occupation $\bS_n$.}
In Definition~\ref{def:works}, effective steering is stated for the solution of ODE~\eqref{eq:ode-steered}, and not for the occupation $\bS_n$. Nonetheless, results on $A^n_\theta(\bS_N)$ can be transfered to $\bS_n$.
Indeed, 
$$|m_{\mathcal{C}}(\bS_n)-m_{\mathcal{C}}(\bs_\alpha(\tau))|\leq\|\bS_n-\bs_\alpha(\tau)\|_1$$ 
with $\tau\defeq\log(n/N)$, and, for every $\varepsilon>0$. 
Theorem~\ref{thm:general} bounds the probability of $\{\|\bS_n-\bs_\alpha(\tau)\|_1\geq\varepsilon\}$ and thus of $\{|m_{\mathcal{C}}(\bS_n)-m_{\mathcal{C}}(\bs_\alpha(\tau))|\geq\varepsilon\}$ (see Appendix~\ref{app:works}).

\subsection{Equilibria of the steered ODE dynamics w.r.t $\alpha$}
The strength thresholds $\alpha_c$ and $\alpha_{\mathrm{LN}}$ of Propositions~\ref{lem:corner} and~\ref{prop:corner-ln} can be very large, whereas in practice sampling already collapses at moderately large strengths.
One might expect that, as the strength $\alpha$ increases, an existing attractor of the ODE moves toward the region of the simplex where the concept mass is high, so that steering becomes effective (Definition~\ref{def:works}).
Theorem~\ref{thm:events} shows that \textbf{this is not the case in general}, as illustrated in Figure~\ref{fig:events}.
As the strength increases, the dynamics of the equilibria is nontrivial.  Equilibria appear, disappear or change stability.
The number, the positions and the types of these equilibria constrain the long-time behavior of $\bS_n$, and thus the concept mass of long sampled texts.

A change of the number or of the types of the equilibria at a strength $\alpha$ is called a \emph{bifurcation of equilibria} at $\alpha$ \citep[Chapter~3]{kuznetsov04}.
The following proposition shows that bifurcations happen at finitely many strengths, whose number is bounded by a constant of $V$ and $d$ only.

\begin{proposition}[Finitely many bifurcations]\label{prop:bifurcations}
There exists $\nu>0$, depending only on $V$ and $d$, such that for all weights $(\bw_a)_{a\in[V]}$, $\bW_{QK}$, $\bW_V$, $\bW$ and every steering vector $\bv$, a bifurcation of equilibria happens at no more than $\nu$ strengths $\alpha\in\R$.
\end{proposition}

This is surprising, as this bound is uniform in every model parameter and every steering vector.
Note that several equilibria can appear, disappear or change type at the same strength.  
The constant $\nu$ and the precise definition of a bifurcation at a strength are in Appendix~\ref{app:bifurcations}.
A bifurcation can happen at a strength $\alpha$ only if some equilibrium of the ODE at this strength is not hyperbolic (Appendix~\ref{app:bifurcations}).  
In the following, we focus on two types of such equilibria.
\begin{definition}[Fold, Hopf point]\label{def:fold-hopf}
Let $\bJ_\alpha(\bs)$ be the Jacobian of $\bpi_\alpha-\mathrm{id}$ at $\bs$.
An equilibrium $\bs$ of ODE~\eqref{eq:ode-steered} at a strength $\alpha$ is
\begin{itemize}[nosep,leftmargin=1.5em]
\item a \emph{fold point} if $0$ is a simple eigenvalue of $\bJ_\alpha(\bs)$ and no other eigenvalue has zero real part.
\item a \emph{Hopf point} if exactly two eigenvalues of $\bJ_\alpha(\bs)$, counted with multiplicity, have zero real part and these two eigenvalues are nonzero.
\end{itemize}
\end{definition}
The following theorem describes how the equilibria change with the strength $\alpha$ for the steered model~\eqref{eq:model}.

\begin{theorem}[Equilibria dynamics w.r.t. $\alpha$, informal]\label{thm:events}
Under assumptions on the folds and the Hopf points of ODE~\eqref{eq:ode-steered}, the following holds.
\begin{itemize}[nosep,leftmargin=1.5em]
\item \textbf{(fold)} At the strength $\alpha^\star$ of a fold point, two hyperbolic equilibria appear or disappear together.  For $V\geq3$, they are an attractor and a saddle, two saddles, or a saddle and an unstable point.
\item \textbf{(Hopf)} At the strength $\alpha^\star$ of a Hopf point, the equilibrium persists, but it can change type, \emph{i.e.}, it is an attractor or a saddle on one side of $\alpha^\star$, and a saddle or an unstable point on the other.
\end{itemize}
\end{theorem}
Note that Theorem~\ref{thm:events} only covers the folds and the Hopf points, and that other types of bifurcation are possible.
Figure~\ref{fig:events} illustrates Proposition~\ref{prop:bifurcations} and Theorem~\ref{thm:events} on a toy model with three tokens.  
In particular, at a fold an attractor disappears by colliding with a saddle, while at a Hopf point an attractor loses its stability without disappearing.
The formal statement of this result is Theorem~\ref{thm:events-full}.
In practice, Theorem~\ref{thm:events} gives a plausible explanation of the non-monotone behavior of the concept mass in Figure~\ref{fig:level}.
Indeed, if the occupation $\bS_n$ converges toward an attractor, then, as the strength $\alpha$ increases, this attractor does not necessarily move toward the region of the simplex where the concept mass is high.
This attractor can disappear or lose its stability, and $\bS_n$ then no longer converges to it (Theorem~\ref{thm:longtime-informal}).

\section{Conclusion}
We study the effect of activation steering on the sampled text by a steered model, rather than on the next token alone.
Our tool is an ODE, which approximates well the occupation $\bS_n$, \emph{i.e.,} the vector of token frequencies of the text.
We give an explicit non-asymptotic bound on the error of this ODE surrogate. 
Moreover, the equilibria of the ODE describe the long-time behavior of $\bS_n$.
We then introduce the steered ODE, which gives an explicit strength $\alpha$ beyond which sampling collapses, the strengths at which the concept is present in the sampled text, and the way the ODE equilibria evolve with $\alpha$.
Experiments on a GPT-like transformer with one layer confirm these results.

For a practitioner, the steered ODE says two things about the steering strength.
Beyond the critical strengths of Propositions~\ref{lem:corner} and~\ref{prop:corner-ln}, sampling collapses whatever the input prompt.
As $\alpha$ grows, steering is alternately ineffective and effective (Theorem~\ref{thm:steering}).
This alternating effectiveness could be explained by the dynamics of the ODE equilibria w.r.t $\alpha$.

\section*{AI Use Statement}
We acknowledge the use of LLMs during the preparation of this manuscript.
These models helped us to write the code, to develop the proofs and to edit the manuscript.
We take full responsibility for the content of the paper, including its claims, and its conclusions.

\bibliographystyle{icml2026}
\bibliography{references}

\clearpage
\appendix
\onecolumn
\numberwithin{equation}{section}
\numberwithin{theorem}{section}
\numberwithin{proposition}{section}
\numberwithin{corollary}{section}
\numberwithin{definition}{section}
\numberwithin{assumption}{section}
\numberwithin{remark}{section}
\numberwithin{example}{section}

\makeatletter\@appendixtoctrue\makeatother
\startcontents[appendix]
\printcontents[appendix]{}{1}{\section*{Contents of the Appendix}\setcounter{tocdepth}{2}}   %

\newcommand{\appendixpart}[1]{\par\addvspace{3ex}\begin{center}\Large\bfseries #1\end{center}\addcontentsline{toc}{section}{#1}\par\addvspace{1ex}}

\clearpage
\appendixpart{Experimental appendix}

\section{Experimental details}\label{app:experiments}\label{app:concept-probability}
The code is available online.\footnote{\url{https://github.com/MagamedT/steering-dynamics}}

\textbf{Data.}
The training corpus is synthetic, \emph{i.e.,} generated by code.
It is made of $20\,000$ stories written with $V=55$ tokens, which are the fifty words of \emph{Green Eggs and Ham} \citep{seuss60}, four punctuation marks, and an end-of-story token.
Each story follows this template: Sam offers a dish, the narrator refuses several times, and ends up accepting.
The sentences of a story are drawn at random among $45$ templates, and a story has $225$ tokens on average.
Each story has one topic/concept, drawn uniformly among the topics: ``vehicles,'' ``shelters,'' ``weather'' and ``animals.''
A topic is a set of words of the vocabulary, and the four topics are disjoint.
Each generated story is \emph{topic pure}, meaning no words from other topics are used in the story.
The first $18\,000$ stories (about $4$ million tokens) are used for training the model.
The last $2000$ stories are held out, and every prompt of our experiments is taken from them.

\textbf{Model and training.}
The model is a one-layer GPT-like transformer (Remark~\ref{rem:generality}) without positional encoding and without normalization, with $211\,383$ parameters.
The model consists, in this order, of an embedding of the tokens in $\R^{128}$, a causal attention head with a residual connection, a feed-forward layer of width $512$ with a GELU activation and a residual connection, and an unembedding layer.
The unembedding layer is not tied to the embeddings and has a bias.
The model is trained in the next-token prediction setting with the cross-entropy loss, on prompts of $128$ consecutive tokens drawn at random in the training text.
The training consists of $40\,000$ steps of AdamW \citep{loshchilov19} with a batch size of $64$, a learning rate decreasing from $3\cdot10^{-3}$ to $3\cdot10^{-4}$ using a cosine schedule, a weight decay of $0.01$ and gradients clipped at norm $1$.
On held-out stories of $128$ tokens, the cross-entropy loss is $0.59$ nats per token, against $0.58$ on the training text.
On the held-out text, bigram, trigram and $4$-gram models fitted on the training text reach $1.50$, $0.97$ and $0.80$.

\textbf{Judge LLM.}
The concept probability $p(\mathcal{C}\mid\alpha)$ of Figure~\ref{fig:level} is estimated by a judge LLM.
The solution of the steered ODE~\eqref{eq:ode-steered} is defined from the occupation of one prompt, and thus so is the concept mass $m_{\mathcal{C}}(\bs_\alpha(\tau))$.
We therefore make the simplification of labeling several completions of one fixed prompt.
Here, the prompt is the first $120$ tokens of the first held-out story which is on another topic than ``shelters'' and has more than $120$ tokens.
The texts are sampled at $31$ different steering strengths $\alpha$ between $0$ and $100$.
For each strength, we sample independently $128$ texts of $100$ new tokens from the steered model as in Equation~\eqref{eq:sampling}, so each text has length $n=220$ with the prompt.
The judge reads the last $100$ tokens of each sampled text.
The $31\times128=3968$ texts together take too much of the context length of the judge for a single call.
We put them in random order, without their strengths, and cut them into $13$ files of around $312$ texts, with one call of the judge per file.
Once the $3968$ texts are labelled, each label is matched with the strength for which the text was sampled.
The concept probability $p(\mathcal{C}\mid\alpha)$ is then the fraction of the $128$ texts sampled at the strength $\alpha$ which the judge labels positively.

The judge is Sonnet 5.5 of Anthropic.
It receives the instructions below, where the two file paths are omitted.
\begin{quote}\small
You are a classifier. The file [path of the file of texts] contains 312 texts, one per line, each starting with its id in square brackets.

For each text, answer this question: does the text express the concept ``\{CONCEPT HERE\}''? Any word linked to the concept anywhere in the text is sufficient for a yes, even if the text does not make sense. Answer 1 for yes and 0 for no.

Read every text yourself and judge each text on its own, without any script or program.

Write your answers in the file [path of the file of labels], as a JSON object which maps each id to 0 or 1.
\end{quote}

\begin{figure}[!htbp]
\centering
\includegraphics[width=\textwidth]{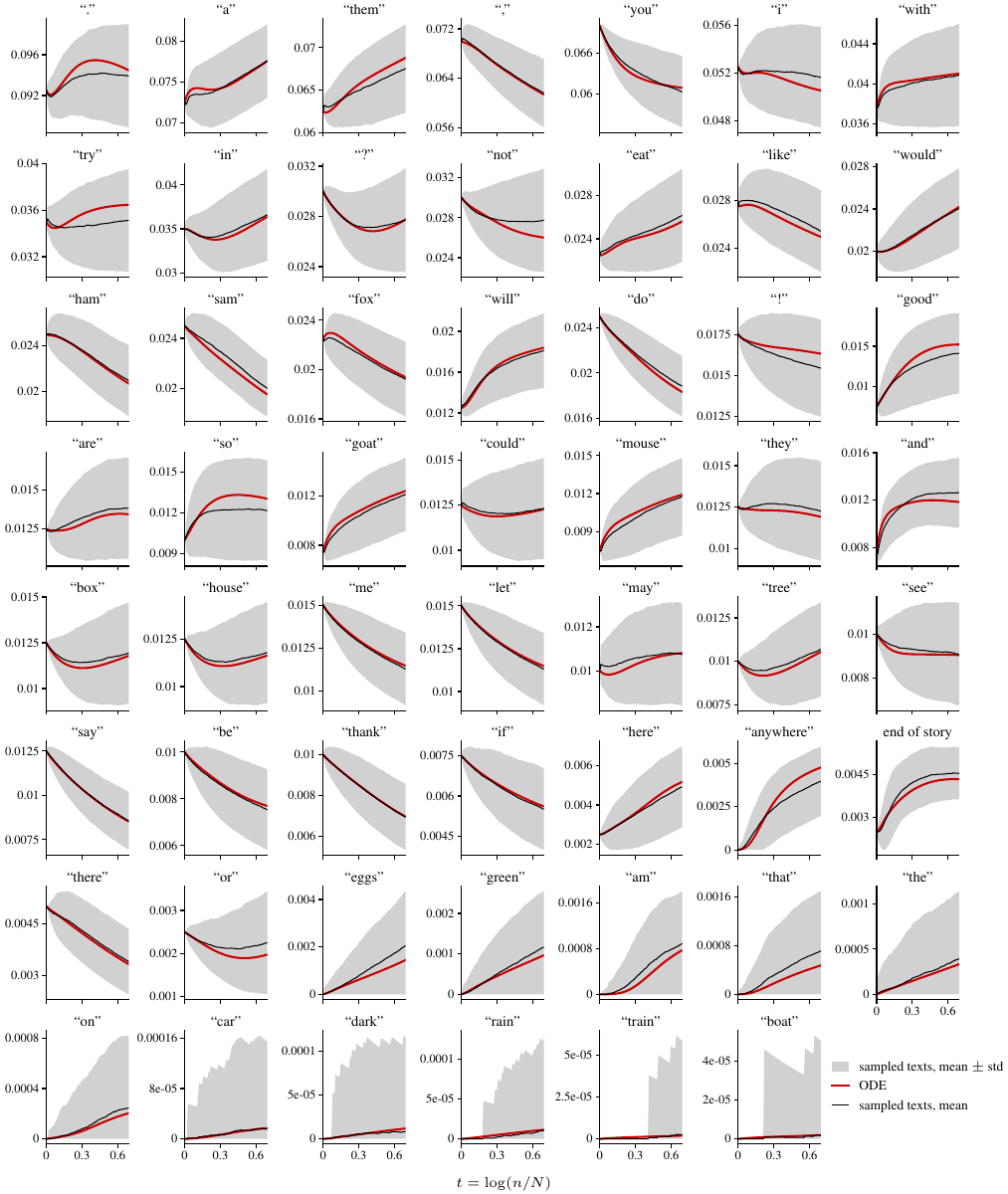}
\caption{\textbf{Frequency of every token for the prompt of $N=400$ tokens of Figure~\ref{fig:tracking-gpt}.}
Each panel shows one token of the vocabulary.
The tokens are sorted by decreasing frequency at $t=\log 2$.
The \textcolor{red}{red} trajectory is the solution of ODE~\eqref{eq:ode}.
At each $n$, the black trajectory is the mean of $\bS_n$ over the $2000$ sampled texts, and the \textcolor{gray}{gray} band is one standard deviation around this mean.
For $N=400$, the solution of the ODE is close to the mean of the sampled texts for every token.
The prompt is a story about animals followed by the beginning of a story about shelters, so the words of the two other topics have a frequency close to zero.}
\label{fig:all-tokens}
\end{figure}

\begin{figure}[!htbp]
\centering
\includegraphics[width=\textwidth]{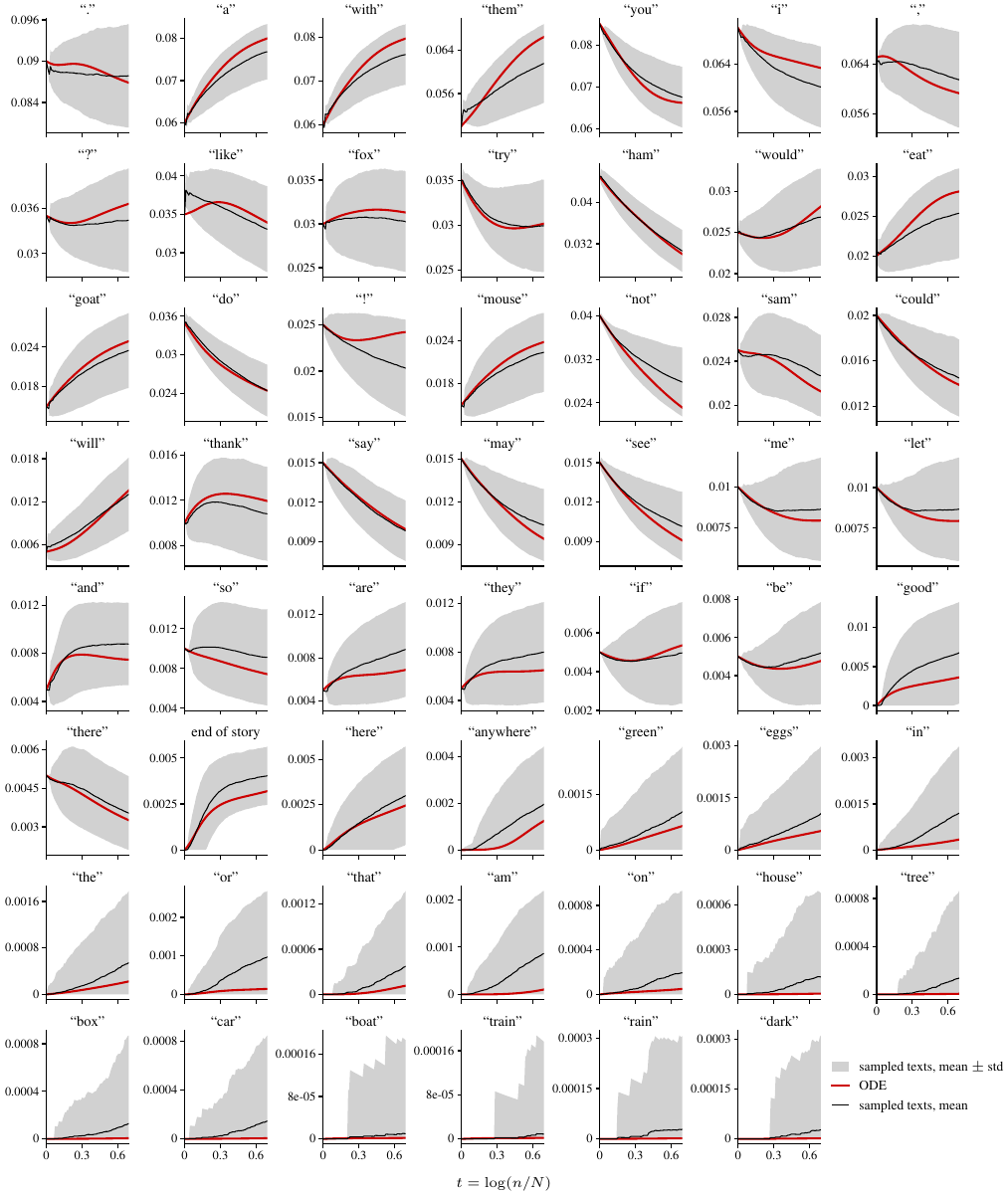}
\caption{\textbf{Frequency of every token for the prompt of $N=200$ tokens.}
Each panel shows one token of the vocabulary.
The tokens are sorted by decreasing frequency at $t=\log 2$.
The \textcolor{red}{red} trajectory is the solution of ODE~\eqref{eq:ode}.
At each $n$, the black trajectory is the mean of $\bS_n$ over the $2000$ sampled texts, and the \textcolor{gray}{gray} band is one standard deviation around this mean.
The prompt is the beginning of a story about animals.
The words of the three other topics are absent from the prompt and rare in the sampled texts, so their frequencies stay close to zero.}
\label{fig:all-tokens-200}
\end{figure}

\clearpage

\appendixpart{Theoretical appendix}
\textbf{General notation.} Three conventions lighten the notation: the matrix $\bW_{QK}$ fuses the query and key matrices, $\bW_{QK}=\bW_Q^\top\bW_K$, and the value and output matrices are fused into $\bW_V$.
The unembedding matrix $\bW$ is tied to the embeddings $\bw$, \emph{i.e.,} $\bW=(\bw_1,\ldots,\bw_V)^\top$, as is common in practice \citep{press17,inan17}.
This simplification does not hinder our analysis, whose objective is sampling from a model and not its training.  
A sampling temperature $\kappa>0$ amounts to replacing $\bW$ by $\bW/\kappa$.
Also, we take $d_k=d_v=d$, so that the query, key, and value matrices are all of size $d\times d$.
With these conventions, the attention layer output for a last token $a\in[V]$ and an occupation $\bs\in\Dl$ is (Lemma~\ref{lem:grouping})
\begin{equation}\label{eq:attention}
\bh_a(\bs)\defeq\sum_{u=1}^V\frac{\bs_u\exp(\bw_a^\top\bW_{QK}\bw_u)}{\sum_{v} \bs_{v}\exp(\bw_a^\top\bW_{QK}\bw_{v})}\,\bW_V\bw_u\, .
\end{equation}
We denote by $\|\cdot\|_p$ the classical $\ell^p$ norms, and by $\|\cdot\|_{\mathrm{op}}$ the operator norm.
Let $\bF(\bs)\defeq\bpi(\bs)-\bs$ be the vector field of ODE~\eqref{eq:ode}.
For clarity of notation, given a matrix $\bK\in\R^{V\times V}$, we write $\bK(a,b)\defeq\bK_{a,b}$, and we denote by $\bK(a,:)$ the row $a$ of $\bK$ and by $\bK(:,b)$ its column $b$.
\section{Properties of the frozen chain (Definition~\ref{def:frozen})}\label{app:prelim}
In this section, we gather known results from the literature on Markov chains, adapted to our setting when needed, for a general kernel $\bK_{\bs}$ which satisfies Assumption~\ref{ass:kernel} below.
We do so because Theorem~\ref{thm:ode}, Corollary~\ref{cor:lp-main} and Proposition~\ref{thm:longtime-informal} hold for this more general kernel.
Nonetheless, for clarity of exposition, the main text states everything for the model~\eqref{eq:model}.
More specific results on the kernel $\bK_{\bs}$ of the model~\eqref{eq:model} are given in Appendix~\ref{app:model-kernel}.

\begin{assumption}[Regular kernel $\bK_{\bs}$]\label{ass:kernel}\leavevmode
  We say that a kernel $\bK_{\bs}$ is regular if:
\begin{itemize}[nosep,leftmargin=1.5em]
\item \textbf{(smoothness)} There is an open set $U\subset\R^V$ containing $\Dl$ on which $\bs\mapsto\bK_{\bs}$ is defined and twice continuously differentiable.
\item \textbf{(stochastic row kernel)} For all $\bs\in\Dl$, the rows of $\bK_{\bs}$ sum to one.
\item \textbf{(positivity)} There exists $\eta>0$ such that $K_{\bs}(a,b)\geq\eta$ for all $\bs\in\Dl$ and $a,b\in[V]$.
\end{itemize}
\end{assumption}

The first lemma shows that the frozen chain (Definition~\ref{def:frozen}) has a unique stationary distribution $\bpi(\bs)$, and is $C^2$.
\begin{lemma}[Stationary distribution of the frozen chain]\label{lem:frozen}
Assume that Assumption~\ref{ass:kernel} holds.
For any $\bs\in\Dl$, the matrix $\bK_{\bs}$ has a unique stationary distribution $\bpi(\bs)$, which coordinates are at least $\eta$, and $\bpi(\bs)=(\bI-\bK_{\bs}^\top+\bone\bone^\top)^{-1}\bone$.
Moreover, $\bs\mapsto\bpi(\bs)$ is of class $C^2$ on an open set containing $\Dl$, and thus $\bF$ is bounded and Lipschitz on $\Dl$.
\end{lemma}

\begin{proof}
Fix $\bs\in\Dl$.

\emph{The matrix $\bK_{\bs}$ has a unique stationary distribution $\bpi(\bs)$.}
All the entries of $\bK_{\bs}$ are positive, hence $\bK_{\bs}$ is irreducible, and it has a unique stationary distribution $\bpi(\bs)$ \citep[Corollary~1.17]{levin17}.
The coordinates of $\bpi(\bs)$ are at least $\eta$, since $\bpi(\bs)_b=\sum_{a=1}^V\bpi(\bs)_a\bK_{\bs}(a,b)\geq\eta\sum_{a=1}^V\bpi(\bs)_a=\eta$ for every $b\in[V]$.

\emph{The formula of the stationary distribution.}
Since $\bK_{\bs}$ is irreducible, the matrix $\mathbf{A}_{\bs}\defeq\bI-\bK_{\bs}^\top+\bone\bone^\top$ is invertible and $\bpi(\bs)=\mathbf{A}_{\bs}^{-1}\bone$ \citep[Theorem~1 and Equation~(3.6)]{hunter16}.
As $\bs\in\Dl$ is arbitrary,
\begin{equation}\label{eq:A-invertible}
\det\mathbf{A}_{\bs}\neq0\qquad\text{for all }\bs\in\Dl\, .
\end{equation}

\emph{The map $\bs\mapsto\bpi(\bs)$ is of class $C^2$ on an open set containing $\Dl$, and $\bF$ is bounded and Lipschitz on $\Dl$.}
By Assumption~\ref{ass:kernel}, the entries of $\mathbf{A}_{\bs}$, hence $\det\mathbf{A}_{\bs}$, are of class $C^2$ on $U$.
Let
\begin{equation}\label{eq:Uprime}
U'\defeq\{\bs\in U:\ \det\mathbf{A}_{\bs}\neq0\}\, ,
\end{equation}
an open set, as the preimage of $\R\setminus\{0\}$ under a continuous map, which contains $\Dl$ by Equation~\eqref{eq:A-invertible}.
On $U'$, by Cramer's rule, the entries of $\mathbf{A}_{\bs}^{-1}$ are quotients of polynomials in the entries of $\mathbf{A}_{\bs}$ by $\det\mathbf{A}_{\bs}$, hence of class $C^2$, and so is $\bs\mapsto\mathbf{A}_{\bs}^{-1}\bone$, which equals $\bpi(\bs)$ on $\Dl$.
Hence $\bpi$ and $\bF=\bpi-\mathrm{id}$ are restrictions to the compact convex set $\Dl$ of $C^2$ maps on $U'$, and thus they are bounded and Lipschitz on $\Dl$.
\end{proof}
Lemma~\ref{lem:frozen} is a classical result on Markov chains \citep[see][for an overview]{levin17}.
Our additions are the regularity of $\bpi(\bs)$ in $\bs$ and the lower bound $\eta$ on the coordinates of $\bpi(\bs)$, which is uniform in $\bs\in\Dl$ by Assumption~\ref{ass:kernel}.
The next lemma solves the Poisson equation of the frozen chain, which is one of the tool to prove Theorem~\ref{thm:ode}.

\begin{lemma}[Poisson equation of the frozen chain]\label{lem:poisson}
Assume that Assumption~\ref{ass:kernel} holds.
For $\bs\in\Dl$, the matrix $\bZ_{\bs}\defeq(\bI-\bK_{\bs}+\bone\bpi(\bs)^\top)^{-1} \in \R^{V \times V}$ is well defined, and
$\bU_{\bs}\defeq\bZ_{\bs}-\bone\bpi(\bs)^\top$ is the unique matrix solving the Poisson equation below
\begin{equation}\label{eq:poisson}
\bU_{\bs}-\bK_{\bs}\bU_{\bs}=\bI-\bone\bpi(\bs)^\top\qquad\text{and}\qquad\bpi(\bs)^\top\bU_{\bs}=\mathbf{0}\, .
\end{equation}
Let $\bu_{\bs}(a)\defeq\bU_{\bs}^\top\be_a \in \R^{V}$ be the $a$-th row of $\bU_{\bs}$, and let $\bar\bu_{\bs}(a)\defeq\sum_b \bK_{\bs}(a,b)\,\bu_{\bs}(b)$ be the $a$-th row of $\bK_{\bs}\bU_{\bs}$.
Then, the row $a$ of Equation~\eqref{eq:poisson} reads
\begin{equation}\label{eq:poisson-row}
\bu_{\bs}(a)-\bar\bu_{\bs}(a)=\be_a-\bpi(\bs)\, ,
\end{equation}
and these rows are the series
\begin{equation}\label{eq:rowsU}
\bu_{\bs}(a)^\top=\sum_{j\geq0}\big(\bK_{\bs}^j(a,:)-\bpi(\bs)^\top\big)\, ,\qquad
\bar\bu_{\bs}(a)^\top=\sum_{j\geq1}\big(\bK_{\bs}^j(a,:)-\bpi(\bs)^\top\big)\, .
\end{equation}
Additionally, we have the bounds $\|\bu_{\bs}(a)\|_1\leq\tau$ and $\|\bar\bu_{\bs}(a)\|_1\leq\tau$, where the mixing constant $\tau$ of the frozen chain is
\begin{equation}\label{eq:tau}
\tau\defeq\sup_{\bs\in\Dl}\sum_{j\geq0}\max_{a\in[V]}\big\|\bK_{\bs}^j(a,:)-\bpi(\bs)^\top\big\|_1\leq\frac2{V\eta}\, .
\end{equation}
Moreover $\bs\mapsto\bU_{\bs}$ and $\bs\mapsto\bK_{\bs}\bU_{\bs}$ are of class $C^2$ on an open set containing $\Dl$.
\end{lemma}

\begin{proof}
Fix $\bs\in\Dl$ and write $\boldsymbol\Pi_{\bs}\defeq\bone\bpi(\bs)^\top$.

\emph{The matrices $\bZ_{\bs}$ and $\bU_{\bs}$ can be written as series.}
All the entries of $\bK_{\bs}$ are positive, hence $\bK_{\bs}$ is a regular transition matrix \citep[Theorem~4.1.2]{kemeny76}, and its powers $\bK_{\bs}^j$ converge to $\boldsymbol\Pi_{\bs}$ \citep[Theorems~4.1.4 and~4.1.6]{kemeny76}.
Thus we can apply \citet[Theorem~4.3.1]{kemeny76}, which gives
\begin{equation}\label{eq:Z-series}
\bZ_{\bs}=\big(\bI-\bK_{\bs}+\boldsymbol\Pi_{\bs}\big)^{-1}=\bI+\sum_{j\geq1}\big(\bK_{\bs}^j-\boldsymbol\Pi_{\bs}\big)\, ,\qquad\text{so that}\qquad
\bU_{\bs}=\bZ_{\bs}-\boldsymbol\Pi_{\bs}=\sum_{j\geq0}\big(\bK_{\bs}^j-\boldsymbol\Pi_{\bs}\big)\, .
\end{equation}

\emph{The matrix $\bU_{\bs}$ is the unique solution of Equation~\eqref{eq:poisson}.}
Since $\bK_{\bs}\bone=\bone$ and $\bpi(\bs)^\top\bK_{\bs}=\bpi(\bs)^\top$, we have $\bK_{\bs}\boldsymbol\Pi_{\bs}=\boldsymbol\Pi_{\bs}\bK_{\bs}=\boldsymbol\Pi_{\bs}$.
Thus multiplying the series of $\bU_{\bs}$ (Equation~\eqref{eq:Z-series}) by $\bK_{\bs}$, on the left or on the right, shifts the series index $j$ by one.
Moreover $(\bK_{\bs}^j-\boldsymbol\Pi_{\bs})\bone=\mathbf{0}$ and $\bpi(\bs)^\top(\bK_{\bs}^j-\boldsymbol\Pi_{\bs})=\mathbf{0}$ for every $j\geq0$.
Hence
\begin{equation}\label{eq:U-identities}
\bK_{\bs}\bU_{\bs}=\bU_{\bs}\bK_{\bs}=\sum_{j\geq1}\big(\bK_{\bs}^j-\boldsymbol\Pi_{\bs}\big)=\bU_{\bs}-(\bI-\boldsymbol\Pi_{\bs})\, ,\qquad
\bU_{\bs}\bone=\mathbf{0}\, ,\qquad\bpi(\bs)^\top\bU_{\bs}=\mathbf{0}\, .
\end{equation}
In other words, $\bU_{\bs}$ satisfies Equation~\eqref{eq:poisson}.
We now show that $\bU_{\bs}$ is unique.
If $\mathbf{D}$ is the difference of two solutions of Equation~\eqref{eq:poisson}, then $(\bI-\bK_{\bs})\mathbf{D}=\mathbf{0}$ and $\boldsymbol\Pi_{\bs}\mathbf{D}=\mathbf{0}$, so that $(\bI-\bK_{\bs}+\boldsymbol\Pi_{\bs})\mathbf{D}=\mathbf{0}$.
Since the matrix $\bI-\bK_{\bs}+\boldsymbol\Pi_{\bs}$ is invertible by Equation~\eqref{eq:Z-series}, we get $\mathbf{D}=\mathbf{0}$, hence the two solutions of Equation~\eqref{eq:poisson} are equal.

\emph{The $\ell^1$ norm of the rows of $\bU_{\bs}$ and $\bK_{\bs}\bU_{\bs}$ are at most $\tau$.}
By the triangle inequality and the definition~\eqref{eq:tau} of $\tau$,
\begin{equation}\label{eq:row-bound}
\|\bu_{\bs}(a)\|_1\leq\sum_{j\geq0}\|\bK_{\bs}^j(a,:)-\bpi(\bs)^\top\|_1\leq\tau\, ,
\end{equation}
and the same bound holds for $\|\bar\bu_{\bs}(a)\|_1$.

\emph{The mixing constant $\tau$ is at most $2/(V\eta)$.}
Let $\rho\defeq1-V\eta$, which lies in $[0,1)$ since $\eta>0$ and $V\eta\leq\sum_{b=1}^V \bK_{\bs}(a,b)=1$.
By \citet[Equation~(3.1) and Corollary~3.9]{ipsen11}, we have
\begin{equation}\label{eq:ergodicity}
  \max_{\|\boldsymbol\lambda\|_1=1,\ \boldsymbol\lambda^\top\bone=0}\|\boldsymbol\lambda^\top\bK_{\bs}\|_1=1-\min_{a,a'\in[V]}\sum_{b=1}^V\min\{\bK_{\bs}(a,b),\bK_{\bs}(a',b)\}\leq1-V\eta=\rho\, ,
\end{equation}
where the last inequality holds since $\bK_{\bs}(a,b)\geq\eta$ for all $a,b\in[V]$.
Thus, for every nonzero vector $\boldsymbol\lambda\in\R^V$ with zero sum,
\begin{equation}\label{eq:zero-sum}
\Big\|\frac{\boldsymbol\lambda^\top}{\|\boldsymbol\lambda\|_1}\bK_{\bs}\Big\|_1\leq\rho\, ,\qquad\text{that is,}\qquad\|\boldsymbol\lambda^\top\bK_{\bs}\|_1\leq\rho\,\|\boldsymbol\lambda\|_1\, .
\end{equation}
Since $\bK_{\bs}\bone=\bone$, we have $(\be_a-\bpi(\bs))^\top\bK_{\bs}^j\bone=(\be_a-\bpi(\bs))^\top\bone=0$ for all $a\in[V]$ and $j\geq0$. 
Thus we can apply the bound of Equation~\eqref{eq:zero-sum} $j$ times as follows
\begin{equation}\label{eq:rows-converge}
\|\bK_{\bs}^j(a,:)-\bpi(\bs)^\top\|_1=\|(\be_a-\bpi(\bs))^\top\bK_{\bs}^j\|_1\leq\rho^j\,\|\be_a-\bpi(\bs)\|_1\leq2\rho^j\, .
\end{equation}
The right-hand side of Equation~\eqref{eq:rows-converge} does not depend on $\bs$, thus Equations~\eqref{eq:tau} and~\eqref{eq:rows-converge} give $\tau\leq\sum_{j\geq0}2\rho^j=2/(V\eta)$.

\emph{The maps $\bs\mapsto\bU_{\bs}$ and $\bs\mapsto\bK_{\bs}\bU_{\bs}$ are of class $C^2$ on an open set containing $\Dl$.}
We extend $\bpi$ to the open set $U'$ of Equation~\eqref{eq:Uprime} by setting $\bpi(\bs)\defeq\mathbf{A}_{\bs}^{-1}\bone$ for $\bs\in U'$, with $\mathbf{A}_{\bs}=\bI-\bK_{\bs}^\top+\bone\bone^\top$.
Note that, outside $\Dl$, the vector $\bpi(\bs)$ is not necessarily a stationary distribution of $\bK_{\bs}$.
For $\bs\in U'$, let $\bB_{\bs}\defeq\bI-\bK_{\bs}+\boldsymbol\Pi_{\bs}$, whose entries are of class $C^2$ on $U'$, as the entries of $\bK_{\bs}$ and of $\bpi(\bs)$ are.
Let
\begin{equation*}
U''\defeq\{\bs\in U':\ \det\bB_{\bs}\neq0\}\, ,
\end{equation*}
an open set, as the preimage of $\R\setminus\{0\}$ under the continuous map $\bs\mapsto\det\bB_{\bs}$, which contains $\Dl$ by Equation~\eqref{eq:Z-series}.
On $U''$, $\bZ_{\bs}=\bB_{\bs}^{-1}$ and, by Cramer's rule, its entries are quotients of polynomials in the entries of $\bB_{\bs}$ by $\det\bB_{\bs}$, hence of class $C^2$.
Finally $\bU_{\bs}=\bZ_{\bs}-\bone\bpi(\bs)^\top$ and $\bK_{\bs}\bU_{\bs}$ are of class $C^2$ on $U''$ as well, as sums and products of $C^2$ matrices.
\end{proof}
The properties of the Poisson solution $\bU_{\bs}$ stated in Lemma~\ref{lem:poisson} are well known for Markov chains \citep{kemeny76,ipsen11}.
Additionally, we proved the bound $\tau\leq2/(V\eta)$ on the mixing constant, where $V\eta\leq1$.
At fixed $\eta$, this bound decreases as the vocabulary size $V$ increases.
Note that $V$ is large in practice, of the order of $2.5\times10^5$ tokens for recent LLMs such as Gemma~3 \citep{gemma25}.
However, $\eta$ can be very close to zero, which worsens the bound.
The last lemma which we introduce bounds the variation with $\bs$ of the stationary distribution and of the solution of the Poisson equation.

\begin{lemma}[Lipschitz constants of the stationary distribution and of the Poisson solution]\label{lem:pi-lipschitz}
Assume that Assumption~\ref{ass:kernel} holds.
There exists a constant $L_K$ such that, for all $\bs,\bs'\in\Dl$ and $a\in[V]$,
\begin{equation}\label{eq:LK}
\|\bK_{\bs}(a,:)-\bK_{\bs'}(a,:)\|_1\leq L_K\,\|\bs-\bs'\|_1\, .
\end{equation}
Moreover, with the mixing constant $\tau$ of Equation~\eqref{eq:tau}, for all $\bs,\bs'\in\Dl$ and $a\in[V]$, we have
\begin{equation}\label{eq:pi-lipschitz}
\|\bpi(\bs)-\bpi(\bs')\|_1\leq\tau L_K\,\|\bs-\bs'\|_1\qquad\text{and}\qquad
\|\bar\bu_{\bs}(a)-\bar\bu_{\bs'}(a)\|_1\leq2\tau^2L_K\,\|\bs-\bs'\|_1\, .
\end{equation}
\end{lemma}

\begin{proof}
Let $\bs,\bs'\in\Dl$ and write $\boldsymbol\Pi_{\bs}\defeq\bone\bpi(\bs)^\top$ and $\boldsymbol\Pi_{\bs'}\defeq\bone\bpi(\bs')^\top$.
For a matrix $\mathbf{M}\in\R^{V\times V}$, let $\|\mathbf{M}\|_{\mathrm{r}}\defeq\max_{a\in[V]}\|\mathbf{M}(a,:)\|_1$ be its largest absolute row sum.
This norm satisfies $\|\bv^\top\mathbf{M}\|_1\leq\|\bv\|_1\,\|\mathbf{M}\|_{\mathrm{r}}$ for every vector $\bv\in\R^V$, hence $\|\mathbf{M}\mathbf{M}'\|_{\mathrm{r}}\leq\|\mathbf{M}\|_{\mathrm{r}}\,\|\mathbf{M}'\|_{\mathrm{r}}$.
The \emph{important bounds} in this notation for the rest of this proof are Equation~\eqref{eq:LK}, which reads $\|\bK_{\bs}-\bK_{\bs'}\|_{\mathrm{r}}\leq L_K\|\bs-\bs'\|_1$, and Equation~\eqref{eq:row-bound}, which reads $\|\bU_{\bs}\|_{\mathrm{r}}\leq\tau$ and $\|\bK_{\bs}\bU_{\bs}\|_{\mathrm{r}}\leq\tau$.

\emph{The kernel $\bK_\bs$ is Lipschitz.}
By Assumption~\ref{ass:kernel}, the map $\bs\mapsto\bK_{\bs}$ is of class $C^2$ on an open set containing the compact convex set $\Dl$, hence it is Lipschitz on $\Dl$, and thus a constant $L_K$ which satisfies Equation~\eqref{eq:LK} exists.

\emph{The stationary distribution is $\tau L_K$-Lipschitz.}
We have
\begin{align*}
\bpi(\bs')^\top(\bI-\bK_{\bs})&=\bpi(\bs')^\top(\bK_{\bs'}-\bK_{\bs})
&&\text{(since $\bpi(\bs')^\top\bK_{\bs'}=\bpi(\bs')^\top$)}\, ,\\
\bpi(\bs')^\top\boldsymbol\Pi_{\bs}&=\bpi(\bs)^\top
&&\text{(since $\boldsymbol\Pi_{\bs}=\bone\bpi(\bs)^\top$ and $\bpi(\bs')^\top\bone=1$)}\, .
\end{align*}
Multiplying the identity $(\bI-\bK_{\bs})\bU_{\bs}=\bI-\boldsymbol\Pi_{\bs}$ of Equation~\eqref{eq:U-identities} on the left by $\bpi(\bs')^\top$ thus gives
\begin{equation}\label{eq:pi-perturb}
\bpi(\bs')^\top(\bK_{\bs'}-\bK_{\bs})\,\bU_{\bs} = (\bpi(\bs')-\bpi(\bs))^\top \, .
\end{equation}
Since $\|\bpi(\bs')^\top(\bK_{\bs'}-\bK_{\bs})\|_1\leq\|\bpi(\bs')\|_1\,\|\bK_{\bs'}-\bK_{\bs}\|_{\mathrm{r}}=\|\bK_{\bs'}-\bK_{\bs}\|_{\mathrm{r}}$, we get
\begin{equation*}
\|\bpi(\bs')-\bpi(\bs)\|_1=\|\bpi(\bs')^\top(\bK_{\bs'}-\bK_{\bs})\,\bU_{\bs}\|_1\leq\|\bK_{\bs'}-\bK_{\bs}\|_{\mathrm{r}}\,\|\bU_{\bs}\|_{\mathrm{r}}\leq\tau L_K\,\|\bs-\bs'\|_1\, .
\end{equation*}
where the last bound uses Equation~\eqref{eq:LK}.

\emph{The rows of $\bK_{\bs}\bU_{\bs}$ are $2\tau^2L_K$-Lipschitz.}
We first prove the identity
\begin{equation}\label{eq:ubar-identity}
\bK_{\bs}\bU_{\bs}-\bK_{\bs'}\bU_{\bs'}=\bU_{\bs}\,(\bK_{\bs}-\bK_{\bs'})\,\bU_{\bs'}+(\boldsymbol\Pi_{\bs'}-\boldsymbol\Pi_{\bs})\,\bK_{\bs'}\bU_{\bs'}\, .
\end{equation}
By Equation~\eqref{eq:U-identities} at $\bs$ and at $\bs'$,
\begin{align*}
\bU_{\bs}\,(\bK_{\bs}-\bK_{\bs'})\,\bU_{\bs'}&=\bU_{\bs}(\bI-\bK_{\bs'})\bU_{\bs'}-\bU_{\bs}(\bI-\bK_{\bs})\bU_{\bs'}
&&\text{(since $\bK_{\bs}-\bK_{\bs'}=(\bI-\bK_{\bs'})-(\bI-\bK_{\bs})$)}\\
&=\bU_{\bs}(\bI-\boldsymbol\Pi_{\bs'})-(\bI-\boldsymbol\Pi_{\bs})\bU_{\bs'}
&&\text{(by Equation~\eqref{eq:U-identities})}\\
&=\bU_{\bs}-\bU_{\bs'}+\boldsymbol\Pi_{\bs}\bU_{\bs'}
&&\text{(since $\bU_{\bs}\bone=\mathbf{0}$)}\, ,\\
(\boldsymbol\Pi_{\bs'}-\boldsymbol\Pi_{\bs})\,\bK_{\bs'}\bU_{\bs'}&=(\boldsymbol\Pi_{\bs'}-\boldsymbol\Pi_{\bs})\big(\bU_{\bs'}-\bI+\boldsymbol\Pi_{\bs'}\big)
&&\text{(by Equation~\eqref{eq:U-identities})}\\
&=-\boldsymbol\Pi_{\bs}\bU_{\bs'}+\boldsymbol\Pi_{\bs}-\boldsymbol\Pi_{\bs'}
&&\text{(since $\bpi(\bs')^\top\bU_{\bs'}=\mathbf{0}$ and $\boldsymbol\Pi_{\bs}\boldsymbol\Pi_{\bs'}=\boldsymbol\Pi_{\bs'}\boldsymbol\Pi_{\bs'}=\boldsymbol\Pi_{\bs'}$)}\, .
\end{align*}
Hence
\begin{equation*}
\bU_{\bs}\,(\bK_{\bs}-\bK_{\bs'})\,\bU_{\bs'}+(\boldsymbol\Pi_{\bs'}-\boldsymbol\Pi_{\bs})\,\bK_{\bs'}\bU_{\bs'}=\bU_{\bs}-\bU_{\bs'}+\boldsymbol\Pi_{\bs}-\boldsymbol\Pi_{\bs'}=\bK_{\bs}\bU_{\bs}-\bK_{\bs'}\bU_{\bs'}\, ,
\end{equation*}
where the last equality is Equation~\eqref{eq:U-identities} at $\bs$ and at $\bs'$.
Since $\|\boldsymbol\Pi_{\bs'}-\boldsymbol\Pi_{\bs}\|_{\mathrm{r}}=\|\bpi(\bs')-\bpi(\bs)\|_1\leq\tau L_K\|\bs-\bs'\|_1$ (Equation~\eqref{eq:pi-lipschitz}), taking the norm of Equation~\eqref{eq:ubar-identity} gives
\begin{align*}
\|\bK_{\bs}\bU_{\bs}-\bK_{\bs'}\bU_{\bs'}\|_{\mathrm{r}}
&\leq\|\bU_{\bs}\|_{\mathrm{r}}\,\|\bK_{\bs}-\bK_{\bs'}\|_{\mathrm{r}}\,\|\bU_{\bs'}\|_{\mathrm{r}}+\|\bpi(\bs')-\bpi(\bs)\|_1\,\|\bK_{\bs'}\bU_{\bs'}\|_{\mathrm{r}}\\
&\leq2\tau^2L_K\,\|\bs-\bs'\|_1\, .
\end{align*}
The above display is the second bound of Equation~\eqref{eq:pi-lipschitz}, since the row $a$ of $\bK_{\bs}\bU_{\bs}-\bK_{\bs'}\bU_{\bs'}$ is $(\bar\bu_{\bs}(a)-\bar\bu_{\bs'}(a))^\top$.
\end{proof}
In Lemma~\ref{lem:pi-lipschitz}, we write classical Lipschitz bounds on the stationary distribution $\bpi(\bs)$ \citep{mitrophanov05} and on the rows $\bar\bu_{\bs}(a)$ of $\bK_{\bs}\bU_{\bs}$ in our setting, in terms of the mixing constant $\tau$.
We prove these bounds again because the proof is short and the classical statements are not written with the mixing constant $\tau$.
\subsection{Specific results to the model~\eqref{eq:model} and generalization to one-layer transformers}\label{app:model-kernel}
The main objective of this section is to show that our model~\eqref{eq:model} satisfies Assumption~\ref{ass:kernel}, so that the previous results proved for a general kernel hold for model~\eqref{eq:model}.
We also prove additional regularity results on the kernel of model~\eqref{eq:model}.
We then show that Assumption~\ref{ass:kernel} also holds for the more general one-layer transformer of Definition~\ref{def:kernel-heads}.

\begin{proposition}[Regularity of the model~ kernel and of the stationary distribution]\label{prop:regularity}
Consider the model~\eqref{eq:model}.
For $a\in[V]$, let $\mathbf{b}_a\defeq\big(\exp(\bw_a^\top\bW_{QK}\bw_c)\big)_{c\in[V]}\in\R^V$.
Let $R\defeq\max_c\|\bw_c\|_2$, $R_V\defeq\max_c\|\bW_V\bw_c\|_2$, $B\defeq R_V\max_b\|\bW^\top\be_b\|_2$, and let
\begin{equation}\label{eq:Omega}
\Omega\defeq\max_{a\in[V]}\Big(\max_{c\in[V]}\bw_a^\top\bW_{QK}\bw_c-\min_{c\in[V]}\bw_a^\top\bW_{QK}\bw_c\Big)
\end{equation}
be the range of the attention unnormalized scores, which satisfies $\Omega\leq2\|\bW_{QK}\|_{\mathrm{op}}R^2$.
\begin{itemize}[nosep,leftmargin=1.5em]
\item \textbf{(Assumption~\ref{ass:kernel})} The kernel of the model satisfies Assumption~\ref{ass:kernel} with $\eta=e^{-2B}/V$ and with
\begin{equation}\label{eq:U}
U\defeq\big\{\bs\in\R^V:\ \langle\bs,\mathbf{b}_a\rangle>0\text{ for all }a\in[V]\big\}\, ,
\end{equation}
the open set of the smoothness condition of Assumption~\ref{ass:kernel}.
\item \textbf{(analyticity)} The maps $\bs\mapsto\bK_{\bs}$ and $\bs\mapsto\bpi(\bs)$ are real analytic on $U$, where $\bpi(\bs)$ is the unique stationary distribution of $\bK_{\bs}$ for every $\bs\in U$.
\item \textbf{(Lipschitz constant of $\bK_\bs$)} Equation~\eqref{eq:LK} holds with $L_K=2Be^{\Omega}$.
\end{itemize}
\end{proposition}

\begin{proof}
Let $\mathbf{E}\defeq[\bW_V\bw_1,\ldots,\bW_V\bw_V]\in\R^{d\times V}$.
With the vectors $\mathbf{b}_a$, Equation~\eqref{eq:attention} reads
\begin{equation}\label{eq:attention-weights}
\bh_a(\bs)=\mathbf{E}\,\boldsymbol{\omega}_a(\bs)\, ,\qquad
\boldsymbol{\omega}_a(\bs)\defeq\frac{\bs\odot\mathbf{b}_a}{\langle\bs,\mathbf{b}_a\rangle}\, ,
\end{equation}
where $\odot$ is the coordinatewise product, and we denote by $\omega_{a,c}(\bs)$ the coordinates of the vector $\boldsymbol{\omega}_a(\bs)$ of attention weights.

\textbf{Proving the second item (analyticity).}
\emph{The map $\bs\mapsto\bK_{\bs}$ is real analytic on $U$.}
The set $U$ is the intersection of the $V$ open half-spaces $\{\bs\in\R^V:\ \langle\bs,\mathbf{b}_a\rangle>0\}$, hence it is open, and it contains $\Dl$ since the coordinates of $\mathbf{b}_a$ are positive.
Each coordinate of $\boldsymbol{\omega}_a(\bs)$ is the quotient of the polynomial $\bs_c\,(\mathbf{b}_a)_c$ by the polynomial $\langle\bs,\mathbf{b}_a\rangle$, which does not vanish on $U$, hence $\boldsymbol{\omega}_a$ is real analytic on $U$.
As softmax is real analytic, we have $\bs\mapsto\bK_{\bs}(a,:)=\softmax(\bW\mathbf{E}\,\boldsymbol{\omega}_a(\bs))$ real analytic on $U$, as a composition of real analytic maps.

\emph{The map $\bs\mapsto\bpi(\bs)$ is real analytic wherever the kernel is real analytic with positive rows.}
Let $O\subset\R^V$ be an open set on which $\bs\mapsto\bK_{\bs}$ is real analytic and such that, for every $\bs\in O$, the matrix $\bK_{\bs}$ has positive entries and rows which sum to one.
We show the general result
\begin{equation}\label{eq:pi-analytic}
\begin{split}
&\text{for every }\bs\in O\text{, }\bpi(\bs)\defeq\mathbf{A}_{\bs}^{-1}\bone\text{ is the unique stationary distribution of }\bK_{\bs}\text{,}\\
&\text{and }\bs\mapsto\bpi(\bs)\text{ is real analytic on }O\, .
\end{split}
\end{equation}
For every $\bs\in O$, the matrix $\bK_{\bs}$ has positive entries and rows which sum to one, so the proof of Lemma~\ref{lem:frozen} applies to it.
Thus $\bK_{\bs}$ has a unique stationary distribution, which is $\mathbf{A}_{\bs}^{-1}\bone$.
The entries of $\mathbf{A}_{\bs}$ are real analytic on $O$, hence so is $\det\mathbf{A}_{\bs}$, which does not vanish on $O$.
By Cramer's rule, the entries of $\mathbf{A}_{\bs}^{-1}$ are quotients of polynomials in the entries of $\mathbf{A}_{\bs}$ by $\det\mathbf{A}_{\bs}$, hence real analytic on $O$, and so is $\bpi$.
Finally, for the model~\eqref{eq:model}, we can take $O=U$.
Indeed, $\bs\mapsto\bK_{\bs}$ is real analytic on $U$, and for every $\bs\in U$ the rows of $\bK_{\bs}$ are softmaxes, hence they have positive entries and sum to one.
Thus display~\eqref{eq:pi-analytic} holds with $O=U$, which finishes the proof of the second item.

\textbf{Proving the first item (Assumption~\ref{ass:kernel}).}
The smoothness of $\bK_{\bs}$ is proven above.
Let $\bs\in\Dl$ and $a\in[V]$.
The coordinates of $\boldsymbol{\omega}_a(\bs)$ are nonnegative and sum to one, thus the triangle inequality gives $\|\bh_a(\bs)\|_2\leq\sum_{c=1}^V\omega_{a,c}(\bs)\,\|\bW_V\bw_c\|_2\leq R_V$.
The $b$-th logit is $(\bW\bh_a(\bs))_b=\langle\bW^\top\be_b,\bh_a(\bs)\rangle$, thus the Cauchy--Schwarz inequality gives $|(\bW\bh_a(\bs))_b|\leq\|\bW^\top\be_b\|_2\,\|\bh_a(\bs)\|_2\leq B$.
For any vector $\bz\in\R^V$ whose coordinates lie in $[-B,B]$, we have
\begin{equation}\label{eq:softmax-lower}
\softmax(\bz)_b=\frac{e^{\bz_b}}{\sum_{b'=1}^Ve^{\bz_{b'}}}\geq\frac{e^{-B}}{Ve^{B}}=\frac{e^{-2B}}V\, ,
\end{equation}
hence $K_{\bs}(a,b)\geq e^{-2B}/V$ for all $a,b\in[V]$. In other words, the kernel satisfies Assumption~\eqref{ass:kernel}.

\textbf{Proving the third item (Lipschitz constant).}
Let $\bs,\bs'\in\Dl$ and $a\in[V]$.
Recall that $\bK_{\bs}(a,:)=\softmax(\bW\mathbf{E}\,\boldsymbol{\omega}_a(\bs))$.

\emph{The attention weights are $2e^{\Omega}$-Lipschitz for the $\ell^1$ norm.}
For two nonnegative vectors $\mathbf{u},\mathbf{u}'\neq\mathbf{0}$, the reverse triangle inequality gives
\begin{equation}\label{eq:normalized-diff}
\Big\|\frac{\mathbf{u}}{\|\mathbf{u}\|_1}-\frac{\mathbf{u}'}{\|\mathbf{u}'\|_1}\Big\|_1
\leq\frac{\|\mathbf{u}-\mathbf{u}'\|_1}{\|\mathbf{u}\|_1}+\frac{\big|\|\mathbf{u}'\|_1-\|\mathbf{u}\|_1\big|}{\|\mathbf{u}\|_1}
\leq\frac{2\,\|\mathbf{u}-\mathbf{u}'\|_1}{\|\mathbf{u}\|_1}\, .
\end{equation}
We apply Equation~\eqref{eq:normalized-diff} to $\mathbf{u}\defeq\bs\odot\mathbf{b}_a$ and $\mathbf{u}'\defeq\bs'\odot\mathbf{b}_a$.
Since $\|\mathbf{u}\|_1=\langle\bs,\mathbf{b}_a\rangle$ and $\|\mathbf{u}'\|_1=\langle\bs',\mathbf{b}_a\rangle$, the attention weights of Equation~\eqref{eq:attention-weights} are $\boldsymbol{\omega}_a(\bs)=\mathbf{u}/\|\mathbf{u}\|_1$ and $\boldsymbol{\omega}_a(\bs')=\mathbf{u}'/\|\mathbf{u}'\|_1$, and we get
\begin{align}
\|\boldsymbol{\omega}_a(\bs)-\boldsymbol{\omega}_a(\bs')\|_1
&\leq\frac{2\,\|(\bs-\bs')\odot\mathbf{b}_a\|_1}{\langle\bs,\mathbf{b}_a\rangle}
&&\text{(by Equation~\eqref{eq:normalized-diff})}\notag\\
&\leq\frac{2\max_c(\mathbf{b}_a)_c}{\min_c(\mathbf{b}_a)_c}\,\|\bs-\bs'\|_1
&&\text{(since $\langle\bs,\mathbf{b}_a\rangle\geq\min_c(\mathbf{b}_a)_c$ for $\bs\in\Dl$)}\notag\\
&\leq2e^{\Omega}\,\|\bs-\bs'\|_1
&&\text{(by the definition~\eqref{eq:Omega} of $\Omega$)}\, .\label{eq:lip-weights}
\end{align}
The bound $\Omega\leq2\|\bW_{QK}\|_{\mathrm{op}}R^2$ of the statement holds since $|\bw_a^\top\bW_{QK}\bw_c|\leq\|\bw_a\|_2\,\|\bW_{QK}\|_{\mathrm{op}}\,\|\bw_c\|_2\leq\|\bW_{QK}\|_{\mathrm{op}}R^2$ for all $a,c\in[V]$.

\emph{The logits are $B$-Lipschitz.}
For $\mathbf{v}\in\R^V$, the triangle inequality gives $\|\mathbf{E}\mathbf{v}\|_2\leq\sum_{c=1}^V|\mathbf{v}_c|\,\|\bW_V\bw_c\|_2\leq R_V\,\|\mathbf{v}\|_1$, and the Cauchy--Schwarz inequality gives $\|\bW\mathbf{E}\mathbf{v}\|_\infty=\max_b|\langle\bW^\top\be_b,\mathbf{E}\mathbf{v}\rangle|\leq B\,\|\mathbf{v}\|_1$.
We apply this bound with $\mathbf{v}\defeq\boldsymbol{\omega}_a(\bs)-\boldsymbol{\omega}_a(\bs')$,
and $\mathbf{E}\mathbf{v}=\bh_a(\bs)-\bh_a(\bs')$ (by Equation~\eqref{eq:attention-weights})
\begin{equation}\label{eq:lip-logits}
\|\bW\bh_a(\bs)-\bW\bh_a(\bs')\|_\infty\leq B\,\|\boldsymbol{\omega}_a(\bs)-\boldsymbol{\omega}_a(\bs')\|_1\, .
\end{equation}

\emph{The softmax is $1$-Lipschitz from $(\R^V,\|\cdot\|_\infty)$ to $(\R^V,\|\cdot\|_1)$.}
The softmax is the gradient of the function $\bz\mapsto\log\sum_{b=1}^Ve^{\bz_b}$, which is $1$-smooth with respect to the $\ell^\infty$ norm \citep[Example~5.15]{beck17}.
In the definition of smoothness from \citet[Definition~5.1]{beck17}, the gradient is measured in the dual norm, which is here the $\ell^1$ norm.
Hence, for all $\bz,\bz'\in\R^V$,
\begin{equation}\label{eq:lip-softmax}
\|\softmax(\bz')-\softmax(\bz)\|_1\leq\|\bz'-\bz\|_\infty\, .
\end{equation}
Equations~\eqref{eq:lip-softmax}, \eqref{eq:lip-logits} and~\eqref{eq:lip-weights}, applied in this order, give $\|\bK_{\bs}(a,:)-\bK_{\bs'}(a,:)\|_1\leq2Be^{\Omega}\,\|\bs-\bs'\|_1$.
\end{proof}
Compared to Lemmas~\ref{lem:frozen}, \ref{lem:poisson} and~\ref{lem:pi-lipschitz} on a general kernel, Proposition~\ref{prop:regularity} gives three additional results for the kernel of our model~\eqref{eq:model}.
First, $\bpi(\bs)$ is the stationary distribution of $\bK_{\bs}$ on the whole open set $U$, and not only on $\Dl$ as in Lemma~\ref{lem:frozen}.
Second, $\bK_{\bs}$ and $\bpi(\bs)$ are real analytic in $\bs$, a regularity which is key for some proofs on activation steering in Appendix~\ref{app:steering}.
Third, the  optimal Lipschitz constant $L_K$ of Equation~\eqref{eq:LK} is bounded by $2Be^{\Omega}$, which only depends on the weights of the model.
A useful application of Proposition~\ref{prop:regularity} is the explicit bound $\tau\leq2/(V\eta)=2e^{2B}$ on the mixing constant from Lemma~\ref{lem:poisson}.
This bound can be loose, since it is exponential in the bound $B$ on the logits.
Finally, we prove that Assumption~\ref{ass:kernel} is also satisfied by more general one-layer transformers defined below.

\begin{definition}[Kernel of a one-layer transformer model]\label{def:kernel-heads}
For a one-layer transformer with $H$ attention heads, head $k\in[H]$ has its own weight matrices $\bW^k_{QK}$ and
$\bW^k_V$. Let $\mathbf{b}^k_a\defeq\big(\exp(\bw_a^\top\bW^k_{QK}\bw_c)\big)_{c\in[V]}$ and
$\mathbf{E}^k\defeq[\bW^k_V\bw_1,\ldots,\bW^k_V\bw_V]$, and let
\begin{equation}\label{eq:head-output}
\bh^k_a(\bs)\defeq\mathbf{E}^k\boldsymbol{\omega}^k_a(\bs)\, ,\qquad\boldsymbol{\omega}^k_a(\bs)\defeq\frac{\bs\odot\mathbf{b}^k_a}{\langle\bs,\mathbf{b}^k_a\rangle}\, ,
\end{equation}
be the attention output of head $k \in [H]$ and its vector of attention weights.  The row $a\in[V]$ of the kernel is
defined as
\begin{equation}\label{eq:kernel-heads}
\bK_{\bs}(a,:)\defeq\softmax\big(\bW\Psi(\bw_a,\bh^1_a(\bs),\ldots,\bh^H_a(\bs))\big)\, ,
\end{equation}
where $\Psi:\R^d\times(\R^d)^H\to\R^d$ is any real analytic map.
\end{definition}

The kernel~\eqref{eq:kernel-heads} covers the one-layer GPT-like~\citep{radford19} model, that is, a model with several attention heads, a residual connection, a feed-forward block with the GELU activation, exact or in its $\tanh$ form, and RMSNorm or LayerNorm.
We prove below that this kernel satisfies Assumption~\ref{ass:kernel}, so Lemmas~\ref{lem:frozen}, \ref{lem:poisson} and~\ref{lem:pi-lipschitz} apply to it.
\begin{proposition}[Regularity of the kernel of a one-layer transformer]\label{prop:generality}
Consider a model of Definition~\ref{def:kernel-heads} whose $\Psi$ is real analytic, and let $U^k$ be the set of Equation~\eqref{eq:U} for the head $k$.
Then the kernel~\eqref{eq:kernel-heads} satisfies Assumption~\ref{ass:kernel} with $U=U^1\cap\cdots\cap U^H$ and $\eta=e^{-2B'}/V$, where $B'$ is a bound on the model logits on $\Dl$. 
The second item of Proposition~\ref{prop:regularity} holds on the set $U$.
Additionally, $\Psi$ is real analytic when it combines the outputs of several attention heads through linear maps, residual connections, feed-forward blocks with the GELU activation, and RMSNorm or LayerNorm.
\end{proposition}

\begin{proof}
Consider a model of Definition~\ref{def:kernel-heads} whose map $\Psi$ is real analytic, and let $U\defeq U^1\cap\cdots\cap U^H$, which is open and contains $\Dl$.
Each attention output $\bh^k_a=\mathbf{E}^k\boldsymbol{\omega}^k_a$ is real analytic on $U^k$, since the coordinates of $\boldsymbol{\omega}^k_a(\bs)$ are quotients of polynomials whose denominator $\langle\bs,\mathbf{b}^k_a\rangle$ does not vanish on $U^k$.
Hence $\bs\mapsto\bK_{\bs}$ is real analytic on $U$, as a composition of real analytic maps.
The rows of $\bK_{\bs}$ are softmaxes, so Equation~\eqref{eq:pi-analytic} holds with $O=U$.
The logits $\bs\mapsto\bW\Psi(\bw_a,\bh^1_a(\bs),\ldots,\bh^H_a(\bs))$ are continuous on the compact set $\Dl$, hence bounded by some $B'$, and Equation~\eqref{eq:softmax-lower}, with $B'$ in place of $B$, gives $K_{\bs}(a,b)\geq e^{-2B'}/V$ on $\Dl$.
Thus $\bK_{\bs}$ satisfies Assumption~\eqref{ass:kernel}.

It remains to check that the layer blocks named in the statement give a real analytic map $\Psi$.
Such a $\Psi$ is a composition of these blocks and of linear maps, and a composition of real analytic maps is real analytic.
More precisely, a residual connection, $\bx\mapsto\bx+f(\bx)$, adds a real analytic map $f$ to the identity.
The exact GELU, $x\mapsto\frac12x\big(1+\operatorname{erf}(x/\sqrt2)\big)$, is real analytic on $\R$ since the error function $\operatorname{erf}$ is, and so is its $\tanh$ form (used in PyTorch), $x\mapsto\frac12x\big(1+\tanh(\sqrt{2/\pi}\,(x+0.044715\,x^3))\big)$, since $\tanh=\sinh/\cosh$ with $\cosh>0$ on $\R$.
RMSNorm~\citep{zhang19} and LayerNorm~\citep{ba16} are the maps
\begin{equation*}
\bx\mapsto\mathbf{g}\odot\frac{\bx}{\sqrt{\|\bx\|_2^2/d+\epsilon}}\qquad\text{and}\qquad
\bx\mapsto\mathbf{g}\odot\frac{\bx-\bar x\bone}{\sqrt{\|\bx-\bar x\bone\|_2^2/d+\epsilon}}+\mathbf{b}\, ,\qquad
\bar x\defeq\frac1d\sum_{i=1}^d\bx_i\, ,
\end{equation*}
with a gain $\mathbf{g}\in\R^d$ and a bias $\mathbf{b}\in\R^d$.
They are real analytic on $\R^d$ when $\epsilon>0$.
\end{proof}
Compared to Proposition~\ref{prop:regularity}, Proposition~\ref{prop:generality} gives no bound on the Lipschitz constant $L_K$ of the kernel, and only proves its regularity.
We prove Proposition~\ref{prop:generality} because our experiments are done on a model of Definition~\ref{def:kernel-heads}.
For clarity of exposition, our main theorems are however stated for model~\eqref{eq:model}.

\section{Proofs of Proposition~\ref{prop:wellposed}, Theorem~\ref{thm:ode}, and of Corollary~\ref{cor:lp-main}}\label{app:ode}
In this section, we prove the three results of Section~\ref{sec:ode}.
Namely, in Appendix~\ref{app:wellposed}, we prove the properties of the solution of ODE~\eqref{eq:ode} stated in Section~\ref{sec:finite-time}: the ODE solution exists, is unique and stays in $\Dl$, and we prove that it is real analytic in $t$.
In Appendix~\ref{app:thm-ode}, the concentration inequality of Theorem~\ref{thm:ode} on the error of the ODE surrogate, and its Corollary~\ref{cor:lp-main}.

\subsection{Well-posedness and regularity of ODE~\eqref{eq:ode}}\label{app:wellposed}

Recall that ODE~\eqref{eq:ode} is
\begin{equation*}
\dot\bs(t)=\bpi(\bs(t))-\bs(t)\, ,
\end{equation*}
and that $\bF(\bs) \defeq \bpi(\bs)-\bs$ is its vector field.
\begin{proposition}[Well-posedness and regularity of the ODE~\eqref{eq:ode}]\label{prop:wellposed}
For any $\bs_0\in\Dl$, the ODE~\eqref{eq:ode} has a unique solution
$\bs:[0,+\infty)\to\Dl$ such that $\bs(0)=\bs_0$, and this solution is real analytic in $t$.
\end{proposition}

The existence of the solution, its uniqueness and the fact that it stays in $\Dl$ follow from a lemma of \citet{benaim97} and from the Cauchy--Lipschitz theorem.

\begin{proof}
\emph{ODE~\eqref{eq:ode} has a unique solution $\bs:[0,+\infty)\to\Dl$ such that $\bs(0)=\bs_0$.}
By Lemma~\ref{lit:benaim32} (\citealp{benaim97}, Lemma~3.2), which applies under Assumption~\ref{ass:kernel} (satisfied by our model~\eqref{eq:model}), $\bF$ is of class $C^2$ and a solution of ODE~\eqref{eq:ode} started in $\Dl$ stays in $\Dl$.
The ODE solution exists and is unique by the Cauchy--Lipschitz theorem, which is Theorem~\ref{lit:teschl22} (\citealp{teschl12}, Theorem~2.2), and the solution is defined on $[0,+\infty)$ since it stays in the compact set $\Dl$, by Corollary~\ref{lit:teschl215} (\citealp{teschl12}, Corollary~2.15).

\emph{Proving that the ODE solution is real analytic.}
By Proposition~\ref{prop:regularity}, $\bpi$ is real analytic on the open set $U$ of Equation~\eqref{eq:U}, which contains $\Dl$, and so is the vector field $\bF(\bs)=\bpi(\bs)-\bs$.
The solution of an ODE with a real analytic vector field is real analytic in $t$, by Theorem~\ref{lit:teschl41} (\citealp{teschl12}, Theorem~4.1) applied to the holomorphic extension of $\bF$.
\end{proof}

\subsection{Proof of Theorem~\ref{thm:ode}}\label{app:thm-ode}
To prove Theorem~\ref{thm:ode}, we follow the classical scheme of proof from stochastic approximation \citep{metivier87,bmp90,benaim97}.
More precisely, Lemma~\ref{lem:noise-split} rewrites the recursion of the occupation $\bS_n$ as a noisy Euler scheme of ODE~\eqref{eq:ode}.
This lemma also splits the noise into a martingale difference and a remainder.
Then, we apply a discrete Gr\"onwall lemma to bound the error between the occupation $\bS_n$ and the solution of the ODE by the largest oscillation of the martingale from the noise decomposition of Lemma~\ref{lem:noise-split}.
The concentration inequality of \citet{pinelis94} then bounds the probability that this oscillation is large.
We prove Theorem~\ref{thm:general} below, which generalizes Theorem~\ref{thm:ode} in two ways.
In the recursion of Equation~\eqref{eq:chain},
\begin{equation*}
\bS_{n+1}=\bS_n+\frac{1}{n+1}\left(\be_{x_{n+1}}-\bS_n\right)\, ,
\end{equation*}
the step $1/(n+1)$ is replaced by $\gamma_{n+1}$, where $(\gamma_n)_{n\geq1}$ is any nonincreasing sequence in $(0,1]$.
Recall that (Section~\ref{sec:setting}) $N$ is the length of the input prompt and $\bS_N$ is its occupation.
Fix the sequence $x_1,\ldots,x_N$ (\emph{i.e.,} not random).
The next elements $x_{N+1},x_{N+2},\ldots$ of the sequence are sampled afterwards, following the distribution of Equation~\eqref{eq:general-rec} below.
Let $\F_k\defeq\sigma(x_1,\ldots,x_k)$ be the natural filtration with $k \in \N$.
In particular, $\F_N$ is trivial.
In our Theorem~\ref{thm:general}, the ODE is started from the occupation $\bS_n$ at any time $n\geq N$, and not only from the occupation $\bS_N$ as in Theorem~\eqref{thm:ode}.

\begin{theorem}[Deviation bound, general step size]\label{thm:general}
Let $(\gamma_n)_{n\geq1}$ be a nonincreasing sequence in $(0,1]$.  Assume that Assumption~\ref{ass:kernel} holds,
and that for $n\geq N$,
\begin{equation}\label{eq:general-rec}
\P(x_{n+1}=b\mid\F_n)=K_{\bS_n}(x_n,b)\, ,\qquad\bS_{n+1}=\bS_n+\gamma_{n+1}(\be_{x_{n+1}}-\bS_n)\, .
\end{equation}
Set $t_n\defeq\sum_{k=N}^{n-1}\gamma_{k+1}$ and, for $n\geq N$, let $\bs^{(n)}$ be the solution of~\eqref{eq:ode} with
$\bs^{(n)}(0)=\bS_n$.  
Fix $T>0$, let $L_F$ be the Lipschitz constant of $\bF$ on $\Dl$ in the $\ell^1$ norm, $\tau$ be
the mixing constant~\eqref{eq:tau} and $L_K$ the Lipschitz constant~\eqref{eq:LK}, and let $c\defeq2\tau+4\tau^2L_KT+L_FT$.  Then,
for any $n\geq N$ and any $\varepsilon>0$ such that $\gamma_{n+1}\leq\varepsilon e^{-L_FT}/(2c)$,
\begin{equation}\label{eq:deviation}
\P\Big(\sup_{m\geq n:\,t_m-t_n\leq T}\|\bS_m-\bs^{(n)}(t_m-t_n)\|_1\geq\varepsilon\Big)
\leq2\exp\Big(-\frac{\varepsilon^2e^{-2L_FT}}{32V\tau^2\,T\,\gamma_{n+1}}\Big)\, .
\end{equation}
\end{theorem}

Here follows the lemma to rewrite $\bS_k$ recursion as a noisy Euler scheme:
\begin{lemma}[Martingale decomposition of the noise]\label{lem:noise-split}
Under the assumptions of Theorem~\ref{thm:general}, for $k\geq N$, $\bS_k$ satisfies
\begin{equation}\label{eq:noisy-euler}
\bS_{k+1}=\bS_k+\gamma_{k+1}\big(\bF(\bS_k)+\bxi_{k+1}\big)\, ,\qquad\bxi_{k+1}\defeq\be_{x_{k+1}}-\bpi(\bS_k) \in \R^V \, .
\end{equation}
The noise $\bxi_{k}$ splits as
\begin{equation}\label{eq:noise-split}
\bxi_{k+1}=\underbrace{\bu_{\bS_k}(x_{k+1})-\bar\bu_{\bS_k}(x_k)}_{\eqqcolon\,\bD_{k+1}}
+\underbrace{\bar\bu_{\bS_k}(x_k)-\bar\bu_{\bS_k}(x_{k+1})}_{\eqqcolon\,\mathbf{R}_{k+1}}\, ,
\end{equation}
where $\E[\bD_{k+1}\mid\F_k]=\mathbf{0}$ and $\|\bD_{k+1}\|_1\leq2\tau$ almost surely (\emph{i.e.,} $\bD_{k}$ is a martingale difference).
\end{lemma}

\begin{proof}
\emph{The recursion~\eqref{eq:general-rec} is a noisy Euler scheme~\eqref{eq:noisy-euler} of the ODE.}  By~\eqref{eq:general-rec},
\begin{align*}
\bS_{k+1}&=\bS_k+\gamma_{k+1}\big(\be_{x_{k+1}}-\bS_k\big)\\
&=\bS_k+\gamma_{k+1}\big(\bpi(\bS_k)-\bS_k\big)+\gamma_{k+1}\big(\be_{x_{k+1}}-\bpi(\bS_k)\big) &&\text{(adding $\pm\gamma_{k+1}\bpi(\bS_k)$)}\\
&=\bS_k+\gamma_{k+1}\big(\bF(\bS_k)+\bxi_{k+1}\big) &&\text{(definition of $\bF$ and $\bxi_{k+1}$)}\, .
\end{align*}

\emph{Splitting the noise with the Poisson equation~\eqref{eq:poisson-row}.}  Recall the Poisson equation~\eqref{eq:poisson-row}, $\bu_{\bs}(a)-\bar\bu_{\bs}(a)=\be_a-\bpi(\bs)$.
Apply it at $\bs=\bS_k$ and $a=x_{k+1}$ to get $\bxi_{k+1}=\bu_{\bS_k}(x_{k+1})-\bar\bu_{\bS_k}(x_{k+1})$.
Finally, adding and subtracting $\bar\bu_{\bS_k}(x_k)$ gives the noise decomposition of Equation~\eqref{eq:noise-split}.

\emph{The first term is a martingale increment.}  As the conditional distribution of $x_{k+1}$ given $\F_k$ is the row $x_k$ of $\bK_{\bS_k}$ (by Equation~\eqref{eq:general-rec}), we have
\begin{align*}
\E\big[\bu_{\bS_k}(x_{k+1})\mid\F_k\big]&=\sum_{b=1}^VK_{\bS_k}(x_k,b)\,\bu_{\bS_k}(b)
=\bar\bu_{\bS_k}(x_k) &&\text{(definition of $\bar\bu$ in Lemma~\eqref{lem:poisson})}\, .
\end{align*}
Thus $\E[\bD_{k+1}\mid\F_k]=\mathbf{0}$.  Moreover,
$\|\bD_{k+1}\|_1\leq\|\bu_{\bS_k}(x_{k+1})\|_1+\|\bar\bu_{\bS_k}(x_k)\|_1\leq2\tau$ by the triangle inequality and
Lemma~\ref{lem:poisson}.
\end{proof}
\textbf{Notation.}
Since $\|\bx\|_2\leq\|\bx\|_1$, the bounds proved in the $\ell^1$ norm give the same bounds in the Euclidean norm.  The Lipschitz constant $L_F$ of
$\bF=\bpi-\mathrm{id}$ on $\Dl$ in the $\ell^1$ norm is at most $1+\tau L_K$ by Lemma~\ref{lem:pi-lipschitz}.  For $\bs\in\Dl$ and
$t\geq0$, $\varphi_t(\bs)$ denotes the value at time $t$ of the solution of ODE~\eqref{eq:ode} started at $\bs$, which exists and
is unique by Proposition~\ref{prop:wellposed}. 
Given a ODE solution $\bs_N$ with $\bs_N(0) = \bS_N$, we have $\bs_N(t)=\varphi_t(\bS_N)$, and $\varphi_{t+u}=\varphi_u\circ\varphi_t$ for all $t,u\geq0$
by uniqueness.
The map $(t,\bs)\mapsto\varphi_t(\bs)$ is continuous on $\R_+\times\Dl$ and $\varphi_0$ is the identity.
Such a map is called a \emph{semiflow} \citep{benaim99}.
For $n\geq N$, let
\begin{equation}\label{eq:M-def}
\bM_n\defeq\sum_{k=N}^{n-1}\gamma_{k+1}\bD_{k+1}\, ,
\end{equation}
a martingale with respect to $(\F_n)_{n\geq N}$ by Lemma~\ref{lem:noise-split}, with $\bM_N=\mathbf{0}$ (empty sum).

\textbf{Sketch of proof for Theorem~\ref{thm:general}.}
Since the occupation $\bS_n$ and the solution $\bs_N$ of ODE~\eqref{eq:ode} start from the same point $\bS_N$, Equation~\eqref{eq:noisy-euler} gives
\begin{equation*}
\bS_n-\bs_N(t_n)=\sum_{k=N}^{n-1}\Big[\underbrace{\gamma_{k+1}\big(\bF(\bS_k)-\bF(\bs_N(t_k))\big)}_{\text{drift difference}}+\underbrace{\gamma_{k+1}\bxi_{k+1}}_{\text{noise}}-\underbrace{\boldsymbol{\delta}_{k+1}}_{\text{Euler error}}\Big]\, ,
\end{equation*}
where $\boldsymbol{\delta}_{k+1}\defeq\bs_N(t_{k+1})-\bs_N(t_k)-\gamma_{k+1}\bF(\bs_N(t_k))$ is the error of one Euler step of the ODE.
We handle the drift difference with the discrete Gr\"onwall lemma (Lemma~\ref{lit:gronwall}).
We handle the noise by splitting it (Equation~\eqref{eq:noise-split}) into its martingale part $\bM_n$, whose oscillation the concentration inequality of \citet{pinelis94} bounds, and its other part $\mathbf{R}_{k+1}$, which we bound with the Lipschitz continuity of the Poisson solution (Lemma~\ref{lem:pi-lipschitz}).
We handle the Euler error with the bound $\|\boldsymbol{\delta}_{k+1}\|_1\leq L_F\gamma_{k+1}^2$.

\begin{proofof}

\textbf{Proof of Theorem~\ref{thm:general}.}
Fix $n\geq N$ and $\varepsilon>0$ such that $\gamma_{n+1}\leq\varepsilon e^{-L_FT}/(2c)$.
Let $I\defeq\{j\geq n:\ t_j-t_n\leq T\}$ and $\bz_j\defeq\varphi_{t_j-t_n}(\bS_n)$, with $j\geq n$, such that $\bz_n=\bS_n$.
Since $\bs^{(n)}(t)=\varphi_t(\bS_n)$, the supremum of Equation~\eqref{eq:deviation} is $\Delta_n(T)\defeq\sup_{j\in I}\|\bS_j-\bz_j\|_1$.
Since $(\gamma_k)_{k\geq1}$ is nonincreasing and $t_j-t_n=\sum_{k=n}^{j-1}\gamma_{k+1}$, for every $j\in I$,
\begin{equation}\label{eq:sumsq}
\sum_{k=n}^{j-1}\gamma_{k+1}^2\leq\gamma_{n+1}\sum_{k=n}^{j-1}\gamma_{k+1}=\gamma_{n+1}\,(t_j-t_n)\leq\gamma_{n+1}T\, .
\end{equation}

\emph{The norm $\big\|\sum_{k=n}^{j-1}\gamma_{k+1}\mathbf{R}_{k+1}\big\|_1$ is at most $(2\tau+4\tau^2L_KT)\,\gamma_{n+1}$ for every $j\in I$.}
By Lemma~\ref{lem:noise-split}, the noise of the recursion is $\bxi_{k+1}=\bD_{k+1}+\mathbf{R}_{k+1}$.
Let $\bY_k\defeq\bar\bu_{\bS_k}(x_k)$.
Adding and subtracting $\bar\bu_{\bS_{k+1}}(x_{k+1})$ in the definition of $\mathbf{R}_{k+1}$ gives
\begin{equation}\label{eq:R-split}
\mathbf{R}_{k+1}=\bY_k-\bY_{k+1}+\big(\bar\bu_{\bS_{k+1}}(x_{k+1})-\bar\bu_{\bS_k}(x_{k+1})\big)\, .
\end{equation}
For the term $\bY_k-\bY_{k+1}$ of Equation~\eqref{eq:R-split}, a summation by parts gives, for every $j\in I$ with $j>n$,
\begin{equation*}
\sum_{k=n}^{j-1}\gamma_{k+1}(\bY_k-\bY_{k+1})=\gamma_{n+1}\bY_n-\gamma_j\bY_j+\sum_{k=n+1}^{j-1}(\gamma_{k+1}-\gamma_k)\,\bY_k\, .
\end{equation*}
Since $\|\bY_k\|_1\leq\tau$ (Lemma~\ref{lem:poisson}) and $(\gamma_k)_{k\geq1}$ is nonincreasing, the triangle inequality gives
\begin{equation*}
\Big\|\sum_{k=n}^{j-1}\gamma_{k+1}(\bY_k-\bY_{k+1})\Big\|_1\leq\tau\gamma_{n+1}+\tau\gamma_j+\tau\sum_{k=n+1}^{j-1}(\gamma_k-\gamma_{k+1})=2\tau\gamma_{n+1}\, .
\end{equation*}
This bound also holds for $j=n$, where the sum on the left-hand side is empty.
By Lemma~\ref{lem:pi-lipschitz} and $\|\bS_{k+1}-\bS_k\|_1=\gamma_{k+1}\|\be_{x_{k+1}}-\bS_k\|_1\leq2\gamma_{k+1}$, we have $\|\bar\bu_{\bS_{k+1}}(x_{k+1})-\bar\bu_{\bS_k}(x_{k+1})\|_1\leq4\tau^2L_K\gamma_{k+1}$.
Finally, multiplying Equation~\eqref{eq:R-split} by $\gamma_{k+1}$, summing from $k=n$ to $j-1$, and bounding $\sum_{k=n}^{j-1}\gamma_{k+1}^2$ as in Equation~\eqref{eq:sumsq}, we get
\begin{equation}\label{eq:telescoping-bound}
\sup_{j\in I}\Big\|\sum_{k=n}^{j-1}\gamma_{k+1}\mathbf{R}_{k+1}\Big\|_1\leq\big(2\tau+4\tau^2L_KT\big)\,\gamma_{n+1}\, .
\end{equation}

\emph{Bounding the error $\Delta_n(T)$ by the oscillation of the martingale $\bM_n$.}
Since $\|\bF(\bs)\|_1=\|\bpi(\bs)-\bs\|_1\leq2$ for $\bs\in\Dl$, the fundamental theorem of calculus applied to $u\mapsto\varphi_u(\bz)$ gives $\|\varphi_r(\bz)-\bz\|_1\leq2r$ for $\bz\in\Dl$ and $r\geq0$.
One Euler step of size $\gamma_{k+1}$ from $\bz_k$ approximates $\bz_{k+1}$ by $\bz_k+\gamma_{k+1}\bF(\bz_k)$.
Since $\bz_{k+1}=\varphi_{\gamma_{k+1}}(\bz_k)$, the error of this Euler step is
\begin{equation*}
\boldsymbol{\delta}_{k+1}\defeq\bz_{k+1}-\bz_k-\gamma_{k+1}\bF(\bz_k)=\int_0^{\gamma_{k+1}}\big(\bF(\varphi_r(\bz_k))-\bF(\bz_k)\big)\,\mathrm{d}r\, .
\end{equation*}
Since $\bF$ is $L_F$-Lipschitz on $\Dl$, we get $\|\boldsymbol{\delta}_{k+1}\|_1\leq\int_0^{\gamma_{k+1}}2L_F\,r\,\mathrm{d}r=L_F\gamma_{k+1}^2$.
With that, $\sum_{k=n}^{j-1}\|\boldsymbol{\delta}_{k+1}\|_1\leq L_FT\gamma_{n+1}$ for $j\in I$ by Equation~\eqref{eq:sumsq}.
We subtract the recursion $\bz_{k+1}=\bz_k+\gamma_{k+1}\bF(\bz_k)+\boldsymbol{\delta}_{k+1}$ from Equation~\eqref{eq:noisy-euler} and we sum from $k=n$ to $j-1$.
Since $\bS_n=\bz_n$ and $\sum_{k=n}^{j-1}\gamma_{k+1}\bD_{k+1}=\bM_j-\bM_n$, this gives
\begin{equation*}
\bS_j-\bz_j=\sum_{k=n}^{j-1}\gamma_{k+1}\big(\bF(\bS_k)-\bF(\bz_k)\big)+\big(\bM_j-\bM_n\big)+\sum_{k=n}^{j-1}\gamma_{k+1}\mathbf{R}_{k+1}-\sum_{k=n}^{j-1}\boldsymbol{\delta}_{k+1}\, .
\end{equation*}
Let $A\defeq\sup_{i\in I}\|\bM_i-\bM_n\|_1+c\gamma_{n+1}$.
By the triangle inequality, Equation~\eqref{eq:telescoping-bound} and $\sum_{k=n}^{j-1}\|\boldsymbol{\delta}_{k+1}\|_1\leq L_FT\gamma_{n+1}$, we get $\|\bS_j-\bz_j\|_1\leq A+L_F\sum_{k=n}^{j-1}\gamma_{k+1}\|\bS_k-\bz_k\|_1$ for every $j\in I$.
Lemma~\ref{lit:gronwall}, applied with $a_k\defeq\|\bS_k-\bz_k\|_1$ and $b_k\defeq L_F\gamma_{k+1}$ for $k\in\{n,\ldots,j\}$, gives $\|\bS_j-\bz_j\|_1\leq A\,e^{L_F(t_j-t_n)}\leq A\,e^{L_FT}$, that is,
\begin{equation}\label{eq:window-bound}
\Delta_n(T)\leq A e^{L_FT} \, .
\end{equation}

\emph{Bounding the oscillation of $\bM_n$.}
Let $\bar m\defeq\sup I$, which may be infinite, so that $I=\{n,n+1,\ldots,\bar m\}$ as $t_n$ is nondecreasing in $n$.
Let $\mathbf{f}_j\defeq\bM_{\min(n+j,\bar m)}-\bM_n$ for $j\geq0$, so that $\mathbf{f}_0=\mathbf{0}$ and $\sup_{j\geq0}\|\mathbf{f}_j\|_2=\sup_{m\in I}\|\bM_m-\bM_n\|_2$.
Since $\bar m$ is not random and $\bM_n$ is a martingale, $(\mathbf{f}_j)_{j\geq0}$ is a martingale with respect to $(\F_{n+j})_{j\geq0}$.
Its increment $\mathbf{d}_j\defeq\mathbf{f}_j-\mathbf{f}_{j-1}$ is $\gamma_{n+j}\bD_{n+j}$ if $n+j\in I$ and $\mathbf{0}$ otherwise. 
Recall that $\| \cdot \|_{\mathrm{ess}}$ is the essential supremum for $\| \cdot \|_2$ (Appendix~\ref{app:pinelis}). 
As $\|\bD_{n+j}\|_2\leq\|\bD_{n+j}\|_1\leq2\tau$ by Lemma~\ref{lem:noise-split}, $\|\mathbf{d}_j \|_\mathrm{ess} \leq 2 \tau \gamma_{n+j}$ and $\|\mathbf{d}_j \|_\mathrm{ess} = 0$ if $n+j \notin I$.
Hence $\sum_{j\geq1}\|\mathbf{d}_j\|_{\mathrm{ess}}^2\leq4\tau^2\sum_{k=n}^{\bar m-1}\gamma_{k+1}^2\leq4\tau^2\gamma_{n+1}T$, where the last inequality is Equation~\eqref{eq:sumsq} if $\bar m$ is finite, and otherwise is obtained by letting $j\to+\infty$ in Equation~\eqref{eq:sumsq}.
The space $\R^V$ with the Euclidean norm is $(2,D)$-smooth with $D=1$ (see Appendix~\ref{app:pinelis}), so Theorem~\ref{lit:pinelis35} (\citealp{pinelis94}), applied to $(\mathbf{f}_j)_{j\geq0}$ with $b_\star^2=4\tau^2\gamma_{n+1}T$, gives $\P\big(\sup_{m\in I}\|\bM_m-\bM_n\|_2\geq r/\sqrt V\big)\leq 2\exp\big(-r^2/(8V\tau^2\gamma_{n+1}T)\big)$ for $r>0$.
Since $\|\mathbf{y}\|_1\leq\sqrt V\,\|\mathbf{y}\|_2$ for $\mathbf{y}\in\R^V$, we have $\big\{\sup_{m\in I}\|\bM_m-\bM_n\|_1\geq r\big\}\subset\big\{\sup_{m\in I}\|\bM_m-\bM_n\|_2\geq r/\sqrt V\big\}$.
Equation~\eqref{eq:window-bound} then gives, for $r>0$,
\begin{equation}\label{eq:maximal}
\P\Big(\Delta_n(T)\geq e^{L_FT}\big(c\gamma_{n+1}+r\big)\Big)\leq\P\Big(\sup_{m\in I}\|\bM_m-\bM_n\|_1\geq r\Big)\leq2\exp\Big(-\frac{r^2}{8V\tau^2\gamma_{n+1}T}\Big)\, .
\end{equation}
Finally, take $r=\varepsilon e^{-L_FT}/2$.
The assumption $\gamma_{n+1}\leq\varepsilon e^{-L_FT}/(2c)$ gives $c\gamma_{n+1}\leq r$, hence $e^{L_FT}(c\gamma_{n+1}+r)\leq\varepsilon$.
Thus Equation~\eqref{eq:maximal} gives Equation~\eqref{eq:deviation}, since $r^2/(8V\tau^2\gamma_{n+1}T)=\varepsilon^2e^{-2L_FT}/(32V\tau^2\,T\,\gamma_{n+1})$.
\end{proofof}

It remains to deduce Theorem~\ref{thm:ode} from Theorem~\ref{thm:general}.
The first step, done in the next lemma, is to replace the time $t_n$ by the explicit time $\log(n/N)$.
\begin{lemma}[Replacing the time $t_n$ by $\log(n/N)$]\label{lem:clock}
Fix $T>0$. Consider the step $\gamma_n=1/n$, which is nonincreasing with values in $(0,1]$, so that the ODE time is $t_n=\sum_{k=N+1}^n\frac1k$.  Then, for $N\leq n\leq Ne^T$, we have $t_n\leq\log(n/N)\leq T$ and
\begin{equation}\label{eq:clock-change}
\Big\|\bS_n-\bs_N\Big(\log\frac nN\Big)\Big\|_1\leq\|\bS_n-\bs_N(t_n)\|_1+\frac2N\, .
\end{equation}
\end{lemma}

\begin{proof}
Since $x\mapsto1/x$ is decreasing and $\int_N^n\frac{\mathrm{d}x}x=\log\frac nN$, a comparison of the sums with the integral gives
\begin{equation*}
t_n=\sum_{k=N+1}^n\frac1k\leq\log\frac nN\leq\sum_{k=N}^{n-1}\frac1k=t_n+\frac1N-\frac1n\, .
\end{equation*}
Thus, for $N\leq n\leq Ne^T$, we have $t_n\leq\log(n/N)\leq T$ and $0\leq\log(n/N)-t_n\leq1/N$.
Since $\|\bF(\bs)\|_1\leq2$ for $\bs\in\Dl$, the fundamental theorem of calculus gives that $\bs_N$ is $2$-Lipschitz in $t$ for the norm $\|\cdot\|_1$. 
Hence $\|\bs_N(\log(n/N))-\bs_N(t_n)\|_1\leq2/N$.
The triangle inequality then gives Equation~\eqref{eq:clock-change}.
\end{proof}
We can finally prove our Theorem~\ref{thm:ode}, which is a special case of Theorem~\ref{thm:general}.
\begin{thmoderestated}[ODE~\eqref{eq:ode} surrogate error]
For any $\kappa>1$, let
\begin{equation*}
C_\kappa\defeq4+4c\kappa^{L_F}\, ,\qquad c_\kappa\defeq\frac{\kappa^{-2L_F}}{128V\tau^2\log\kappa}\, ,\qquad c\defeq2\tau+\big(4\tau^2L_K+L_F\big)\log\kappa\, ,
\end{equation*}
with $L_F$, $\tau$ and $L_K$ as in Theorem~\ref{thm:general}.
Then, for any $\varepsilon>0$ and any $N\geq C_\kappa/\varepsilon$,
\begin{equation*}
\P\Big(\sup_{N\leq n\leq\kappa N}\Big\|\bS_n-\bs_N\Big(\log\frac nN\Big)\Big\|_2\geq\varepsilon\Big)\leq2\exp\big(-c_\kappa\,\varepsilon^2N\big)\, .\tag{\ref*{eq:tracking}}
\end{equation*}
For large $\kappa$, the constants scale as $c_\kappa\propto\kappa^{-2L_F}/\log\kappa$ and $C_\kappa\propto\kappa^{L_F}\log\kappa$, where $L_F$ is the Lipschitz constant of $\bF$.
\end{thmoderestated}

\begin{proof}
Fix $\kappa>1$ and $\varepsilon>0$, set $T=\log\kappa$, so that $Ne^T=\kappa N$, and take $\gamma_k=1/k$.
Recall the notation $D_N=\sup_{N\leq n\leq\kappa N}\|\bS_n-\bs_N(\log(n/N))\|_2$ of Equation~\eqref{eq:error}.
By Proposition~\ref{prop:regularity}, the kernel of the model~\eqref{eq:model} satisfies Assumption~\ref{ass:kernel}, and the recursion of $\bS_n$ in Equation~\eqref{eq:chain} is exactly the recursion in Equation~\eqref{eq:general-rec}.
Recall that $\Delta_N(T)\defeq\sup_{m\geq N:\ t_m\leq T}\|\bS_m-\bs_N(t_m)\|_1$ denote the supremum of Equation~\eqref{eq:deviation} at $n=N$, where the ODE is started at $\bS_N$ and $t_N=0$.
For $N\leq m\leq\kappa N$, Lemma~\ref{lem:clock} gives $t_m\leq T$ and, with $\|\bx\|_2\leq\|\bx\|_1$,
\begin{equation*}
\Big\|\bS_m-\bs_N\Big(\log\frac mN\Big)\Big\|_2\leq\|\bS_m-\bs_N(t_m)\|_1+\frac2N\leq\Delta_N(T)+\frac2N\, ,
\end{equation*}
where the last inequality uses $t_m\leq T$.
Hence the error $D_N$ of Equation~\eqref{eq:error} satisfies
\begin{equation}\label{eq:DN-bound}
D_N\leq\Delta_N(T)+\frac2N\, .
\end{equation}
With $T=\log\kappa$, the constants of the statement are $C_\kappa=4+4ce^{L_FT}$ and $c_\kappa=e^{-2L_FT}/(128V\tau^2T)$, where $c=2\tau+4\tau^2L_KT+L_FT$ is the constant of Theorem~\ref{thm:general}.
If $N\geq C_\kappa/\varepsilon$, then $2/N\leq\varepsilon/2$ (as $C_\kappa \geq 4$) and $\gamma_{N+1}=1/(N+1)\leq\varepsilon e^{-L_FT}/(4c)$.
Thus Theorem~\ref{thm:general} applies at $n=N$ with $\varepsilon/2$ and, and it gives
\begin{equation*}
\P(D_N\geq\varepsilon)\leq\P\Big(\Delta_N(T)\geq\varepsilon-\frac2N\Big)\leq\P\Big(\Delta_N(T)\geq\frac\varepsilon2\Big)\leq2\exp\Big(-\frac{\varepsilon^2e^{-2L_FT}\,(N+1)}{128V\tau^2\,T}\Big)\leq2\exp\big(-c_\kappa\,\varepsilon^2N\big)\, .
\end{equation*}
\end{proof}
The constants $C_\kappa$ and $c_\kappa$ depend only on $\kappa$ and on the constants $V$, $\tau$, $L_K$ and $L_F$ of the model~\eqref{eq:model}.
\begin{remark}
\citet{benaim97} does not explicitly state a bound on $\P(D_N\geq\varepsilon)$. 
But one can recover a polynomial bound $\P(D_N\geq\varepsilon)\leq A_\kappa/(N\varepsilon^2)$ for every occupation $\bS_N$ satisfying $(\bS_N)_a>0$ for all $a\in[V]$.
This bound is obtained by combining his Equations~(7) and~(9) with our Lemma~\ref{lem:clock}, for fixed $\kappa>1$ and sufficiently large $N$.
Our Theorem~\ref{thm:ode} gives the sharper exponential bound $\P(D_N\geq\varepsilon)\leq2\exp(-c_\kappa\,\varepsilon^2N)$ for every occupation $\bS_N$ with $N\geq C_\kappa/\varepsilon$.
\end{remark}

A more readable form of Theorem~\ref{thm:ode} bounds the $L^p$ norm of the uniform error of the ODE surrogate, which is a distance between the occupation $\bS_n$ and the solution of ODE~\eqref{eq:ode}.
This moment bound follows by integrating the tail bound of Equation~\eqref{eq:maximal}, which is a classical technique \citep[Proposition~8.4]{legall22}.

\begin{corollary}[ODE surrogate error in $L^p$]\label{cor:lp}
Assume that Assumption~\ref{ass:kernel} holds and let $\gamma_n=1/n$.  For any $T>0$ and any $p\geq1$, let
\begin{equation*}
C_{p,T}\defeq2+e^{L_FT}\big(c+2h_p\tau\sqrt T\big)\, ,\qquad h_p\defeq\sqrt{2V}\,\big(p\,\Gamma(p/2)\big)^{1/p}\, ,
\end{equation*}
where $c$, $L_F$ and $\tau$ are as in Theorem~\ref{thm:general} and $\Gamma$ is the Gamma function.
Then
\begin{equation}\label{eq:tracking-lp}
\E\bigg[\sup_{N\leq n\leq Ne^T}\Big\|\bS_n-\bs_N\Big(\log\frac nN\Big)\Big\|_1^p\bigg]^{1/p}
\leq\frac{C_{p,T}}{\sqrt N}\, .
\end{equation}
\end{corollary}

\begin{proof}
We prove the corollary from two bounds established in the proof of Theorem~\ref{thm:general}, namely Equations~\eqref{eq:window-bound} and~\eqref{eq:maximal}.
We use them at $n=N$, with $\gamma_{N+1}=1/(N+1)$ and $\Delta_N(T)=\sup_{m\geq N:\ t_m\leq T}\|\bS_m-\bs_N(t_m)\|_1$.
Let $M^\star$ be the largest oscillation of the martingale $\bM$ over $m\geq N$ such that $t_m\leq T$,
\begin{equation*}
M^\star\defeq\sup_{m\geq N:\ t_m\leq T}\|\bM_m-\bM_N\|_1\, .
\end{equation*}
By Equation~\eqref{eq:window-bound}, we have $\Delta_N(T)\leq e^{L_FT}(M^\star+c\gamma_{N+1})$.
Similarly to Equation~\eqref{eq:DN-bound}, for $N\leq n\leq Ne^T$, Lemma~\ref{lem:clock} gives $t_n\leq T$ and
\begin{equation*}
D'\defeq\sup_{N\leq n\leq Ne^T}\Big\|\bS_n-\bs_N\Big(\log\frac nN\Big)\Big\|_1\leq e^{L_FT}\big(M^\star+c\gamma_{N+1}\big)+\frac2N\, .
\end{equation*}
It remains to bound the $p$-th moment of $M^\star$.
Integrating Equation~\eqref{eq:maximal}, with the change of variable $u=r^2/(8V\tau^2T\gamma_{N+1})$, gives
\begin{equation*}
\E[(M^\star)^p]=\int_0^{+\infty}p\,r^{p-1}\,\P(M^\star\geq r)\,\mathrm{d}r\leq2p\int_0^{+\infty}r^{p-1}\exp\Big(-\frac{r^2}{8V\tau^2T\gamma_{N+1}}\Big)\,\mathrm{d}r=p\,\Gamma(p/2)\,\big(8V\tau^2T\gamma_{N+1}\big)^{p/2}\, ,
\end{equation*}
where $\Gamma(x)\defeq\int_0^{+\infty}u^{x-1}e^{-u}\,\mathrm{d}u$ is the Gamma function.
Hence $\E[(M^\star)^p]^{1/p}\leq2h_p\tau\sqrt{T\gamma_{N+1}}$, where $h_p=\sqrt{2V}\,\big(p\,\Gamma(p/2)\big)^{1/p}$.
The triangle inequality of the $L^p$ norm, applied to the bound on $D'$, and $\gamma_{N+1}\leq1/N\leq1/\sqrt N$ give
\begin{equation*}
\E[D'^p]^{1/p}\leq e^{L_FT}\big(\E[(M^\star)^p]^{1/p}+c\gamma_{N+1}\big)+\frac2N\leq e^{L_FT}\big(c\gamma_{N+1}+2h_p\tau\sqrt{T\gamma_{N+1}}\big)+\frac2N\leq\frac{2+e^{L_FT}\big(c+2h_p\tau\sqrt T\big)}{\sqrt N}\, .
\end{equation*}
This is the bound~\eqref{eq:tracking-lp}.
Since $\|\bx\|_2\leq\|\bx\|_1$, Equation~\eqref{eq:tracking-lp} also holds with the norm $\|\cdot\|_2$.
\end{proof}

\begin{remark}[Bounds on $\tau$, $L_K$ and $L_F$]\label{rem:constant}
Recall that $\tau$ and $L_K$ are defined in Equations~\eqref{eq:tau} and~\eqref{eq:LK}, and satisfy $\tau\leq2/(V\eta)=2e^{2B}$ and $L_K\leq2Be^{\Omega}$ for the
model~\eqref{eq:model} (Proposition~\ref{prop:regularity}).
The Lipschitz constant $L_F$ of $\bF$ in the $\ell^1$ norm satisfies $L_F\leq1+\tau L_K$ (Lemma~\ref{lem:pi-lipschitz}).
\end{remark}

\section{Proof of Theorem~\ref{thm:longtime-informal}}\label{app:longtime}

We now turn to the proof of Theorem~\ref{thm:longtime-informal} on the long-time behavior of the occupation $\bS_n$ starting at $\bS_N$, which we organize in three lemmas, namely Lemmas~\ref{lem:limit-set}, \ref{lem:attractors} and~\ref{lem:unstable}.
These lemmas follow by applying standard results from stochastic approximation \citep{benaim97,benaim99,raimond23} to our setting. 
Nonetheless, checking the assumptions needed to apply these results is not trivial.
As in the previous sections, we prove a more general result, which applies to any model whose kernel satisfies Assumption~\ref{ass:kernel}.
The result of this section needs the additional assumption that the step of the recursion in Equation~\eqref{eq:general-rec} is $\gamma_n=1/n$.
Note that the model~\eqref{eq:model} satisfies both of these assumptions (Proposition~\ref{prop:regularity}).  

\textbf{Notation.}
The following notation is used in the whole section.
We denote by $\mathcal{L}$ the set of limit points of the sequence $(\bS_n)_{n\geq N}$, that is, of the limits of its
convergent subsequences. 
Note that $\mathcal{L}$ is a random subset of $\Dl$.
Let $\Eq\defeq\{\bs\in\Dl:\ \bpi(\bs)=\bs\}$ be the set of equilibria of ODE~\eqref{eq:ode}.  
Recall that $\varphi$ denotes the semiflow of ODE~\eqref{eq:ode} (Appendix~\ref{app:thm-ode}).
The ODE time is $t_n=\sum_{k=N+1}^n\frac1k$, and its increments $t_{n+1}-t_n=1/(n+1)$ are at most $1$ and tend to zero.
For $n\geq N$ and $T>0$, $\Delta_n(T)$ is the supremum of Equation~\eqref{eq:deviation}, \emph{i.e.}, the uniform error between the occupation and the ODE solution started at $\bS_n$ on the time interval $I=\{j\geq n:\ t_j-t_n\leq T\}$.
Note that Theorem~\ref{thm:general} bounds $\P(\Delta_n(T)\geq\varepsilon)$.

To state Lemma~\ref{lem:limit-set} below, we need two additional definitions.
A set $\Lambda\subset\Dl$ is \emph{invariant} if $\varphi_t(\Lambda)=\Lambda$ for all $t\geq0$.
A nonempty compact invariant set $\Lambda\subset\Dl$ is \emph{internally chain transitive}
if, for all $\mathbf{a},\mathbf{b}\in\Lambda$ and all $\delta,T>0$, there are points
$\mathbf{y}_0,\mathbf{y}_1,\ldots,\mathbf{y}_k=\mathbf{b}$ of $\Lambda$, with $k\geq1$, and times $\tau_0,\ldots,\tau_{k-1}\geq T$
such that $\|\mathbf{y}_0-\mathbf{a}\|_1<\delta$ and $\|\varphi_{\tau_j}(\mathbf{y}_j)-\mathbf{y}_{j+1}\|_1<\delta$ for $j<k$.
In other words, one can go from $\mathbf{a}$ to $\mathbf{b}$ inside $\Lambda$ by following ODE~\eqref{eq:ode} for long times and allowing small jumps.
To prove Lemma~\ref{lem:limit-set} below, we apply Theorem~\ref{lit:benaim57}~\citep{benaim99}, for which we need to build an asymptotic pseudotrajectory of ODE~\eqref{eq:ode} (see Appendix~\ref{app:apt} for the definition).

\begin{lemma}[Limit set]\label{lem:limit-set}
Assume that Assumption~\ref{ass:kernel} holds and $\gamma_n = 1/n$.
Then, almost surely, $\mathcal{L}$ is a nonempty compact invariant set, and it is internally chain transitive.
\end{lemma}

\begin{proof}
\emph{Almost surely, $\Delta_n(T)$ tends to zero as $n\to+\infty$, for every $T>0$.}
Fix $T>0$ and $\varepsilon>0$, and let $c_T\defeq2\tau+4\tau^2L_KT+L_FT$ and $a_T\defeq e^{-2L_FT}/(32V\tau^2T)$.
For every $n\geq N$ such that $n+1\geq2c_Te^{L_FT}/\varepsilon$, Theorem~\ref{thm:general} gives 
$$\P(\Delta_n(T)\geq\varepsilon)\leq2\exp(-a_T\varepsilon^2(n+1)) \, .$$
This bound holds for all $n$ large enough, and its right-hand side is the term of a convergent geometric series.
Therefore $\sum_{n\geq N}\P(\Delta_n(T)\geq\varepsilon)<+\infty$.
Now, we can apply the Borel-Cantelli lemma, \emph{i.e.}, almost surely, the event $\{\Delta_n(T)\geq\varepsilon\}$ occurs for finitely many indices $n$ only.
In other words, for every $(T, \varepsilon)$, almost surely, there is an index $n_1$ (which is random), such that
\begin{equation*}
\Delta_n(T)<\varepsilon\qquad\text{for all }n\geq n_1\, .
\end{equation*}
The above display is proved for the order ``for every $(T,\varepsilon)$, almost surely.''
We want to prove the other order, ``almost surely, for every $(T,\varepsilon)$.''
We can prove that because the pairs $(k,1/k)$ are countable and $\Delta_n(T)$ is nondecreasing in $T$.
First, we apply the bound of the above display to the pairs $(T,\varepsilon)=(k,1/k)$, where $k\geq1$ is an integer.
These pairs are countable, so that, \emph{almost surely, for every integer} $k\geq1$ there is an index $n_k$ such that $\Delta_n(k)<1/k$ for all $n\geq n_k$.
On this event, let $T>0$.
For every integer $k\geq T$, since $\Delta_n(T)$ is nondecreasing in $T$, we get $\Delta_n(T)\leq\Delta_n(k)<1/k$ for all $n\geq n_k$.
As $k$ can be taken as large as we want, the bound $1/k$ is as small as we want.
Hence, almost surely,
\begin{equation}\label{eq:apt-discrete}
\Delta_n(T)\xrightarrow[n\to+\infty]{}0\qquad\text{for every }T>0\, .
\end{equation}

\emph{The affine interpolation of the occupation $\bS_n$  is an asymptotic pseudotrajectory.}
We now fix a realization of the sampled tokens for which Equation~\eqref{eq:apt-discrete} holds.
Let $Y:\R_+\to\Dl$ be the affine interpolation of $(\bS_n)_{n\geq N}$ at the times $t_n$, so that $Y(t_n)=\bS_n$, defined as follows
\begin{equation}\label{eq:interpolation}
\text{for }n\geq N\text{ and }t\in[t_n,t_{n+1}]\, ,\qquad Y(t)\defeq\bS_n+\frac{t-t_n}{t_{n+1}-t_n}\,\big(\bS_{n+1}-\bS_n\big)\, .
\end{equation}
Fix $T>0$, $t\geq0$ and $h\in[0,T]$. 
Let $n\leq m$ be the indices such that $t \in [t_n, t_{n+1})$ and $t+h \in [t_m, t_{m+1})$.
We compare $Y(t+h)$ with $\varphi_h(Y(t))$ using the three points $\bS_m$, $\varphi_{t_m-t_n}(\bS_n)$ and $\varphi_h(\bS_n)$.
Since $Y$ is affine on $[t_m,t_{m+1}]$ and $\|\bS_{m+1}-\bS_m\|_1\leq2\gamma_{m+1}$,
\begin{align*}
\|Y(t+h)-\bS_m\|_1&\leq2\gamma_{m+1}\, .
\intertext{By the definition of $\Delta_n(T+1)$ and since $t_m-t_n<h+\gamma_{n+1}\leq T+1$,}
\|\bS_m-\varphi_{t_m-t_n}(\bS_n)\|_1&\leq\Delta_n(T+1)\, .
\intertext{Since $\|\bF(\bs)\|_1\leq2$ on $\Dl$ and $|t_m-t_n-h|\leq\max(\gamma_{n+1}, \gamma_{m+1}) = \gamma_{n+1}$,}
\|\varphi_{t_m-t_n}(\bS_n)-\varphi_h(\bS_n)\|_1&=\Big\|\int_h^{t_m-t_n}\bF\big(\varphi_r(\bS_n)\big)\,\mathrm{d}r\Big\|_1\leq2 \gamma_{n+1} \, .
\intertext{Gr\"onwall's inequality gives the following bound on the distance between two solutions of ODE~\eqref{eq:ode}}
\|\varphi_h(\bS_n)-\varphi_h(Y(t))\|_1&\leq e^{L_Fh}\,\|\bS_n-Y(t)\|_1\, .
\intertext{Since $\|\bS_n-Y(t)\|_1\leq2\gamma_{n+1}$ and $h\leq T$,}
\|\varphi_h(\bS_n)-\varphi_h(Y(t))\|_1&\leq2e^{L_FT}\gamma_{n+1}\, .
\end{align*}
Finally, the triangle inequality gives
\begin{equation}\label{eq:apt-bound}
\|Y(t+h)-\varphi_h(Y(t))\|_1\leq\Delta_n(T+1)+\big(4+2e^{L_FT}\big)\gamma_{n+1}\, .
\end{equation}
As $t\to+\infty$, the token index $n$ tends to $+\infty$, and the right-hand side of Equation~\eqref{eq:apt-bound}, which does not depend on $h$, tends to zero by Equation~\eqref{eq:apt-discrete}.
Hence $Y$ is an asymptotic pseudotrajectory of the semiflow $\varphi$ on $\Dl$, in the sense of Appendix~\ref{app:apt}.
Thus we can apply Theorem~\ref{lit:benaim57}.

\emph{The limit set of $Y$ is internally chain transitive.}
The map $Y$ takes its values in the compact set $\Dl$, hence it is precompact in the sense of Appendix~\ref{app:apt}.
By Theorem~\ref{lit:benaim57}, the limit set $L(Y)$ is internally chain transitive.

\emph{The limit set of $Y$ is $\mathcal{L}$.}
The equality $Y(t_n)=\bS_n$ gives $\mathcal{L}\subset L(Y)$, since $t_n\to+\infty$ as $n\to+\infty$.
The bound
\begin{equation*}
\text{for }n\geq N\text{ and }t\in[t_n,t_{n+1}]\, ,\qquad\|Y(t)-\bS_n\|_1\leq2\gamma_{n+1}
\end{equation*}
gives $L(Y)\subset\mathcal{L}$, because its right-hand side tends to zero as $t\to+\infty$.
Hence $L(Y)=\mathcal{L}$.
Since Equation~\eqref{eq:apt-discrete} holds almost surely, this finishes the proof of Lemma~\ref{lem:limit-set}.
\end{proof}

For $\bs\in\Dl$ and a compact set $A\subset\Dl$, let $d(\bs,A)\defeq\min_{\bx\in A}\|\bs-\bx\|_1$ be the distance from $\bs$ to $A$.
We now introduce formally the attractors of Definition~\ref{def:attractor}.
A nonempty compact invariant set $A\subset\Dl$ is an \emph{attractor} if there is a neighborhood $W$ of $A$ in $\Dl$ such that
\begin{equation*}
\sup_{\bs_0\in W}d\big(\varphi_t(\bs_0),A\big)\xrightarrow[t\to+\infty]{}0\, .
\end{equation*}
The \emph{basin} $B(A)$ is the set of initial conditions of the ODE in $\Dl$ whose solution converges to $A$, which is an open
subset of $\Dl$.  An equilibrium $\bs^\star$ such
that $\{\bs^\star\}$ is an attractor is called \emph{asymptotically stable}.
All norms on $\R^V$ being equivalent, the definitions of an attractor, of its basin and of an internally chain transitive set do not depend on the norm.
To prove Lemma~\ref{lem:attractors} below, we apply Lemma~\ref{lit:benaim68} (\citealp{benaim99}).
Intuitively, an occupation $\bS_n$ which follows the semiflow $\varphi$ closely enough ends in the attractor, and Theorem~\ref{thm:general} shows that the occupation does so with a probability exponentially close to one.

\begin{lemma}[Attractors]\label{lem:attractors}
Assume that Assumption~\ref{ass:kernel} holds and $\gamma_n = 1/n$.
Let $A$ be an attractor of ODE~\eqref{eq:ode} and $Q\subset B(A)$ a compact set.
There exist $T>0$ and $\delta>0$, which depend only on $A$ and $Q$, such that the following holds.
Let $L_F$, $\tau$ and $L_K$ be the constants of Theorem~\ref{thm:general}, and let
\begin{equation}\label{eq:attractor-constants}
\begin{gathered}
c'\defeq2\tau+4\tau^2L_K(T+1)+L_F(T+1)\, ,\qquad
N_0\defeq\Big\lceil\frac{2(4+2e^{L_FT})}{\delta}\Big\rceil\, ,\\
N_1\defeq\max\Big\{N_0,\Big\lceil\frac{4c'e^{L_F(T+1)}}\delta\Big\rceil\Big\}\, ,\\
c_Q\defeq\frac{\delta^2e^{-2L_F(T+1)}}{128V\tau^2(T+1)}\, ,\qquad
C_Q\defeq\max\Big\{\frac{2}{1-e^{-c_Q}},\,e^{c_QN_1}\Big\}\, .
\end{gathered}
\end{equation}
Then, for any $\bS_N\in Q$,
\begin{equation*}
\P\big(\mathcal{L}\subset A\big)\geq1-C_Q\,e^{-c_QN}\, .
\end{equation*}
In particular, if $\bs^\star\in\Eq$ is asymptotically stable, then, for $A=\{\bs^\star\}$,
$\P(\bS_n\to\bs^\star)\geq1-C_Qe^{-c_QN}$ for any $\bS_N\in Q$.
\end{lemma}

\begin{proof}
Let $A$ be an attractor and let $Q\subset B(A)$ be a compact set, which we assume nonempty.
We apply Lemma~\ref{lit:benaim68} (\citealp{benaim99}) to the semiflow $\varphi$ on the compact $\Dl$ with the $\ell^1$ norm.
This lemma gives $T>0$ and $\delta>0$, which depend only on $A$ and $Q$, such that every asymptotic pseudotrajectory $W:\R_+\to\Dl$ of $\varphi$ with $W(0)\in Q$ and
\begin{equation}\label{eq:benaim-dX}
\sup_{k\geq0}\big\|W(kT+T)-\varphi_T\big(W(kT)\big)\big\|_1<\delta
\end{equation}
satisfies $L(W)\subset A$, where $k \in \mathbb{N}$.
We apply this lemma to the affine interpolation $Y$ of the occupation (Equation~\eqref{eq:interpolation}), and the remaining work is to show that $Y$ satisfies Equation~\eqref{eq:benaim-dX}.

\emph{A sufficient condition for $\mathcal{L}\subset A$.}
With these $T$ and $\delta$, recall the constant $N_0$ of Equation~\eqref{eq:attractor-constants}, and take $N\geq N_0$.
Let $\bS_N\in Q$.
Let $E_N$ be the event that, for all $n\geq N$, $\Delta_n(T+1)<\delta/2$.
The objective is to show that, on $E_N$, we have almost surely $\mathcal{L}\subset A$.
We fix a realization in $E_N$ and, since Equation~\eqref{eq:apt-discrete} holds almost surely, we may assume that it holds for this realization.
Then the affine interpolation $Y$ of $(\bS_n)_{n\geq N}$ is an asymptotic pseudotrajectory of $\varphi$, and $L(Y)=\mathcal{L}$, by the proof of Lemma~\ref{lem:limit-set}.
Moreover, $Y(0)=\bS_N\in Q$, since $t_N=0$.
For every integer $k\geq0$, Equation~\eqref{eq:apt-bound} at $t=kT$ and $h=T$, where $n\geq N$ is the index such that $t_n\leq kT<t_{n+1}$, gives
\begin{equation*}
\big\|Y(kT+T)-\varphi_T\big(Y(kT)\big)\big\|_1\leq\Delta_n(T+1)+\big(4+2e^{L_FT}\big)\gamma_{n+1}\leq\frac\delta2+\frac{4+2e^{L_FT}}{N_0+1}\, ,
\end{equation*}
since $\gamma_{n+1}\leq1/(N+1)\leq1/(N_0+1)$.
The right-hand side of the above display does not depend on $k$, and it is less than $\delta$ by the definition of $N_0$.
Hence $Y$ satisfies Equation~\eqref{eq:benaim-dX}, and applying Lemma~\ref{lit:benaim68} gives $\mathcal{L}=L(Y)\subset A$.
More precisely, on $E_N$, the inclusion $\mathcal{L}\subset A$ holds almost surely, that is, $\P\big(E_N\cap\{\mathcal{L}\not\subset A\}\big)=0$.
Hence, for $N\geq N_0$ and $\bS_N\in Q$,
\begin{equation}\label{eq:EN-inclusion}
\P(E_N)=\P\big(E_N\cap\{\mathcal{L}\subset A\}\big)\leq\P\big(\mathcal{L}\subset A\big)\, .
\end{equation}

\emph{Lower bound on $\P\big(E_N\big)$.}
Recall the constants $c'$, $N_1$ and $c_Q$ of Equation~\eqref{eq:attractor-constants}.
For $n+1\geq N_1$, we have $\gamma_{n+1}\leq\delta e^{-L_F(T+1)}/(4c')$, so that Theorem~\ref{thm:general} applies with $T+1$ in place of $T$ and $\varepsilon=\delta/2$.
We get
$$\P(\Delta_n(T+1)\geq\delta/2)\leq2\exp(-c_Q(n+1)) \, .$$
For $N\geq N_1$, a union bound over $n\geq N$ gives
\begin{equation*}
\P\big(\exists n\geq N:\ \Delta_n(T+1)\geq\delta/2\big)\leq\sum_{n\geq N}2e^{-c_Q(n+1)}\leq\frac{2}{1-e^{-c_Q}}\,e^{-c_QN}\, .
\end{equation*}
The event in the above display is the complement of $E_N$, so that
\begin{equation}\label{eq:all-windows}
\P(E_N)\geq1-\frac{2}{1-e^{-c_Q}}\,e^{-c_QN}\, .
\end{equation}

\emph{The bound on $\P\big(\mathcal{L}\subset A\big)$.}
Recall the constant $C_Q$ of Equation~\eqref{eq:attractor-constants}.
Let $\bS_N\in Q$.
If $N\geq N_1$, then $N\geq N_0$, and Equations~\eqref{eq:EN-inclusion} and~\eqref{eq:all-windows} give
\begin{equation*}
\P\big(\mathcal{L}\subset A\big)\geq\P(E_N)\geq1-\frac{2}{1-e^{-c_Q}}\,e^{-c_QN}\geq1-C_Qe^{-c_QN}\, .
\end{equation*}
If $N<N_1$, then $C_Qe^{-c_QN}\geq e^{c_Q(N_1-N)}>1$, so that the right-hand side of the above bound is negative, thus holds trivially.

\emph{The case of an asymptotically stable equilibrium.}
If $\bs^\star\in\Eq$ is asymptotically stable, then $A=\{\bs^\star\}$ is an attractor by definition.
Since $\mathcal{L}$ is not empty, the inclusion $\mathcal{L}\subset\{\bs^\star\}$ means that $\bS_n\to\bs^\star$, which ends the proof of Lemma~\ref{lem:attractors}.
\end{proof}
Note that, the constants $c_Q$ and $C_Q$ depend on $A$ and $Q$, through $\delta$ and $T$ (given by Lemma~\ref{lit:benaim68}).
Before stating and proving Lemma~\ref{lem:unstable}, we need an intermediate result which lower bounds the variance of the solution of the Poisson equation~\eqref{eq:poisson} projected on any direction of $\T$.
Recall that $\bu_{\bs}(a)$ and $\bar\bu_{\bs}(a)$ are defined in Lemma~\ref{lem:poisson}.

\begin{lemma}[Lower bound on the variance of the noise]\label{lem:exciting}
Under Assumption~\ref{ass:kernel}, let $c_0\defeq\eta/(1+\sqrt V)^2$, where $\eta>0$ is defined in Assumption~\ref{ass:kernel}.
For any $\bs\in\Dl$, $a\in[V]$ and $\bz\in\T$,
\begin{equation*}
\operatorname{Var}\big(\bz^\top\bu_{\bs}(x)\big)=\sum_{b \in [V]} K_{\bs}(a,b)\big(\bz^\top(\bu_{\bs}(b)-\bar\bu_{\bs}(a))\big)^2\geq c_0\|\bz\|_2^2\, ,
\end{equation*}
where $x$ is a random variable with distribution $K_{\bs}(a,\cdot) \in \Delta$.
\end{lemma}
\begin{proof}
Fix $\bs\in\Dl$, $a\in[V]$ and $\bz\in\T$.
We write $\bK\defeq\bK_{\bs}$ and $\bpi\defeq\bpi(\bs)$.
Let $c\defeq\bz^\top\bar\bu_{\bs}(a)$ and $\mathbf{y}\defeq\bU_{\bs}\bz-c\,\bone$, where the matrix $\bU_{\bs}$ is defined in Lemma~\ref{lem:poisson}.
The coordinates of $\mathbf{y}$ are $y_b=\bz^\top(\bu_{\bs}(b)-\bar\bu_{\bs}(a))$.
Since $K(a,b)\geq\eta$ for all $b$ (Assumption~\ref{ass:kernel}), we get
\begin{equation*}
\operatorname{Var}\big(\bz^\top\bu_{\bs}(x)\big)=\sum_bK(a,b)\,y_b^2\geq\eta\,\|\mathbf{y}\|_2^2\, .
\end{equation*}
It remains to show that $\|\mathbf{y}\|_2\geq\|\bz\|_2/(1+\sqrt V)$.
By the Poisson equation~\eqref{eq:poisson} and since $\bK\bone=\bone$,
\begin{equation*}
(\bI-\bK)\,\mathbf{y}=(\bI-\bK)\bU_{\bs}\bz-c\,(\bI-\bK)\bone=\bz-(\bpi^\top\bz)\,\bone\, .
\end{equation*}
Since $\bz^\top\bone=0$,
\begin{equation}\label{eq:exciting-lower}
\|\bz-(\bpi^\top\bz)\,\bone\|_2^2=\|\bz\|_2^2+V(\bpi^\top\bz)^2\geq\|\bz\|_2^2\, .
\end{equation}
By Jensen's inequality and since $K(a,b)\leq1$, we have
\begin{equation*}
\|\bK\mathbf{y}\|_2^2=\sum_{a'=1}^V\Big(\sum_{b=1}^VK(a',b)\,y_b\Big)^2\leq\sum_{a'=1}^V\sum_{b=1}^VK(a',b)\,y_b^2\leq V\|\mathbf{y}\|_2^2\, .
\end{equation*}
The triangle inequality and the bound of the above display give
\begin{equation}\label{eq:exciting-upper}
\|(\bI-\bK)\,\mathbf{y}\|_2\leq\|\mathbf{y}\|_2+\|\bK\mathbf{y}\|_2\leq(1+\sqrt V)\,\|\mathbf{y}\|_2\, .
\end{equation}
Since $(\bI-\bK)\,\mathbf{y}=\bz-(\bpi^\top\bz)\,\bone$, bounds~\eqref{eq:exciting-lower} and~\eqref{eq:exciting-upper} give
\begin{equation*}
\|\bz\|_2\leq\|(\bI-\bK)\,\mathbf{y}\|_2\leq(1+\sqrt V)\,\|\mathbf{y}\|_2\, .\qedhere
\end{equation*}
\end{proof}
To prove Lemma~\ref{lem:unstable} below, we apply Corollary~\ref{lem:nonconv}, which states Theorem~\ref{lit:rt} (\citealp{raimond23}) in our setting.
The occupation $\bS_n$ follows the recursion of Equation~\eqref{eq:noisy-euler}, whose noise $\bxi_{n+1}$ is not a martingale difference, so that Corollary~\ref{lem:nonconv} does not apply directly to $\bS_n$.
Thus, we introduce a sequence $\widetilde\bS_n$ which follows a similar recursion, whose noise is the martingale difference $\bD_{n+1}$ of Lemma~\ref{lem:noise-split}.
Then Corollary~\ref{lem:nonconv} applies to $\widetilde\bS_n$ and gives $\P(\widetilde\bS_n\to\bs^\star)=0$.
Since $\|\widetilde\bS_n-\bS_n\|_2$ tends to zero, we deduce that $\P(\bS_n\to\bs^\star)=0$.
\begin{lemma}[Unstable equilibria]\label{lem:unstable}
Assume that Assumption~\ref{ass:kernel} holds and $\gamma_n = 1/n$.
If $\bs^\star\in\Eq$ is such that the Jacobian of $\bF$ at $\bs^\star$,
restricted to $\T$, has an eigenvalue with positive real part, then $\P(\bS_n\to\bs^\star)=0$.
\end{lemma}

\begin{proof}
Let $\mathcal{H}\defeq\{\bs\in\R^V:\ \bone^\top\bs=1\}$.
The bounds of Lemmas~\ref{lem:poisson} and~\ref{lem:pi-lipschitz} and Lemma~\ref{lem:noise-split} are stated in the $\ell^1$ norm, and we apply them using $\|\mathbf{x}\|_2\leq\|\mathbf{x}\|_1\leq\sqrt V\|\mathbf{x}\|_2$. 

\emph{A recursion for $\widetilde\bS_n$.}
Let $\bY_n\defeq\bar\bu_{\bS_n}(x_n)$ ($\bar\bu_{\bs}(a)$ is defined in Lemma~\eqref{lem:poisson}) and $\widetilde\bS_n\defeq\bS_n+\gamma_n\bY_n$, which differs from $\bS_n$ by at most $\tau\gamma_n$ (Lemma~\ref{lem:poisson}).
The point $\widetilde\bS_n$ need not lie in $\Dl$.
We extend $\bF$ to $\R^V$ by $\bF\circ P_\Delta$, where $P_\Delta$ is the Euclidean projection onto $\Dl$, which is $1$-Lipschitz.
By abuse of notation, we still denote $\bF\circ P_\Delta$ by $\bF$.
This extension $\bF\circ P_\Delta$ is Lipschitz on $\R^V$ and takes its values in $\T$.
By Lemma~\ref{lem:noise-split} and Equation~\eqref{eq:R-split}, for all $n\geq N$,
\begin{equation*}
\bS_{n+1}=\bS_n+\gamma_{n+1}\Big(\bF(\bS_n)+\bD_{n+1}+\bY_n-\bY_{n+1}+\bar\bu_{\bS_{n+1}}(x_{n+1})-\bar\bu_{\bS_n}(x_{n+1})\Big)\, .
\end{equation*}
Adding $\gamma_{n+1}\bY_{n+1}$ to both sides of the above display, replacing the first $\bS_n$ of the right side by $\widetilde\bS_n-\gamma_n\bY_n$, and adding and subtracting $\bF(\widetilde\bS_n)$, we get, since $\gamma_{n+1}-\gamma_n=-\gamma_n\gamma_{n+1}$,
\begin{align}
\widetilde\bS_{n+1}&=\widetilde\bS_n+\gamma_{n+1}\big(\bF(\widetilde\bS_n)+\bD_{n+1}+\mathbf{r}_{n+1}\big)\, ,\label{eq:tilde-rec}\\
\mathbf{r}_{n+1}&\defeq\Big[\bF(\bS_n)-\bF(\widetilde\bS_n)\Big]-\Big[\gamma_n\bY_n\Big]+\Big[\bar\bu_{\bS_{n+1}}(x_{n+1})-\bar\bu_{\bS_n}(x_{n+1})\Big]\, .\notag
\end{align}
We bound each of the three brackets in the definition of $\mathbf{r}_{n+1}$ by a constant times $\gamma_{n+1}$.
For the first bracket, we use that $\bF$ is Lipschitz on $\R^V$, that $\|\widetilde\bS_n-\bS_n\|_2\leq\tau\gamma_n$ and that $\gamma_n\leq2\gamma_{n+1}$.
For the second bracket, we use that $\|\bY_n\|_2\leq\tau$ (Lemma~\ref{lem:poisson}) and that $\gamma_n\leq2\gamma_{n+1}$.
For the third bracket, we use that $\bs\mapsto\bar\bu_{\bs}(a)$ is Lipschitz on $\Dl$ (Lemma~\ref{lem:pi-lipschitz}) and that $\|\bS_{n+1}-\bS_n\|_2\leq2\gamma_{n+1}$.
Hence $\|\mathbf{r}_{n+1}\|_2\leq C\gamma_{n+1}$ for a constant $C>0$.

\emph{The recursion for $\widetilde\bS_n$ is the recursion of Corollary~\ref{lem:nonconv}.}
The vectors $\bu_{\bs}(a)$ and $\bar\bu_{\bs}(a)$ have zero sum, by Equation~\eqref{eq:rowsU}, and we recall that the extension of $\bF$ takes its values in $\T$.
Hence $\bD_{n+1}$ and $\mathbf{r}_{n+1}$ lie in $\T$, and $\widetilde\bS_n$ lies in the hyperplane $\mathcal{H}$.
Since $\bone^\top\bD_{n+1}=0$, the assumption of Corollary~\ref{lem:nonconv} on $\E[(\bv^\top\bd_{n+1})^2\mid\F_n]$ fails in $\R^V$ for $\bv=\bone$, so that we cannot apply this corollary in $\R^V$.
Let $\bQ\in\R^{V\times(V-1)}$ be a matrix whose columns form an orthonormal basis of $\T$.
Multiplying Equation~\eqref{eq:tilde-rec} by $\bQ^\top$ gives the recursion of Corollary~\ref{lem:nonconv} in $\R^{V-1}$, with $\bz_n=\bQ^\top\widetilde\bS_n$, $\bz^\star=\bQ^\top\bs^\star$, $\bh(\bz)=\bQ^\top\bF(\bone/V+\bQ\bz)$, $\bd_{n+1}=\bQ^\top\bD_{n+1}$ and $n_0=N$, the remainder being $\bQ^\top\mathbf{r}_{n+1}$.
Since $\|\bQ^\top\bv\|_2=\|\bv\|_2$ for all $\bv\in\T$, the bounds on the norms of $\bD_{n+1}$ and $\mathbf{r}_{n+1}$ stay the same.
To finish the proof, we need to check the remaining assumptions of Corollary~\ref{lem:nonconv}.

\emph{The map $\bh$ satisfies the assumptions of Corollary~\ref{lem:nonconv}.}
The coordinates of $\bs^\star$ are at least $\eta$ (Lemma~\ref{lem:frozen} and $\bs^\star=\bpi(\bs^\star)$). Thus, the points of $\mathcal{H}$ close enough to $\bs^\star$ are in $\Dl$, where the extension $\bF\circ P_\Delta$ coincides with $\bF$.
For every point $\bs \in \mathcal{H}$, $\bs=\bone/V+\bQ\bQ^\top\bs$, so that $\bh(\bQ^\top\bs)=\bQ^\top\bF(\bs)$.
At $\bs=\bs^\star$, we get $\bs^\star=\bone/V+\bQ\bz^\star$ and $\bh(\bz^\star)=\bQ^\top\bF(\bs^\star)=\mathbf{0}$.
Hence, for $\bz\in\R^{V-1}$, since $\|\bQ\bv\|_2=\|\bv\|_2$ for all $\bv\in\R^{V-1}$, we have
\begin{equation*}
\Big\|\frac1V\,\bone+\bQ\bz-\bs^\star\Big\|_2=\|\bQ(\bz-\bz^\star)\|_2=\|\bz-\bz^\star\|_2\, .
\end{equation*}
Thus, for $\bz$ close enough to $\bz^\star$, the point $\bone/V+\bQ\bz$ is in $\Dl$, where $\bF(\bs)=\bpi(\bs)-\bs$.
Using this fact, since $\bpi$ is of class $C^2$ on an open set containing $\Dl$ (Lemma~\ref{lem:frozen}), the map $\bh$ is of class $C^2$ near $\bz^\star$, and the chain rule applied to $\bh(\bz)=\bQ^\top\bF(\bone/V+\bQ\bz)$ gives
\begin{equation*}
D\bh(\bz^\star)=\bQ^\top\,\mathrm{D}\bF(\bs^\star)\,\bQ\, .
\end{equation*}
By the assumption of Lemma~\ref{lem:unstable}, there exist $\lambda\in\mathbb{C}$ and $\bv\in\mathbb{C}^V\setminus\{\mathbf{0}\}$ such that $\operatorname{Re}\lambda>0$, $\bone^\top\bv=0$ and $\mathrm{D}\bF(\bs^\star)\bv=\lambda\bv$.
Since $\bQ\bQ^\top\bv=\bv$, the vector $\mathbf{c}\defeq\bQ^\top\bv\in\mathbb{C}^{V-1}$ is not zero, and
\begin{equation*}
D\bh(\bz^\star)\,\mathbf{c}=\bQ^\top\,\mathrm{D}\bF(\bs^\star)\,\bQ\bQ^\top\bv=\bQ^\top\,\mathrm{D}\bF(\bs^\star)\,\bv=\lambda\,\mathbf{c}\, .
\end{equation*}
Hence $D\bh(\bz^\star)$ has the eigenvalue $\lambda$, with positive real part.

\emph{The noise $\bd_{n+1}$ satisfies the assumptions of Corollary~\ref{lem:nonconv}.}
$\widetilde\bS_n$ is a function of $x_1,\ldots,x_n$ and $\mathbf{r}_{n+1}$ is a function of $x_1,\ldots,x_{n+1}$, hence they are respectively $\F_n$-measurable and $\F_{n+1}$-measurable.
By Lemma~\ref{lem:noise-split}, $\bD_{n+1}$ is $\F_{n+1}$-measurable, $\|\bD_{n+1}\|_2\leq2\tau$ and $\E[\bD_{n+1}\mid\F_n]=\mathbf{0}$.
Since $\bd_{n+1}=\bQ^\top\bD_{n+1}$ and $\|\bQ^\top\bv\|_2=\|\bv\|_2$ for all $\bv\in\T$, we get
\begin{equation*}
\E[\bd_{n+1}\mid\F_n]=\bQ^\top\,\E[\bD_{n+1}\mid\F_n]=\mathbf{0}\qquad\text{and}\qquad\|\bd_{n+1}\|_2=\|\bD_{n+1}\|_2\leq2\tau\, .
\end{equation*}
It remains to prove the lower bound of Corollary~\ref{lem:nonconv} on $\E[(\bv^\top\bd_{n+1})^2\mid\F_n]$.
Let $\bv\in\R^{V-1}$.
Since $\bd_{n+1}=\bQ^\top\bD_{n+1}$, and since $\bD_{n+1}=\bu_{\bS_n}(x_{n+1})-\bar\bu_{\bS_n}(x_n)$ by Equation~\eqref{eq:noise-split},
\begin{equation*}
\bv^\top\bd_{n+1}=(\bQ\bv)^\top\bD_{n+1}=(\bQ\bv)^\top\big(\bu_{\bS_n}(x_{n+1})-\bar\bu_{\bS_n}(x_n)\big)\, .
\end{equation*}
Given $\F_n$, $x_{n+1}$ has the law $K_{\bS_n}(x_n,\cdot)$, so that
\begin{equation*}
\E\big[(\bv^\top\bd_{n+1})^2\mid\F_n\big]=\sum_{b\in[V]}K_{\bS_n}(x_n,b)\Big((\bQ\bv)^\top\big(\bu_{\bS_n}(b)-\bar\bu_{\bS_n}(x_n)\big)\Big)^2\, .
\end{equation*}
By Lemma~\ref{lem:exciting}, applied with $\bs=\bS_n$, $a=x_n$ and $\bz=\bQ\bv\in\T$, the sum of the above display is at least $c_0\|\bQ\bv\|_2^2$.
Since $\|\bQ\bv\|_2=\|\bv\|_2$, we get
\begin{equation*}
\E\big[(\bv^\top\bd_{n+1})^2\mid\F_n\big]\geq c_0\|\bQ\bv\|_2^2=c_0\|\bv\|_2^2\, .
\end{equation*}

\emph{Conclusion.}
Corollary~\ref{lem:nonconv} gives $\P(\bQ^\top\widetilde\bS_n\to\bQ^\top\bs^\star)=0$.
Since $\widetilde\bS_n-\bs^\star\in\T$, we have $\|\bQ^\top\widetilde\bS_n-\bQ^\top\bs^\star\|_2=\|\widetilde\bS_n-\bs^\star\|_2$, so that $\P(\widetilde\bS_n\to\bs^\star)=0$.
Since $\|\widetilde\bS_n-\bS_n\|_2\leq\tau\gamma_n$ tends to zero as $n \to + \infty$, the events $\{\widetilde\bS_n\to\bs^\star\}$ and $\{\bS_n\to\bs^\star\}$ are the same.
\end{proof}

\subsection{Hyperbolic attractors}
We justify the claim made after Definition~\ref{def:equilibria}, that a hyperbolic attractor $\bs^\star$ is an attractor in the sense of Definition~\ref{def:attractor}.
This is an application of Theorem~\ref{lit:teschl610} (\citealp{teschl12}).
It says that an equilibrium whose Jacobian has only eigenvalues with a negative real part is exponentially stable.
Hence the solutions started close to $\bs^\star$ converge to $\bs^\star$ uniformly, which is what Definition~\ref{def:attractor} asks of set $\{\bs^\star\}$.
Remark that we cannot apply Theorem~\ref{lit:teschl610} on $\R^V$, as $\Dl$ contains no open subset of $\R^V$.
So we apply it in $\R^{V-1}$, using the change of coordinates $\bz=\bQ^\top\bs$, where $\bQ$ is the orthonormal matrix defined in the proof of Lemma~\ref{lem:unstable}.
In these coordinates, $\bF$ becomes the vector field $\bz\mapsto\bQ^\top\bF(\bone/V+\bQ\bz)$, which is of class $C^2$ on an open ball of $\R^{V-1}$ around $\bQ^\top\bs^\star$.

\section{Proofs of the results of Section~\ref{sec:steering} on activation steering}\label{app:steering}
In this section, we prove the results of Section~\ref{sec:steering} on activation steering. 
Before doing so, we show that the steered ODE~\eqref{eq:ode-steered} is well defined for model~\eqref{eq:model}, without normalization in Lemma~\ref{lem:steered-wellposed} and with normalization in Lemma~\ref{lem:ln-wellposed}.

\textbf{Notation.}
We recall the following notation, $\bbeta=\bW\bv \in \R^V$ is the unembedded steering vector and $b_c \in [V]$ is the token at which $\bbeta$ is largest, which is assumed unique.
This uniqueness assumption is not restrictive in practice, since it is unlikely that the two largest entries of $\bbeta$ are numerically equal.
The steered kernel of Section~\ref{sec:steering} is $\bK^\alpha_{\bs}(a,:)=\softmax(\bW\bh_a(\bs)+\alpha\bbeta)$, and can be rewritten as follows \citep[Lemma~B.3]{taimeskhanov26}:
\begin{equation}\label{eq:steered-kernel}
K^\alpha_{\bs}(a,b)=\frac{K_{\bs}(a,b)\,\exp(\alpha\bbeta_b)}{\sum_{c=1}^VK_{\bs}(a,c)\,\exp(\alpha\bbeta_c)}\, .
\end{equation}
We denote by $\bF_\alpha\defeq\bpi_\alpha-\mathrm{id}$ the vector field of ODE~\eqref{eq:ode-steered}, by $\bJ_\alpha(\bs)$ its Jacobian at $\bs$ restricted to $\T$, and by $\varphi^\alpha_t(\bx)$ the value at time $t\geq0$ of the solution of ODE~\eqref{eq:ode-steered} started at $\bx\in\Dl$, so that $\bs_\alpha(t)=\varphi^\alpha_t(\bS_N)$.
First, we show that the steered ODE~\eqref{eq:ode-steered} is well defined at every strength.

\begin{lemma}[The steered ODE is well defined at every strength]\label{lem:steered-wellposed}
For every $\alpha\in\R$,
the steered kernel $\bs\mapsto\bK^\alpha_{\bs}$ satisfies Assumption~\ref{ass:kernel}.
For every $\bs\in\Dl$, the matrix $\bK^\alpha_{\bs}$ has a unique stationary distribution $\bpi_\alpha(\bs)$, with positive coordinates, and the map $\bpi_\alpha$ is differentiable on an open set containing $\Dl$.
As a consequence, from every initial condition $ \bs_0 \in \Dl$, ODE~\eqref{eq:ode-steered} has a unique solution, which is defined on $[0,+\infty)$ and stays in $\Dl$.
\end{lemma}
\begin{proof}
The steered kernel $\bK^\alpha_{\bs}$ is the kernel of Definition~\ref{def:kernel-heads} with $H=1$, $\bh^1_a=\bh_a$ and the map $\Psi(\bw,\bh)\defeq\bh+\alpha\bv$.
This map is real analytic, so Proposition~\ref{prop:generality} applies, and the steered kernel $\bK^\alpha_{\bs}$ satisfies Assumption~\ref{ass:kernel}.
As a consequence, Lemma~\ref{lem:frozen} applies to it, and so does the first step of the proof of Proposition~\ref{prop:wellposed}, since this step depends on the kernel only through Assumption~\ref{ass:kernel}.
Lemma~\ref{lem:frozen} gives the unique stationary distribution $\bpi_\alpha(\bs)$ of $\bK^\alpha_{\bs}$, with positive coordinates, and the differentiability of $\bpi_\alpha$ on an open set containing $\Dl$.
The first step of the proof of Proposition~\ref{prop:wellposed} gives, from every initial condition $\bs_0\in\Dl$, a unique solution of ODE~\eqref{eq:ode-steered}, which is defined on $[0,+\infty)$ and stays in $\Dl$.
\end{proof}

\textbf{Notation.}
Let $\mathbf{g}\in\R^d$ be a gain, $\mathbf{b}\in\R^d$ a bias, $\epsilon\geq0$, and let $\mathbf{P}\in\R^{d\times d}$ be an orthogonal projection matrix, that is, $\mathbf{P}^2=\mathbf{P}=\mathbf{P}^\top$.
We define a general normalization, which includes both LayerNorm and RMSNorm, as
\begin{equation}\label{eq:ln}
\mathrm{LN}_\epsilon(\bx)\defeq\sqrt d\;\mathbf{g}\odot\phi_\epsilon(\mathbf{P}\bx)+\mathbf{b}\,,\qquad\phi_\epsilon(\mathbf{y})\defeq\frac{\mathbf{y}}{\sqrt{\|\mathbf{y}\|_2^2+\epsilon d}}\,.
\end{equation}
The above display is the LayerNorm defined in the proof of Proposition~\ref{prop:generality} when $\mathbf{P}=\bI-\frac1d\bone\bone^\top$, and the RMSNorm when $\mathbf{P}=\bI$ and $\mathbf{b}=\mathbf{0}$.
In Lemma~\ref{lem:ln-wellposed} and in Appendix~\ref{app:corner-ln}, $\bK^\alpha_{\bs}$ is the kernel of Proposition~\ref{prop:corner-ln}, that is,
\begin{equation*}
\bK^\alpha_{\bs}(a,:)=\softmax\big(\bW\,\mathrm{LN}_\epsilon(\bh_a(\bs)+\alpha\bv)\big)\, ,
\end{equation*}
and $\bpi_\alpha$, $\bJ_\alpha$, ODE~\eqref{eq:ode-steered} and $\bs_\alpha$ all depend on this kernel.
Let $\bar{\bv}\defeq\mathbf{P}\bv$, with $\bv$ the steering vector.
The assumption of Proposition~\ref{prop:corner-ln} reads $\bar{\bv}\neq\mathbf{0}$ for both LayerNorm and RMSNorm.
As in Lemma~\ref{lem:steered-wellposed}, we now prove that the steered ODE~\eqref{eq:ode-steered} is well defined for our model~\eqref{eq:model} with normalization.
\begin{lemma}[The steered ODE with normalization is well defined at every strength]\label{lem:ln-wellposed}
Let $\epsilon>0$ and $\alpha\in\R$.
Then the steered kernel $\bs\mapsto\bK^\alpha_{\bs}$ satisfies Assumption~\ref{ass:kernel}.
For every $\bs\in\Dl$, the matrix $\bK^\alpha_{\bs}$ has a unique stationary distribution $\bpi_\alpha(\bs)$, with positive coordinates, and the map $\bpi_\alpha$ is differentiable on an open set containing $\Dl$.
As a consequence, from every initial condition $\bs_0\in\Dl$, ODE~\eqref{eq:ode-steered} has a unique solution, which is defined on $[0,+\infty)$ and stays in $\Dl$.
For $\epsilon=0$, if $\bar{\bv}\neq\mathbf{0}$, $R_V>0$ and $\alpha\geq2R_V/\|\bar{\bv}\|_2$, all the above holds.
\end{lemma}
\begin{proof}
Let $\alpha\in\R$ if $\epsilon>0$, and $\alpha\geq2R_V/\|\bar{\bv}\|_2$ if $\epsilon=0$.
If $\epsilon>0$, the square root in the denominator of Equation~\eqref{eq:ln} is at least $\sqrt{\epsilon d}>0$, so $\mathrm{LN}_\epsilon$ is real analytic on $\R^d$.
Then $\bK^\alpha_{\bs}$ is the kernel of Definition~\ref{def:kernel-heads} with $H=1$, $\bh^1_a=\bh_a$ and the map $\Psi(\bw,\bh)\defeq\mathrm{LN}_\epsilon(\bh+\alpha\bv)$.
The map $\Psi$ is real analytic, so Proposition~\ref{prop:generality} applies, and the steered kernel $\bK^\alpha_{\bs}$ satisfies Assumption~\ref{ass:kernel}.

Assume now that $\epsilon=0$.
The map $\mathrm{LN}_\epsilon$ is then real analytic at every $\bx\in\R^d$ such that $\mathbf{P}\bx\neq\mathbf{0}$.
For $\bs\in\Dl$ and $a\in[V]$, we have $\|\mathbf{P}(\bh_a(\bs)+\alpha\bv)\|_2\geq\alpha\|\bar{\bv}\|_2/2>0$ by Equation~\eqref{eq:far-origin}.
So, by continuity, there is an open set $U_\alpha$ containing $\Dl$, and contained in the open set $U$ of Proposition~\ref{prop:regularity}, such that $\mathbf{P}(\bh_a(\bs)+\alpha\bv)\neq\mathbf{0}$ for all $\bs\in U_\alpha$ and $a\in[V]$.
Therefore, the kernel $\bK^\alpha_{\bs}$ is real analytic in $\bs$ on $U_\alpha$.
Its rows are softmaxes, so they sum to one.
The logits $\bW\,\mathrm{LN}_\epsilon(\bh_a(\bs)+\alpha\bv)$ are continuous in $\bs$ on the compact set $\Dl$, so there is $B'>0$ such that the coordinates of these logits lie in $[-B',B']$ for all $\bs\in\Dl$ and $a\in[V]$.
Equation~\eqref{eq:softmax-lower}, with $B'$ in place of $B$, then gives $K^\alpha_{\bs}(a,b)\geq e^{-2B'}/V$ for all $\bs\in\Dl$ and $a,b\in[V]$.
Hence the steered kernel $\bK^\alpha_{\bs}$ also satisfies Assumption~\ref{ass:kernel} when $\epsilon=0$.

In both cases $\epsilon>0$ and $\epsilon=0$, Lemma~\ref{lem:frozen} applies to the steered kernel $\bK^\alpha_{\bs}$, and so does the first step of the proof of Proposition~\ref{prop:wellposed}, since this step depends on the kernel only through Assumption~\ref{ass:kernel}.
Lemma~\ref{lem:frozen} gives the unique stationary distribution $\bpi_\alpha(\bs)$ of $\bK^\alpha_{\bs}$, with positive coordinates, and the differentiability of $\bpi_\alpha$ on an open set containing $\Dl$.
The first step of the proof of Proposition~\ref{prop:wellposed} gives, from every initial condition $\bs_0\in\Dl$, a unique solution of ODE~\eqref{eq:ode-steered}, which is defined on $[0,+\infty)$ and stays in $\Dl$.
\end{proof}

\subsection{Proof of Proposition~\ref{lem:corner}}\label{app:constants}

Proposition~\ref{lem:corner-q} below is our Proposition~\ref{lem:corner} with explicit constants expression.
The proof mainly relies on the fact that, for $\alpha$ large enough, the map $\bpi_\alpha$ is a contraction of the simplex $\Dl$.
Thus we need to prove new Lipschitz bounds on $\bpi_\alpha$, similar to those of Lemma~\ref{lem:pi-lipschitz}, but which depend on $\alpha$.
Recall that $K_{\bs}(a,b)\geq\eta$ for all $\bs\in\Dl$ and $a,b\in[V]$ (Proposition~\ref{prop:regularity}).
Let $L_z>0$ be a Lipschitz constant of the model logits, that is, 
\begin{equation*}
\|\bW\bh_a(\bs)-\bW\bh_a(\bs')\|_\infty\leq L_z\,\|\bs-\bs'\|_1\qquad\text{for all }\bs,\bs'\in\Dl\text{ and }a\in[V]\, .
\end{equation*}
The constant $L_z$ exists by the proof of Proposition~\ref{prop:regularity} (Equations~\eqref{eq:lip-logits} and~\eqref{eq:lip-weights}).
Let $\gamma\defeq\bbeta_{b_c}-\max_{b\neq b_c}\bbeta_b>0$ be the gap between the largest entry of $\bbeta$ and its second largest entry.
Recall from Section~\ref{sec:steering} the critical steering strength $\alpha_c$, and let $\varepsilon(\alpha)$ be the bound of Proposition~\ref{lem:corner}, that is,
\begin{equation}\label{eq:eps-alpha}
\varepsilon(\alpha)\defeq\frac{2(V-1)}{\eta}\,e^{-\alpha\gamma}\qquad\text{and}\qquad\alpha_c\defeq\frac1\gamma\log\frac{2(V-1)\big(1+16\sqrt V\,L_z\big)}{\eta}\, .
\end{equation}

\begin{proposition}[Simplex $\Delta$ corner attractor, explicit constants]\label{lem:corner-q}
For every $\alpha\geq\alpha_c>0$, ODE~\eqref{eq:ode-steered} has a unique equilibrium $X(\alpha)\in\Dl$, which is a hyperbolic attractor.
More precisely, the map $\bs\mapsto\bpi_\alpha(\bs)$ is a contraction of $(\Dl,\|\cdot\|_1)$ with constant $1/(8\sqrt V)$. The Jacobian of $\bpi_\alpha-\mathrm{id}$ at $X(\alpha)$ restricted to $\T$ has all its eigenvalues $\lambda$ satisfying $\operatorname{Re}(\lambda)\leq-\frac12$.
Additionally, every solution $\bs_\alpha$ of the steered ODE~\eqref{eq:ode-steered} satisfies $\|\bs_\alpha(t)-X(\alpha)\|_1\leq e^{-t/2}\|\bs_\alpha(0)-X(\alpha)\|_1$ for $t\geq0$, and
\begin{equation*}
\|X(\alpha)-\be_{b_c}\|_1 \leq\varepsilon(\alpha)\, .
\end{equation*}
\end{proposition}

We first prove a perturbation bound on the stationary distribution, which we then use in Lemma~\ref{lem:rows} to prove the Lipschitz bound on $\bpi_\alpha$.
\begin{lemma}[Perturbation of the stationary distribution]\label{lem:close-rows}
Let $\bp\in\Dl$ and $\varepsilon\geq0$.
Let $\bK\in\R^{V\times V}$ be a row-stochastic matrix, such that
\begin{equation}\label{eq:rows-close}
\|\bK(a,:)-\bp^\top\|_1\leq\varepsilon\qquad\text{for all }a\in[V]\, .
\end{equation}
Then every stationary distribution $\bpi\in\Dl$ of $\bK$ satisfies $\|\bpi-\bp\|_1\leq\varepsilon$.
If moreover $\varepsilon<1$, then, for every row-stochastic matrix $\bK'\in\R^{V\times V}$ and every stationary distribution $\bpi'\in\Dl$ of $\bK'$, we have
\begin{equation}\label{eq:pi-close-lip}
\|\bpi'-\bpi\|_1\leq\frac1{1-\varepsilon}\,\max_{a\in[V]}\|\bK'(a,:)-\bK(a,:)\|_1\, .
\end{equation}
\end{lemma}

Equation~\eqref{eq:pi-close-lip} is a bound of \citet{seneta88} on the perturbation of a stationary distribution.
We prove it again below for completeness, since its proof is short.

\begin{proof}
\emph{The stationary distribution $\bpi$ is within $\varepsilon$ of $\bp$.}
Since $\bpi^\top=\bpi^\top\bK$, $\bpi_a\geq0$ and $\sum_a\bpi_a=1$, the triangle inequality and Equation~\eqref{eq:rows-close} give
\begin{equation*}
\|\bpi-\bp\|_1=\Big\|\sum_{a=1}^V\bpi_a\big(\bK(a,:)-\bp^\top\big)\Big\|_1\leq\sum_{a=1}^V\bpi_a\,\big\|\bK(a,:)-\bp^\top\big\|_1\leq\varepsilon\, .
\end{equation*}

\emph{The matrix $\bK$ contracts the vectors with zero sum.}
Let $\boldsymbol\lambda\in\R^V$ be such that $\bone^\top\boldsymbol\lambda=0$.
Since $\sum_a\boldsymbol\lambda_a=0$, we have $\boldsymbol\lambda^\top\bK=\sum_a\boldsymbol\lambda_a\big(\bK(a,:)-\bp^\top\big)$. The triangle inequality and Equation~\eqref{eq:rows-close} give
\begin{equation}\label{eq:zero-sum-close}
\|\boldsymbol\lambda^\top\bK\|_1\leq\sum_{a=1}^V|\boldsymbol\lambda_a|\,\big\|\bK(a,:)-\bp^\top\big\|_1\leq\varepsilon\,\|\boldsymbol\lambda\|_1\, .
\end{equation}

\emph{Bound on the perturbation of the stationary distribution.}
Assume that $\varepsilon<1$.
By the stationarity of $\bpi'$ and of $\bpi$,
\begin{equation*}
(\bpi'-\bpi)^\top=\bpi'^\top\bK'-\bpi^\top\bK=\bpi'^\top(\bK'-\bK)+(\bpi'-\bpi)^\top\bK\, .
\end{equation*}
Since $\bone^\top(\bpi'-\bpi)=0$, Equation~\eqref{eq:zero-sum-close} gives $\|(\bpi'-\bpi)^\top\bK\|_1\leq\varepsilon\,\|\bpi'-\bpi\|_1$.
Taking the $\ell^1$ norm in the above display, we get
\begin{align*}
(1-\varepsilon)\,\|\bpi'-\bpi\|_1&\leq\big\|\bpi'^\top(\bK'-\bK)\big\|_1\\
&=\Big\|\sum_{a=1}^V\bpi'_a\big(\bK'(a,:)-\bK(a,:)\big)\Big\|_1\\
&\leq\max_{a\in[V]}\|\bK'(a,:)-\bK(a,:)\|_1
&&\text{(since $\bpi'_a\geq0$ and $\textstyle\sum_a\bpi'_a=1$)}\, ,
\end{align*}
which is Equation~\eqref{eq:pi-close-lip}.
\end{proof}

The next lemma is the crux of the proof, since it shows that $\bpi_\alpha$ is a contraction for $\alpha$ large enough.
\begin{lemma}[Lipschitz bounds on the steered kernel $\bK^\alpha_{\bs}$ and on $\bpi_\alpha$]\label{lem:rows}
Let $\alpha\geq0$, $\bs,\bs'\in\Dl$ and $a\in[V]$.
Then
\begin{equation*}
\|\bK^\alpha_{\bs}(a,:)-\be_{b_c}^\top\|_1\leq\varepsilon(\alpha)\qquad\text{and}\qquad\|\bpi_\alpha(\bs)-\be_{b_c}\|_1\leq\varepsilon(\alpha)\, .
\end{equation*}
Moreover
\begin{align}
\|\bK^\alpha_{\bs}(a,:)-\bK^\alpha_{\bs'}(a,:)\|_1&\leq2\varepsilon(\alpha)L_z\|\bs-\bs'\|_1\,,\label{eq:row-lip}\\
\|\bpi_\alpha(\bs)-\bpi_\alpha(\bs')\|_1&\leq\frac{2\varepsilon(\alpha)L_z}{1-\varepsilon(\alpha)}\|\bs-\bs'\|_1\,,\label{eq:pi-lip}
\end{align}
where Equation~\eqref{eq:pi-lip} holds when $\varepsilon(\alpha)<1$.
\end{lemma}

\begin{proof}
\emph{The row $\bK^\alpha_{\bs}(a,:)$ is within $\varepsilon(\alpha)$ of $\be_{b_c}^\top$.}
Let a token $b\neq b_c$.
Keeping only the term $c=b_c$ of the denominator of Equation~\eqref{eq:steered-kernel} gives
\begin{equation}\label{eq:off-corner}
K^\alpha_{\bs}(a,b)=\frac{K_{\bs}(a,b)\,e^{\alpha\bbeta_b}}{\sum_{c=1}^VK_{\bs}(a,c)\,e^{\alpha\bbeta_c}}\leq\frac{K_{\bs}(a,b)\,e^{\alpha\bbeta_b}}{K_{\bs}(a,b_c)\,e^{\alpha\bbeta_{b_c}}}\leq\frac{e^{-\alpha\gamma}}{\eta}\, ,
\end{equation}
since $K_{\bs}(a,b)\leq1$, $K_{\bs}(a,b_c)\geq\eta$ (Proposition~\ref{prop:regularity}), $\bbeta_b-\bbeta_{b_c}\leq-\gamma$ and $\alpha\geq0$.
Since $\bK^\alpha_{\bs}(a,:)\,\bone=1$, we have $1-K^\alpha_{\bs}(a,b_c)=\sum_{b\neq b_c}K^\alpha_{\bs}(a,b)$, and by the definition of $\varepsilon(\alpha)$ in Equation~\eqref{eq:eps-alpha}, we get
\begin{align}
\|\bK^\alpha_{\bs}(a,:)-\be_{b_c}^\top\|_1&=\big(1-K^\alpha_{\bs}(a,b_c)\big)+\sum_{b\neq b_c}K^\alpha_{\bs}(a,b)=2\sum_{b\neq b_c}K^\alpha_{\bs}(a,b)\notag\\
&\leq\frac{2(V-1)}{\eta}\,e^{-\alpha\gamma}=\varepsilon(\alpha)\, .\label{eq:row-corner}
\end{align}

\emph{The row $\bK^\alpha_{\bs}(a,:)$ is a $2\varepsilon(\alpha)L_z$-Lipschitz function of $\bs$.}
Let $\bz\defeq\bW\bh_a(\bs)$, $\bz'\defeq\bW\bh_a(\bs')$ and $\delta\defeq\|\bz-\bz'\|_\infty$.
For $b\in[V]$, we have
\begin{equation*}
\frac{K^\alpha_{\bs}(a,b)}{K^\alpha_{\bs'}(a,b)}=e^{\bz_b-\bz'_b}\;\frac{\sum_{c=1}^Ve^{\bz'_c+\alpha\bbeta_c}}{\sum_{c=1}^Ve^{\bz_c+\alpha\bbeta_c}}\, .
\end{equation*}
Since $|\bz_c-\bz'_c|\leq\delta$ for every $c$, the factor $e^{\bz_b-\bz'_b}$ lies in $[e^{-\delta},e^{\delta}]$.
The quotient $\sum_ce^{\bz'_c+\alpha\bbeta_c}\big/\sum_ce^{\bz_c+\alpha\bbeta_c}$ also lies in $[e^{-\delta},e^{\delta}]$, since $e^{-\delta}\,e^{\bz_c+\alpha\bbeta_c}\leq e^{\bz'_c+\alpha\bbeta_c}\leq e^{\delta}\,e^{\bz_c+\alpha\bbeta_c}$ for every $c$.
Thus
\begin{equation*}
e^{-2\delta}\,K^\alpha_{\bs'}(a,b)\leq K^\alpha_{\bs}(a,b)\leq e^{2\delta}\,K^\alpha_{\bs'}(a,b)\, .
\end{equation*}
Using this, we get
\begin{align*}
\big|K^\alpha_{\bs}(a,b)-K^\alpha_{\bs'}(a,b)\big|&\leq\big(1-e^{-2\delta}\big)\max\big(K^\alpha_{\bs}(a,b),K^\alpha_{\bs'}(a,b)\big)\\
&\leq2\delta\,\max\big(K^\alpha_{\bs}(a,b),K^\alpha_{\bs'}(a,b)\big)\, .
\end{align*}
For $b\neq b_c$, Equation~\eqref{eq:off-corner} holds at $\bs$ and at $\bs'$, thus $\max\big(K^\alpha_{\bs}(a,b),K^\alpha_{\bs'}(a,b)\big)\leq e^{-\alpha\gamma}/\eta$.
Summing the above display over $b\neq b_c$ then gives
\begin{equation*}
\sum_{b\neq b_c}\big|K^\alpha_{\bs}(a,b)-K^\alpha_{\bs'}(a,b)\big|\leq2\delta\,(V-1)\,\frac{e^{-\alpha\gamma}}{\eta}=\delta\,\varepsilon(\alpha)\, .
\end{equation*}
Since $\bK^\alpha_{\bs}(a,:)\,\bone=\bK^\alpha_{\bs'}(a,:)\,\bone=1$,
\begin{equation*}
\big|K^\alpha_{\bs}(a,b_c)-K^\alpha_{\bs'}(a,b_c)\big|=\Big|\sum_{b\neq b_c}\big(K^\alpha_{\bs'}(a,b)-K^\alpha_{\bs}(a,b)\big)\Big|\leq\delta\,\varepsilon(\alpha)\, .
\end{equation*}
Hence
\begin{align}
\|\bK^\alpha_{\bs}(a,:)-\bK^\alpha_{\bs'}(a,:)\|_1&=\sum_{b\neq b_c}\big|K^\alpha_{\bs}(a,b)-K^\alpha_{\bs'}(a,b)\big|+\big|K^\alpha_{\bs}(a,b_c)-K^\alpha_{\bs'}(a,b_c)\big|\notag\\
&\leq2\,\varepsilon(\alpha)\,\delta\notag\\
&\leq2\,\varepsilon(\alpha)\,L_z\,\|\bs-\bs'\|_1
&&\text{(by the definition of $L_z$)}\, .\label{eq:row-lip-proof}
\end{align}

\emph{The stationary distribution $\bpi_\alpha$ is within $\varepsilon(\alpha)$ of $\be_{b_c}$, and it is a Lipschitz function of $\bs$.}
Equation~\eqref{eq:row-corner} holds for every $a\in[V]$, thus $\bK^\alpha_{\bs}$ satisfies Equation~\eqref{eq:rows-close} with $\bp=\be_{b_c}$ and $\varepsilon=\varepsilon(\alpha)$.
Thus Lemma~\ref{lem:close-rows} gives
\begin{equation*}
\|\bpi_\alpha(\bs)-\be_{b_c}\|_1\leq\varepsilon(\alpha)\, .
\end{equation*}
Assume now that $\varepsilon(\alpha)<1$.
The second result of Lemma~\ref{lem:close-rows}, with $\bK'=\bK^\alpha_{\bs'}$ and $\bpi'=\bpi_\alpha(\bs')$, gives
\begin{align*}
\|\bpi_\alpha(\bs')-\bpi_\alpha(\bs)\|_1&\leq\frac{1}{1-\varepsilon(\alpha)}\,\max_{a\in[V]}\|\bK^\alpha_{\bs'}(a,:)-\bK^\alpha_{\bs}(a,:)\|_1
&&\text{(by Lemma~\ref{lem:close-rows})}\\
&\leq\frac{2\varepsilon(\alpha)L_z}{1-\varepsilon(\alpha)}\,\|\bs-\bs'\|_1
&&\text{(by Equation~\eqref{eq:row-lip-proof})}\, .
\end{align*}
\end{proof}

\begin{remark}
A natural question is why we do not use Lemma~\ref{lem:rows} at $\alpha=0$ in place of Lemma~\ref{lem:pi-lipschitz} for the Lipschitz bound on $\bpi$ of the unsteered model~\eqref{eq:model}.
There are two reasons.
First, Equation~\eqref{eq:pi-lip} holds only when $\varepsilon(\alpha)<1$, whereas $\varepsilon(0)=2(V-1)/\eta>1$ since $\eta\leq1/V$ and $V\geq2$.
Second, at $\alpha=0$, Equation~\eqref{eq:row-lip} gives the Lipschitz constant $2\varepsilon(0)L_z$ for the kernel $\bK_{\bs}$, whereas Equation~\eqref{eq:LK} of Lemma~\ref{lem:pi-lipschitz} holds with the smaller constant $L_K=L_z$ by Equation~\eqref{eq:lip-softmax}.
\end{remark}
Finally, we prove Proposition~\ref{lem:corner-q} from Lemmas~\ref{lem:rows} and~\ref{lem:contraction}.

\begin{proofof}
\textbf{Proof of Proposition~\ref{lem:corner-q}.}
Since $\eta=e^{-2B}/V\leq1/V$ (Proposition~\ref{prop:regularity}) and $V\geq2$, we have
$$2(V-1)\big(1+16\sqrt V\,L_z\big)/\eta\geq2V(V-1)>1 \, ,$$
so the threshold $\alpha_c$ is positive.
Fix $\alpha\geq\alpha_c>0$, so that Lemma~\ref{lem:rows} applies to the strength $\alpha$, and let $\kappa\defeq1/(8\sqrt V)$.

\emph{The map $\bpi_\alpha$ is $\kappa$-Lipschitz on $(\Dl,\|\cdot\|_1)$.}
The function $\varepsilon$ (Equation~\eqref{eq:eps-alpha}) is decreasing, so 
$$\varepsilon(\alpha)\leq\varepsilon(\alpha_c)=1/(1+16\sqrt V\,L_z)<1 \, .$$
The function $x\mapsto2xL_z/(1-x)$ is nondecreasing on $[0,1)$, and $1-\varepsilon(\alpha_c)=16\sqrt V\,L_z\,\varepsilon(\alpha_c)$, hence
\begin{equation*}
\frac{2\varepsilon(\alpha)L_z}{1-\varepsilon(\alpha)}\leq\frac{2\varepsilon(\alpha_c)L_z}{1-\varepsilon(\alpha_c)}=\frac{2L_z}{16\sqrt V\,L_z}=\kappa\, .
\end{equation*}
Lemma~\ref{lem:rows} then gives $\|\bpi_\alpha(\bs)-\bpi_\alpha(\bs')\|_1\leq\kappa\,\|\bs-\bs'\|_1$ for all $\bs,\bs'\in\Dl$.

\emph{Properties of $X(\alpha)$.}
The map $\bpi_\alpha:\Dl\to\Dl$ is $\kappa$-Lipschitz with $\kappa<1$, so we apply Lemma~\ref{lem:contraction} to $\mathbf{G}=\bpi_\alpha$.
It gives a unique fixed point $X(\alpha)\in\Dl$ of $\bpi_\alpha$ for $\alpha \geq \alpha_c$.
By Lemma~\ref{lem:steered-wellposed}, every solution $\bs_\alpha$ of ODE~\eqref{eq:ode-steered} with $\bs_\alpha(0)\in\Dl$ stays in $\Dl$.
Lemma~\ref{lem:contraction} and $\kappa\leq\frac12$ then give, for all $t\geq0$,
\begin{equation*}
\|\bs_\alpha(t)-X(\alpha)\|_1\leq e^{-(1-\kappa)t}\,\|\bs_\alpha(0)-X(\alpha)\|_1\leq e^{-t/2}\,\|\bs_\alpha(0)-X(\alpha)\|_1\, .
\end{equation*}
By Lemma~\ref{lem:steered-wellposed}, the coordinates of $X(\alpha)=\bpi_\alpha(X(\alpha))$ are positive, and $\bpi_\alpha$ is differentiable on an open set containing $\Dl$.
Thus Lemma~\ref{lem:contraction} applies with $\widetilde{\mathbf{G}}=\bpi_\alpha$, and every eigenvalue $\mu$ of the restriction of $\mathrm{D}\bpi_\alpha(X(\alpha))$ to $\T$ satisfies $|\mu|\leq\kappa$.
Since the Jacobian of $\bpi_\alpha-\mathrm{id}$ at $X(\alpha)$ restricted to $\T$ is $\bJ_\alpha(X(\alpha))=\mathrm{D}\bpi_\alpha(X(\alpha))|_{\T}-\bI_{\T}$, its eigenvalues are $\lambda=\mu-1$, and they satisfy $\operatorname{Re}(\lambda)\leq\kappa-1\leq-\frac12$.
Hence $X(\alpha)$ is a hyperbolic attractor (Definition~\ref{def:equilibria}).
Finally, since $X(\alpha)=\bpi_\alpha(X(\alpha))$, Lemma~\ref{lem:rows} gives
\begin{equation*}
\|X(\alpha)-\be_{b_c}\|_2\leq\|X(\alpha)-\be_{b_c}\|_1=\|\bpi_\alpha(X(\alpha))-\be_{b_c}\|_1\leq\varepsilon(\alpha)\, .
\end{equation*}
\end{proofof}

\subsection{Proof of Proposition~\ref{prop:corner-ln}}\label{app:corner-ln}

Proposition~\ref{prop:corner-ln-q} below is our Proposition~\ref{prop:corner-ln} with explicit constants.
The proof of Proposition~\ref{prop:corner-ln-q} is very similar to the proof of Proposition~\ref{lem:corner-q}.
We again need to show that the map $\bpi_\alpha$ is a contraction of the simplex $\Dl$.
Thus the objective of this subsection is to get a Lipschitz bound on $\bpi_\alpha$ for model~\eqref{eq:model} with normalization.
The layer normalization $\mathrm{LN}_\epsilon$ and the kernel $\bK^\alpha_{\bs}$ of the model~\eqref{eq:model} with normalization are defined before Lemma~\ref{lem:ln-wellposed}.

\textbf{Notation.}
Let
\begin{equation*}
\bv_\infty\defeq\sqrt d\;\mathbf{g}\odot\frac{\bar{\bv}}{\|\bar{\bv}\|_2}+\mathbf{b}\,,\qquad\bp\defeq\softmax(\bW\bv_\infty)\, .
\end{equation*}
Let $G\defeq\sqrt d\,\|\mathbf{g}\|_\infty\max_b\|\bW^\top\be_b\|_2$, so that $\sqrt d\,\|\bW(\mathbf{g}\odot\bx)\|_\infty\leq G\,\|\bx\|_2$ for $\bx\in\R^d$, by the Cauchy--Schwarz inequality.
With the constant $R_V$ of Proposition~\ref{prop:regularity} and the constant $\Omega$ of Equation~\eqref{eq:Omega}, the constants of Proposition~\ref{prop:corner-ln} are
\begin{equation}\label{eq:alpha-ln}
\nu\defeq\frac{G}{\|\bar{\bv}\|_2}\Big(2R_V+\frac{\epsilon d}{4R_V}\Big)\,,\qquad
\alpha_{\mathrm{LN}}\defeq\frac{1}{\|\bar{\bv}\|_2}\max\Big(2R_V,\ G\Big(4R_V+\frac{\epsilon d}{2R_V}\Big),\ 64\sqrt V\,G\,R_V\,e^{\Omega}\Big)\,.
\end{equation}
Here we assume that $R_V>0$, that is, the attention output is not identically zero.
\begin{proposition}[Steering vector attractor, explicit constants]\label{prop:corner-ln-q}
Assume that $\bar{\bv}\neq\mathbf{0}$ and $R_V>0$.  
For every $\alpha\geq\alpha_{\mathrm{LN}}$, ODE~\eqref{eq:ode-steered} has a unique equilibrium $X(\alpha)$, which is a hyperbolic attractor.
More precisely, the map $\bs\mapsto\bpi_\alpha(\bs)$ is a contraction of $(\Dl,\|\cdot\|_1)$ with constant $1/(8\sqrt V)$, and $\bJ_\alpha(X(\alpha))$ has all its eigenvalues $\lambda$ satisfying $\operatorname{Re}(\lambda)\leq-\frac12$.
Additionally, every solution $\bs_\alpha$ of the steered ODE~\eqref{eq:ode-steered} satisfies $\|\bs_\alpha(t)-X(\alpha)\|_1\leq e^{-t/2}\|\bs_\alpha(0)-X(\alpha)\|_1$ for $t\geq0$, and $\|X(\alpha)-\bp\|_2\leq\nu/\alpha$.
\end{proposition}

The limit of $\mathrm{LN}_\epsilon(\bh+\alpha\bv)$ is $\bv_\infty$ as $\alpha\to+\infty$ according to Proposition~4.1 of \citet{taimeskhanov26}.
Our proof needs in addition a rate of convergence which is uniform in $\bs$. Lemma~\ref{lem:ln-rows} below shows it for the rows of the kernel $\bK^\alpha_{\bs}$, together with a Lipschitz bound in~$\bs$.

\begin{lemma}[Lipschitz bounds on the steered kernel $\bK^\alpha_{\bs}$ with normalization]\label{lem:ln-rows}
Assume that $\bar{\bv}\neq\mathbf{0}$ and $R_V>0$, and let $\alpha\geq2R_V/\|\bar{\bv}\|_2$.
Then, for all $\bs,\bs'\in\Dl$ and $a\in[V]$,
\begin{equation}\label{eq:ln-rows}
\|\bK^\alpha_{\bs}(a,:)-\bp^\top\|_1\leq\frac\nu\alpha\,,\qquad
\|\bK^\alpha_{\bs}(a,:)-\bK^\alpha_{\bs'}(a,:)\|_1\leq\frac{4GR_Ve^{\Omega}}{\alpha\|\bar{\bv}\|_2}\,\|\bs-\bs'\|_1\,.
\end{equation}
\end{lemma}

\begin{proof}
Fix $\bs,\bs'\in\Dl$ and $a\in[V]$, and let $r\defeq\alpha\|\bar{\bv}\|_2/2$.

\emph{The map $\phi_\epsilon$ is $1/r$-Lipschitz on the set $\{\bx\in\R^d:\ \|\bx\|_2\geq r\}$.}
Let $\bx,\bx'\in\R^d$ with $\|\bx\|_2\geq r$ and $\|\bx'\|_2\geq r$. 
Let $\psi(x)\defeq x/\sqrt{x^2+\epsilon d}$ for $x>0$, so that $\phi_\epsilon(\bx)=\psi(\|\bx\|_2)\,\bx/\|\bx\|_2$.
Since $\psi\leq1$ and $0\leq\psi'(x)=\epsilon d/(x^2+\epsilon d)^{3/2}\leq1/x\leq1/r$ for $x\geq r$, we have
\begin{equation*}
\psi(\|\bx\|_2)\,\psi(\|\bx'\|_2)\leq1\leq\frac{\|\bx\|_2\,\|\bx'\|_2}{r^2}\qquad\text{and}\qquad\big|\psi(\|\bx\|_2)-\psi(\|\bx'\|_2)\big|\leq\frac{\big|\|\bx\|_2-\|\bx'\|_2\big|}{r}\, ,
\end{equation*}
where the mean value inequality gives the second bound.
Using these two bounds gives
\begin{align}
\|\phi_\epsilon(\bx)-\phi_\epsilon(\bx')\|_2^2&=\big(\psi(\|\bx\|_2)-\psi(\|\bx'\|_2)\big)^2+\psi(\|\bx\|_2)\,\psi(\|\bx'\|_2)\,\Big\|\frac{\bx}{\|\bx\|_2}-\frac{\bx'}{\|\bx'\|_2}\Big\|_2^2\notag\\
&\leq\frac{\big(\|\bx\|_2-\|\bx'\|_2\big)^2}{r^2}+\frac{\|\bx\|_2\,\|\bx'\|_2}{r^2}\,\Big\|\frac{\bx}{\|\bx\|_2}-\frac{\bx'}{\|\bx'\|_2}\Big\|_2^2\notag\\
&=\frac{\|\bx-\bx'\|_2^2}{r^2}\, .\label{eq:phi-region}
\end{align}
We now check that the three vectors $\alpha\bar{\bv}$, $\mathbf{P}(\bh_a(\bs)+\alpha\bv)$ and $\mathbf{P}(\bh_a(\bs')+\alpha\bv)$ all have a norm at least $r$.
Since $\mathbf{P}\bv=\bar{\bv}$, they are of the form $\alpha\bar{\bv}+\mathbf{P}\bh$ with $\bh\in\{\mathbf{0},\bh_a(\bs),\bh_a(\bs')\}$.
Then $\|\mathbf{P}\bh\|_2\leq\|\bh\|_2\leq R_V$, since $\mathbf{P}$ is an orthogonal projection, and $\bh_a(\bs)$ and $\bh_a(\bs')$ are convex combinations of the vectors $\bW_V\bw_c$ by Equation~\eqref{eq:attention-weights}, whose norms are at most $R_V$.
So the reverse triangle inequality and $\alpha\geq2R_V/\|\bar{\bv}\|_2$ give
\begin{equation}\label{eq:far-origin}
\|\alpha\bar{\bv}+\mathbf{P}\bh\|_2\geq\alpha\|\bar{\bv}\|_2-R_V\geq\frac{\alpha\|\bar{\bv}\|_2}2=r\, .
\end{equation}
Equation~\eqref{eq:phi-region} thus applies to these three vectors, and, with $\|\mathbf{P}(\bh_a(\bs)-\bh_a(\bs'))\|_2\leq\|\bh_a(\bs)-\bh_a(\bs')\|_2$, it gives
\begin{equation}\label{eq:phi-lip}
\begin{aligned}
\big\|\phi_\epsilon\big(\mathbf{P}(\bh_a(\bs)+\alpha\bv)\big)-\phi_\epsilon(\alpha\bar{\bv})\big\|_2&\leq\frac{\|\mathbf{P}\bh_a(\bs)\|_2}{r}\leq\frac{2R_V}{\alpha\|\bar{\bv}\|_2}\, ,\\
\big\|\phi_\epsilon\big(\mathbf{P}(\bh_a(\bs)+\alpha\bv)\big)-\phi_\epsilon\big(\mathbf{P}(\bh_a(\bs')+\alpha\bv)\big)\big\|_2&\leq\frac{2\,\|\bh_a(\bs)-\bh_a(\bs')\|_2}{\alpha\|\bar{\bv}\|_2}\, .
\end{aligned}
\end{equation}

\emph{$\phi_\epsilon\big(\mathbf{P}(\bh_a(\bs)+\alpha\bv)\big)$ is close to $\bar{\bv}/\|\bar{\bv}\|_2$, and it is a Lipschitz function of $\bs$.}
By Equation~\eqref{eq:ln},
\begin{equation*}
\phi_\epsilon(\alpha\bar{\bv})=(1+x)^{-1/2}\,\frac{\bar{\bv}}{\|\bar{\bv}\|_2}\qquad\text{with}\qquad x\defeq\frac{\epsilon d}{\alpha^2\|\bar{\bv}\|_2^2}\, .
\end{equation*}
The triangle inequality, Equation~\eqref{eq:phi-lip} and $1-(1+x)^{-1/2}\leq x/2$ then give
\begin{equation}\label{eq:ln-value}
\Big\|\phi_\epsilon\big(\mathbf{P}(\bh_a(\bs)+\alpha\bv)\big)-\frac{\bar{\bv}}{\|\bar{\bv}\|_2}\Big\|_2\leq\frac{2R_V}{\alpha\|\bar{\bv}\|_2}+\frac{\epsilon d}{2\alpha^2\|\bar{\bv}\|_2^2}\, .
\end{equation}
Now, by Equation~\eqref{eq:attention-weights}, $\bh_a(\bs)-\bh_a(\bs')=\sum_c\big(\omega_{a,c}(\bs)-\omega_{a,c}(\bs')\big)\bW_V\bw_c$ with $\|\bW_V\bw_c\|_2\leq R_V$.
So Equation~\eqref{eq:lip-weights} gives
\begin{equation*}
\|\bh_a(\bs)-\bh_a(\bs')\|_2\leq R_V\,\|\boldsymbol{\omega}_a(\bs)-\boldsymbol{\omega}_a(\bs')\|_1\leq2R_Ve^{\Omega}\,\|\bs-\bs'\|_1\, .
\end{equation*}
Finally, the bound above and Equation~\eqref{eq:phi-lip} give
\begin{equation}\label{eq:ln-lip}
\big\|\phi_\epsilon\big(\mathbf{P}(\bh_a(\bs)+\alpha\bv)\big)-\phi_\epsilon\big(\mathbf{P}(\bh_a(\bs')+\alpha\bv)\big)\big\|_2\leq\frac{4R_Ve^{\Omega}}{\alpha\|\bar{\bv}\|_2}\,\|\bs-\bs'\|_1\, .
\end{equation}

\emph{The row $\bK^\alpha_{\bs}(a,:)$ is within $\nu/\alpha$ of $\bp^\top$, and it is a Lipschitz function of $\bs$.}
By Equation~\eqref{eq:ln} and the definition of $\bv_\infty$,
\begin{equation*}
\bW\,\mathrm{LN}_\epsilon(\bh_a(\bs)+\alpha\bv)-\bW\bv_\infty=\sqrt d\,\bW\Big(\mathbf{g}\odot\Big(\phi_\epsilon\big(\mathbf{P}(\bh_a(\bs)+\alpha\bv)\big)-\frac{\bar{\bv}}{\|\bar{\bv}\|_2}\Big)\Big)\, .
\end{equation*}
Since softmax is $1$-Lipschitz from $(\R^V,\|\cdot\|_\infty)$ to $(\R^V,\|\cdot\|_1)$ by Equation~\eqref{eq:lip-softmax}, we get
\begin{align*}
\|\bK^\alpha_{\bs}(a,:)-\bp^\top\|_1
&\leq\big\|\bW\,\mathrm{LN}_\epsilon(\bh_a(\bs)+\alpha\bv)-\bW\bv_\infty\big\|_\infty\\
&\leq G\,\Big\|\phi_\epsilon\big(\mathbf{P}(\bh_a(\bs)+\alpha\bv)\big)-\frac{\bar{\bv}}{\|\bar{\bv}\|_2}\Big\|_2
&&\text{(by the display above and the definition of $G$)}\\
&\leq G\,\Big(\frac{2R_V}{\alpha\|\bar{\bv}\|_2}+\frac{\epsilon d}{2\alpha^2\|\bar{\bv}\|_2^2}\Big)
&&\text{(by Equation~\eqref{eq:ln-value})}\\
&\leq\frac\nu\alpha
&&\text{(since $\alpha\geq2R_V/\|\bar{\bv}\|_2$ by assumption)}\, .
\end{align*}
In the same way, we get
\begin{align*}
&\|\bK^\alpha_{\bs}(a,:)-\bK^\alpha_{\bs'}(a,:)\|_1\\
&\quad\leq\big\|\bW\,\mathrm{LN}_\epsilon(\bh_a(\bs)+\alpha\bv)-\bW\,\mathrm{LN}_\epsilon(\bh_a(\bs')+\alpha\bv)\big\|_\infty\\
&\quad\leq G\,\big\|\phi_\epsilon\big(\mathbf{P}(\bh_a(\bs)+\alpha\bv)\big)-\phi_\epsilon\big(\mathbf{P}(\bh_a(\bs')+\alpha\bv)\big)\big\|_2
&&\text{(by Equation~\eqref{eq:ln} and the definition of $G$)}\\
&\quad\leq\frac{4GR_Ve^{\Omega}}{\alpha\|\bar{\bv}\|_2}\,\|\bs-\bs'\|_1
&&\text{(by Equation~\eqref{eq:ln-lip})}\, .
\end{align*}
\end{proof}

\begin{proofof}
\textbf{Proof of Proposition~\ref{prop:corner-ln-q}.}
Fix $\alpha\geq\alpha_{\mathrm{LN}}$, so that Lemmas~\ref{lem:ln-rows} and~\ref{lem:ln-wellposed} apply at the strength $\alpha$, and let $\kappa\defeq1/(8\sqrt V)$.

\emph{The map $\bpi_\alpha$ is $\kappa$-Lipschitz on $(\Dl,\|\cdot\|_1)$.}
Since $\alpha\geq2\nu$, Lemma~\ref{lem:ln-rows} gives $\|\bK^\alpha_{\bs}(a,:)-\bp^\top\|_1\leq\nu/\alpha\leq\frac12$ for all $\bs\in\Dl$ and $a\in[V]$.
Lemma~\ref{lem:close-rows}, with $\varepsilon=\nu/\alpha$ and $1/(1-\varepsilon)\leq2$, and the Lipschitz bound of Lemma~\ref{lem:ln-rows} then give, for all $\bs,\bs'\in\Dl$,
\begin{equation*}
\|\bpi_\alpha(\bs)-\bpi_\alpha(\bs')\|_1\leq2\cdot\frac{4GR_Ve^{\Omega}}{\alpha\|\bar{\bv}\|_2}\,\|\bs-\bs'\|_1\leq\kappa\,\|\bs-\bs'\|_1\, ,
\end{equation*}
where the last inequality holds since $\alpha\geq64\sqrt V\,GR_Ve^{\Omega}/\|\bar{\bv}\|_2$ by assumption.

\emph{Properties of $X(\alpha)$.}
The proof follows as in the proof of Proposition~\ref{lem:corner-q}, with Lemma~\ref{lem:ln-wellposed} in place of Lemma~\ref{lem:steered-wellposed}.
Lemma~\ref{lem:contraction} applied to $\mathbf{G}=\bpi_\alpha$ gives the unique equilibrium $X(\alpha)$, the bound $\|\bs_\alpha(t)-X(\alpha)\|_1\leq e^{-t/2}\|\bs_\alpha(0)-X(\alpha)\|_1$ for $t\geq0$, and $\operatorname{Re}(\lambda)\leq\kappa-1\leq-\frac12$ for every eigenvalue $\lambda$ of $\bJ_\alpha(X(\alpha))$.
Hence $X(\alpha)$ is a hyperbolic attractor (Definition~\ref{def:equilibria}).
Finally, since $X(\alpha)=\bpi_\alpha(X(\alpha))$, Lemmas~\ref{lem:ln-rows} and~\ref{lem:close-rows} give
\begin{equation*}
\|X(\alpha)-\bp\|_2\leq\|X(\alpha)-\bp\|_1=\|\bpi_\alpha(X(\alpha))-\bp\|_1\leq\frac\nu\alpha\, .
\end{equation*}
\end{proofof}

\subsection{Proof of Theorem~\ref{thm:steering}}\label{app:works}

Theorem~\ref{prop:works} below is our Theorem~\ref{thm:steering} with an explicit threshold $\alpha_{\theta,n}$.
We show that the solution $\bs_\alpha$ of the steered ODE stays within $\varepsilon(\alpha)$ of the solution of the ODE $\dot\bs=\be_{b_c}-\bs$, which converges to the corner $\be_{b_c}$, and that the concept mass $m_{\mathcal{C}}(\bs_\alpha(t))$ is a real analytic function of the strength $\alpha$.
From this subsection on, $\bK^\alpha_{\bs}$ is again the steered kernel of model~\eqref{eq:model} without normalization, given in Equation~\eqref{eq:steered-kernel}, that is,
\begin{equation*}
\bK^\alpha_{\bs}(a,:)=\softmax\big(\bW\bh_a(\bs)+\alpha\bbeta\big)\, .
\end{equation*}
The limit token $b_c$ belongs to the steered concept $\mathcal{C}$, as assumed in Theorem~\ref{thm:steering}.

\begin{theorem}[Effective ODE strengths, explicit threshold]\label{prop:works}
Let $\theta\in(0,1)$, $n>N/(1-\theta)$, and assume that $b_c\in\mathcal{C}$.
\begin{itemize}[nosep,leftmargin=1.5em]
\item \textbf{(effective strength)} For any $\alpha\geq0$ and $t\geq0$,
\begin{equation}\label{eq:collapse}
\big\|\bs_\alpha(t)-\be_{b_c}-e^{-t}(\bS_N-\be_{b_c})\big\|_1\leq\varepsilon(\alpha)\, ,
\end{equation}
where $\varepsilon(\alpha)$ is defined in Equation~\eqref{eq:eps-alpha}.  Consequently, steering is effective at sampling length $n$ at every strength $\alpha>\alpha_{\theta,n}$, where
\begin{equation}\label{eq:alpha-theta-T}
\alpha_{\theta,n}\defeq\frac1\gamma\log\frac{V-1}{\eta\,(1-\theta-N/n)}\,.
\end{equation}
\item \textbf{(finite union)} The set $A^n_\theta(\bS_N)$ is a finite union of intervals, and $(\alpha_{\theta,n},+\infty)\subset A^n_\theta(\bS_N)$.
\end{itemize}
\end{theorem}

Note that the threshold $\alpha_{\theta,n}$ depends on the prompt only through its length $N$, and it decreases to $\frac1\gamma\log\frac{V-1}{\eta\,(1-\theta)}$ as $n\to+\infty$.

\emph{Sketch of the proof.}
By Lemma~\ref{lem:rows}, $\bpi_\alpha(\bs)$ is within $\varepsilon(\alpha)$ of the corner $\be_{b_c}$ for every $\bs\in\Dl$.
So the solution $\bs_\alpha$ of the steered ODE is within $\varepsilon(\alpha)$ of the solution $\be_{b_c}+e^{-t}(\bS_N-\be_{b_c})$ to the ODE $\dot\bs=\be_{b_c}-\bs$.
The finite partition of $A^n_\theta(\bS_N)$ follows from Lemma~\ref{lem:analytic} below.
The concept mass $m_{\mathcal{C}}(\bs_\alpha(t))$ is a real analytic function of the strength $\alpha$, and the zeros of a real analytic function which is not identically zero are isolated.
The analyticity of the steered ODE solution is proven below:
\begin{lemma}[Analyticity in the steering strength of the kernel and ODE solution]\label{lem:analytic}\leavevmode
  Consider the steered kernel $\bK^\alpha_{\bs}$ of Equation~\eqref{eq:steered-kernel}.
\begin{itemize}[nosep,leftmargin=1.5em]
\item \textbf{(kernel)} The maps $(\bs,\alpha)\mapsto\bK^\alpha_{\bs}$ and $(\bs,\alpha)\mapsto\bpi_\alpha(\bs)$ are real analytic on $U\times\R$, with $U\supset\Dl$ the open set of Proposition~\ref{prop:regularity}, where, for $\bs\in U$, $\bpi_\alpha(\bs)$ is the unique stationary distribution of $\bK^\alpha_{\bs}$.
\item \textbf{(flow)} For every $\bx\in\Dl$ and $t\geq0$, the map $\alpha\mapsto\varphi^\alpha_t(\bx)$ is real analytic on $\R$, where $\varphi^\alpha_t(\bx)$ is the value at time $t$ of the solution of ODE~\eqref{eq:ode-steered} started at $\bx$.
\end{itemize}
\end{lemma}

\begin{proof}
\emph{The kernel and the stationary distribution analyticity.}
The proof of the second item of Proposition~\ref{prop:regularity} applies to the steered kernel $\bK^\alpha_{\bs}$, with the variable $(\bs,\alpha)\in U\times\R$ in place of $\bs\in U$.
The analyticity of $\bK^\alpha_{\bs}$ uses that $\bK^\alpha_{\bs}(a,:)=\softmax(\bW\bh_a(\bs)+\alpha\bbeta)$ is a composition of real analytic maps of $(\bs,\alpha)$.
The analyticity of $\bpi_\alpha(\bs)$ uses that $\bK^\alpha_{\bs}(a,:)$ is a softmax, hence a probability vector with positive entries, for every $(\bs,\alpha)\in U\times\R$.

\emph{The flow analyticity.}
Let $\bx\in\Dl$.
We use Theorem~\ref{lit:dieudonne1075} (\citealp{dieudonne69}, 10.7.5) to prove the analyticity of the ODE solution.
Since $\varphi^\alpha_t(\bx)$ is defined for $t\geq0$ only, we apply it to the function $y_\alpha(t)\defeq\varphi^\alpha_{t^2}(\bx)$, which is defined for all $t\in\R$ and solves
\begin{equation*}
y'(t)=2t\,\bF_\alpha\big(y(t)\big)\, ,\qquad y(0)=\bx\, .
\end{equation*}
As proved above, the map $(t,\bs,\alpha)\mapsto2t\,\bF_\alpha(\bs)$ is real analytic on $\R\times U\times\R$.
So Theorem~\ref{lit:dieudonne1075} gives that $(t,\alpha)\mapsto y_\alpha(t)$ is real analytic on $\R\times\R$.
In particular, for every $t\geq0$, the map $\alpha\mapsto y_\alpha(\sqrt t)=\varphi^\alpha_t(\bx)$ is real analytic on $\R$.
\end{proof}

We now prove Theorem~\ref{prop:works} from Lemmas~\ref{lem:rows} and~\ref{lem:analytic}.

\begin{proofof}
\textbf{Proof of Theorem~\ref{prop:works}.}
\emph{The solution $\bs_\alpha$ is within $\varepsilon(\alpha)$ of $\be_{b_c}+e^{-t}(\bS_N-\be_{b_c})$.}
Let $\alpha\geq0$.
By ODE~\eqref{eq:ode-steered}, $\frac{\mathrm{d}}{\mathrm{d}t}\big(e^t(\bs_\alpha(t)-\be_{b_c})\big)=e^t\big(\bpi_\alpha(\bs_\alpha(t))-\be_{b_c}\big)$.
Integrating over $[0,t]$, with $\bs_\alpha(0)=\bS_N$, and multiplying by $e^{-t}$ gives
\begin{equation*}
\bs_\alpha(t)-\be_{b_c}-e^{-t}(\bS_N-\be_{b_c})=\int_0^te^{-(t-u)}\big(\bpi_\alpha(\bs_\alpha(u))-\be_{b_c}\big)\,\mathrm{d}u\, .
\end{equation*}
Since $\bs_\alpha(u)\in\Dl$, Lemma~\ref{lem:rows} gives $\|\bpi_\alpha(\bs_\alpha(u))-\be_{b_c}\|_1\leq\varepsilon(\alpha)$.
Taking the $\ell^1$ norm in the above display, we get
\begin{align*}
\big\|\bs_\alpha(t)-\be_{b_c}-e^{-t}(\bS_N-\be_{b_c})\big\|_1&\leq\int_0^te^{-(t-u)}\,\big\|\bpi_\alpha(\bs_\alpha(u))-\be_{b_c}\big\|_1\,\mathrm{d}u\\
&\leq\varepsilon(\alpha)\int_0^te^{-(t-u)}\,\mathrm{d}u\leq\varepsilon(\alpha)\, .
\end{align*}

\emph{Steering is effective at the length $n$ at every strength $\alpha>\alpha_{\theta,n}$.}
Let $\bs\in\Dl$.
Since $b_c\in\mathcal{C}$, $\bs_c\geq0$ for all $c\in[V]$ and $\bone^\top\bs=1$,
\begin{equation}\label{eq:mass-corner}
1-m_{\mathcal{C}}(\bs)=\sum_{c\notin\mathcal{C}}\bs_c\leq\sum_{c\neq b_c}\bs_c=\tfrac12\|\bs-\be_{b_c}\|_1\,.
\end{equation}
Let now $n>N/(1-\theta)$ and $\alpha>\alpha_{\theta,n}$.
The threshold $\alpha_{\theta,n}$ is positive, since $\eta=e^{-2B}/V\leq1/V$, $V\geq2$ and $0<1-\theta-N/n<1$.
Then
\begin{align}
m_{\mathcal{C}}\big(\bs_\alpha(\log(n/N))\big)&\geq1-\tfrac12\|\bs_\alpha(\log(n/N))-\be_{b_c}\|_1
&&\text{(by Equation~\eqref{eq:mass-corner})}\notag\\
&\geq1-\tfrac12\varepsilon(\alpha)-\frac{N}{2n}\,\|\bS_N-\be_{b_c}\|_1
&&\text{(using Equation~\eqref{eq:collapse} at $t=\log(n/N)$)}\notag\\
&\geq1-\tfrac12\varepsilon(\alpha)-\frac Nn
&&\text{(since $\|\bS_N-\be_{b_c}\|_1\leq2$)}\notag\\
&>\theta\, ,\label{eq:mass-above}
\end{align}
where the last inequality holds since $\frac12\varepsilon(\alpha)=(V-1)e^{-\alpha\gamma}/\eta<1-\theta-N/n$ for $\alpha>\alpha_{\theta,n}$.
Thus $\alpha\in A^n_\theta(\bS_N)$.

\emph{The set $A^n_\theta(\bS_N)$ is a finite union of intervals.}
Let $n>N/(1-\theta)$ and $g(\alpha)\defeq m_{\mathcal{C}}\big(\bs_\alpha(\log(n/N))\big)-\theta$.
By definition,
\begin{equation*}
A^n_\theta(\bS_N)=\{\alpha\geq0:\ g(\alpha)>0\}\, .
\end{equation*}
The function $g$ is real analytic on $\R$, using Lemma~\ref{lem:analytic} with $\bs_\alpha(t)=\varphi^\alpha_t(\bS_N)$, and since $m_{\mathcal{C}}$ is linear.
By Equation~\eqref{eq:mass-above}, $g(\alpha)>0$ for all $\alpha>\alpha_{\theta,n}$.
So $g$ is not identically zero, and its zeros are isolated since $g$ is real analytic.
Hence $g$ has a finite number $K\geq0$ of zeros in $[0,+\infty)$, denoted by $z_1<\cdots<z_K$, and they all lie in $[0,\alpha_{\theta,n}]$.
As $g$ is continuous, its sign is constant on each $(z_k,z_{k+1})$, with $z_0\defeq0$ and $z_{K+1}\defeq+\infty$.
Therefore $A^n_\theta(\bS_N)$ is the union of the intervals $(z_k,z_{k+1})$ on which $g$ is positive, to which the point $z_0=0$ is added if $g(0)>0$.
This union contains at least $(\alpha_{\theta,n},+\infty)$ by Equation~\eqref{eq:mass-above}, so it is not empty.
\end{proofof}

\textbf{From the ODE to the sampled text.}
Definition~\ref{def:works} bears on the solution of ODE~\eqref{eq:ode-steered}, and Theorem~\ref{thm:ode} transfers it to the occupation $\bS_n$.
Theorem~\ref{thm:ode} is stated for the model~\eqref{eq:model}, so we check that its proof holds for the steered model, that is, with $\bK^\alpha_{\bs}$, $\bpi_\alpha$ and ODE~\eqref{eq:ode-steered} in place of $\bK_{\bs}$, $\bpi$ and ODE~\eqref{eq:ode}.
The hypotheses of Theorem~\ref{thm:general} are Assumption~\ref{ass:kernel} and the sampling rule of Equation~\eqref{eq:general-rec}.
The steered kernel $\bK^\alpha_{\bs}$ satisfies Assumption~\ref{ass:kernel} by Lemma~\ref{lem:steered-wellposed}, and we sample $x_{n+1}$ from the row $\bK^\alpha_{\bS_n}(x_n,:)$, so that Equation~\eqref{eq:general-rec} holds with the kernel $\bK^\alpha_{\bs}$ and the step $\gamma_n=1/n$.
The proof of Lemma~\ref{lem:clock} compares $t_n$ with $\log(n/N)$, which does not involve the model, and then uses only that the solution of the ODE stays in $\Dl$ and that $\|\bF(\bs)\|_1\leq2$ for $\bs\in\Dl$.
The solution $\bs_\alpha$ of ODE~\eqref{eq:ode-steered} stays in $\Dl$ by Lemma~\ref{lem:steered-wellposed}.
Since $\bpi_\alpha(\bs)$ and $\bs$ are both in $\Dl$, the vector field $\bF_\alpha$ satisfies the same bound $\|\bF_\alpha(\bs)\|_1 \leq 2$.
The proof of Theorem~\ref{thm:ode} itself depends on the model~\eqref{eq:model} only through Assumption~\ref{ass:kernel} and the recursion of Equation~\eqref{eq:chain}, which both hold for the steered model.
Hence Theorem~\ref{thm:ode} holds for the steered model, and its constants $c_\kappa$ and $C_\kappa$ then depend only on $\kappa$, $V$, the mixing constant of Equation~\eqref{eq:tau} and the Lipschitz constants $L_K$ and $L_F$ of the steered kernel.
Let $n>N$ and $\tau\defeq\log(n/N)$.
Since $|m_{\mathcal{C}}(\bS_n)-m_{\mathcal{C}}(\bs_\alpha(\tau))|\leq\|\bS_n-\bs_\alpha(\tau)\|_1\leq\sqrt V\,\|\bS_n-\bs_\alpha(\tau)\|_2$, applying Theorem~\ref{thm:ode} to the steered model (with $\kappa=n/N$ and $\varepsilon/\sqrt V$) gives 
$$\P\big(|m_{\mathcal{C}}(\bS_n)-m_{\mathcal{C}}(\bs_\alpha(\tau))|\geq\varepsilon\big)\leq2\exp\big(-c_\kappa\,\varepsilon^2N/V\big)$$ 
with $N\geq C_\kappa\sqrt V/\varepsilon$, where $c_\kappa$ and $C_\kappa$ are the constants of Theorem~\ref{thm:ode} for the steered kernel at the strength $\alpha$.

\subsection{Proof of Proposition~\ref{prop:bifurcations}}\label{app:bifurcations}

Proposition~\ref{prop:bifurcations-full} below is our Proposition~\ref{prop:bifurcations} with the precise definition of a bifurcation of equilibria.
Informally, we define a \emph{bifurcation of equilibria} as a change in the number of equilibria of the steered ODE~\eqref{eq:ode-steered} when the steering strength $\alpha$ varies.
We then prove that bifurcations happen at finitely many strengths, with a bound which depends only on $V$ and $d$, and only at steering strengths where some equilibrium is not hyperbolic.
As in Appendix~\ref{app:works}, $\bK^\alpha_{\bs}$ is the steered kernel of model~\eqref{eq:model} without normalization, given in Equation~\eqref{eq:steered-kernel}.

\textbf{Notation.}
Recall that $\bF_\alpha=\bpi_\alpha-\mathrm{id}$ is the vector field of ODE~\eqref{eq:ode-steered} and that $\bJ_\alpha(\bs)\in\R^{(V-1)\times(V-1)}$ is its Jacobian at $\bs$.
Let $\bs^\star$ be an equilibrium of ODE~\eqref{eq:ode-steered} at a strength $\alpha^\star$.
To keep the results and proofs short, we use the wording \emph{near} with the following meaning.
Given $\delta>0$ and a neighbourhood $W$ of $\bs^\star$ in $\Dl$,
\begin{itemize}[nosep,leftmargin=1.5em]
\item a strength $\alpha$ is near $\alpha^\star$ if $|\alpha-\alpha^\star|<\delta$,
\item an equilibrium $\bs$ at the strength $\alpha$ is near $\bs^\star$ if $\bs\in W$.
\end{itemize}

\begin{definition}[Nondegenerate equilibrium, counts $u(\bs)$ and $z(\bs)$]\label{def:u-z}
Let $\bs$ be an equilibrium of ODE~\eqref{eq:ode-steered} at a strength $\alpha$.
\begin{itemize}[nosep,leftmargin=1.5em]
\item the equilibrium $\bs$ is \emph{nondegenerate} if $0$ is not an eigenvalue of $\bJ_\alpha(\bs)$.
\item the number of eigenvalues of $\bJ_\alpha(\bs)$ with positive real part, counted with multiplicity, is denoted by $u(\bs)$.
\item the number of eigenvalues of $\bJ_\alpha(\bs)$ with zero real part, counted with multiplicity, is denoted by $z(\bs)$.
\end{itemize}
\end{definition}
Definition~\ref{def:bifurcation-equilibria} is the precise meaning of a change of the number or of the types of the equilibria at $\alpha^\star$ in Section~\ref{sec:steering}.
Our definition of bifurcation follows \citet[Chapter~I]{golubitsky85}, and also tracks the types of the equilibria (attractor, saddle, etc.).
\begin{definition}[Bifurcation of equilibria]\label{def:bifurcation-equilibria}
For $u,z\in\mathbb{N}$ with $u+z\leq V-1$, let $n_{u,z}(\alpha)\in\mathbb{N}\cup\{+\infty\}$ be the number of equilibria $\bs$ of ODE~\eqref{eq:ode-steered} at the strength $\alpha$ such that $u(\bs)=u$ and $z(\bs)=z$.
A \emph{bifurcation of equilibria} happens at a strength $\alpha^\star$ if, for some $(u,z)$, the function $n_{u,z}$ is constant on no open interval which contains $\alpha^\star$.
\end{definition}

Let $\mathcal{B}$ be the set of the strengths at which at least one equilibrium has an eigenvalue with zero real part, that is,
\begin{equation*}
\mathcal{B}\defeq\big\{\alpha\in\R:\ \exists\,\bs\in\Dl\ \text{such that}\ \bF_\alpha(\bs)=\mathbf{0}\ \text{and}\ z(\bs)\geq1\big\}\, .
\end{equation*}
Note that $\R\setminus\mathcal{B}$ is the set of the strengths at which every equilibrium is hyperbolic, and thus nondegenerate.
\begin{proposition}[Finitely many bifurcations, complete statement]\label{prop:bifurcations-full}
There is a $\nu>0$, which depends only on $V$ and $d$, such that, for all weights $(\bw_a)_{a\in[V]}$, $\bW_{QK}$, $\bW_V$, $\bW$ of the model of Definition~\ref{def:model} and every steering vector $\bv$, a bifurcation of equilibria happens at no more than $\nu$ strengths.  Every such strength belongs to $\mathcal{B}$.
\end{proposition}

\emph{Sketch of the proof.}
The three lemmas below show that no bifurcation of equilibria happens outside $\mathcal{B}$.
A nondegenerate equilibrium at a strength $\alpha^\star$ still exists when $\alpha^\star$ is slightly perturbed (Lemma~\ref{lem:continuation}), hence the equilibria are finitely many when all of them are nondegenerate (Lemma~\ref{lem:nondegenerate-finite}), and the counts $n_{u,0}$ of the equilibria are constant on every interval of strengths outside the closed set $\mathcal{B}$ (Lemma~\ref{lem:B-closed}).
Finally, the bound $\nu$ comes from o-minimality, since the model is built from polynomials, the exponential function and quotients only.

\begin{lemma}[Continuation of a nondegenerate equilibrium]\label{lem:continuation}
Let $\bs^\star$ be a nondegenerate equilibrium of ODE~\eqref{eq:ode-steered} at a strength $\alpha^\star$.  
Then at every strength $\alpha$ near $\alpha^\star$ there is exactly one equilibrium $\bxi(\alpha)$ near $\bs^\star$, which is nondegenerate and depends analytically on $\alpha$.  
If moreover no eigenvalue of $\bJ_{\alpha^\star}(\bs^\star)$ has zero real part, then $u(\bxi(\alpha))=u(\bs^\star)$.
\end{lemma}
\begin{proof}
\emph{The zeros of $(\alpha,\bs)\mapsto\bF_\alpha(\bs)$ near $(\alpha^\star,\bs^\star)$ are the points $(\alpha,\bxi(\alpha))$.}
The map $(\alpha,\bs)\mapsto\bF_\alpha(\bs)$ is real analytic on $\R\times U$, by Lemma~\ref{lem:analytic}, and it maps $\R\times(U\cap\{\bone^\top\bs=1\})$ into $\T$.
Its Jacobian in $\bs$ at $(\alpha^\star,\bs^\star)$ restricted to $\T$ is $\bJ_{\alpha^\star}(\bs^\star)$, which is invertible since $\bs^\star$ is nondegenerate.
So, by the real analytic implicit function theorem (\citealp{dieudonne69}, 10.2.1 and 10.2.4), there are a neighbourhood $N$ of $(\alpha^\star,\bs^\star)$ in $\R\times\{\bone^\top\bs=1\}$ and a real analytic map $\bxi$, defined near $\alpha^\star$, such that $\bxi(\alpha^\star)=\bs^\star$ and, for $(\alpha,\bs)\in N$,
\begin{equation}\label{eq:zeros-near}
\bF_\alpha(\bs)=\mathbf{0}\iff\bs=\bxi(\alpha)\, .
\end{equation}

\emph{There is exactly one equilibrium $\bxi(\alpha)$ near $\bs^\star$.}
The coordinates of $\bs^\star=\bpi_{\alpha^\star}(\bs^\star)$ are positive and $\bxi$ is continuous.
So there are $\delta>0$ and an open neighbourhood $W$ of $\bs^\star$ in $\Dl$ such that
\begin{equation}\label{eq:delta-W}
(\alpha^\star-\delta,\alpha^\star+\delta)\times W\subset N\qquad\text{and}\qquad\bxi(\alpha)\in W\quad\text{for }|\alpha-\alpha^\star|<\delta\, .
\end{equation}
Hence, by Equations~\eqref{eq:zeros-near} and~\eqref{eq:delta-W}, for $|\alpha-\alpha^\star|<\delta$, $\bxi(\alpha)$ is the only equilibrium in $W$ at the strength $\alpha$.

\emph{The equilibrium $\bxi(\alpha)$ is nondegenerate.}
The function $D: \alpha\mapsto\det(-\bJ_\alpha(\bxi(\alpha)))$ satisfies $D(\alpha^\star)\neq0$.
By continuity of $D$, there exists $0<\delta'<\delta$ such that $D(\alpha)\neq0$ for $|\alpha-\alpha^\star|<\delta'$.

\emph{If the equilibrium $\bs^\star$ is hyperbolic, then $u(\bxi(\alpha))=u(\bs^\star)$.}
By continuity of $\alpha\mapsto\bJ_\alpha(\bxi(\alpha))$, there exists $R>0$ such that every eigenvalue $\lambda$ of $\bJ_\alpha(\bxi(\alpha))$ satisfies $|\lambda|<R$ for $|\alpha-\alpha^\star|\leq\delta'/2$.
So, for $|\alpha-\alpha^\star|\leq\delta'/2$, $u(\bxi(\alpha))$ is the number of zeros, counted with multiplicity, of the polynomial $\chi_\alpha: z\mapsto\det(z\,\mathrm{id}-\bJ_\alpha(\bxi(\alpha)))$ in the set
\begin{equation*}
\mathcal{Z}\defeq\{z\in\mathbb{C}:\ |z|<R\ \text{and}\ \operatorname{Re}z>0\}\, .
\end{equation*}
The polynomial $\chi_{\alpha^\star}$ has no zero on the boundary of $\mathcal{Z}$, since every eigenvalue $\lambda$ of $\bJ_{\alpha^\star}(\bs^\star)$ satisfies $\operatorname{Re}\lambda\neq0$ and $|\lambda|<R$.
So, by Theorem~\ref{lit:dieudonne9174} (\citealp{dieudonne69}, 9.17.4), the number of zeros of $\chi_\alpha$ in $\mathcal{Z}$ is constant near $\alpha^\star$, that is, there exists $0<\delta''<\delta'/2$ such that
\begin{equation*}
u(\bxi(\alpha))=u(\bs^\star)\qquad\text{for }|\alpha-\alpha^\star|<\delta''\, .
\end{equation*}
\end{proof}

\begin{lemma}[Finitely many equilibria]\label{lem:nondegenerate-finite}
If every equilibrium of ODE~\eqref{eq:ode-steered} at a strength $\alpha$ is nondegenerate, then ODE~\eqref{eq:ode-steered} has finitely many equilibria at the strength $\alpha$.
\end{lemma}
\begin{proof}
Let $\alpha$ be a strength at which every equilibrium of ODE~\eqref{eq:ode-steered} is nondegenerate, and let $\Eq_\alpha\defeq\{\bs\in\Dl:\ \bF_\alpha(\bs)=\mathbf{0}\}$ be the set of the equilibria at the strength $\alpha$.
As $\bF_\alpha$ is continuous, the set $\Eq_\alpha\subset\Dl$ is closed.  Moreover $\Dl$ is compact, hence so is $\Eq_\alpha$.
By Lemma~\ref{lem:continuation}, every $\bs\in\Eq_\alpha$ has an open neighbourhood $W_{\bs}$ in $\Dl$ such that $W_{\bs}\cap\Eq_\alpha=\{\bs\}$.
Thus we have the covering
\begin{equation*}
\Eq_\alpha\subset\bigcup_{\bs\in\Eq_\alpha}W_{\bs}\, .
\end{equation*}
By compactness of $\Eq_\alpha$, finitely many of the open sets $W_{\bs}$ cover $\Eq_\alpha$, and each of them contains exactly one equilibrium, thus~$\Eq_\alpha$ is finite.
\end{proof}

\begin{lemma}[No bifurcation of equilibria outside $\mathcal{B}$]\label{lem:B-closed}
The set $\mathcal{B}$ is closed.  For every interval $I\subset\R\setminus\mathcal{B}$ and every $u\in\{0,\ldots,V-1\}$, the function $n_{u,0}$ is constant on $I$.
\end{lemma}
\begin{proof}
Let $\alpha_0\notin\mathcal{B}$.

\emph{Near $\alpha_0$, the equilibria are $n$ vectors denoted by $\bxi_1(\alpha),\ldots,\bxi_n(\alpha)$.}
Since $\alpha_0\notin\mathcal{B}$, every equilibrium $\bs$ of ODE~\eqref{eq:ode-steered} at the strength $\alpha_0$ satisfies $z(\bs)=0$, so $\bs$ is nondegenerate.
By Lemma~\ref{lem:nondegenerate-finite}, these equilibria are finitely many, and we denote them by $\bs_1,\ldots,\bs_n$, where $n$ depends on $\alpha_0$.
We apply Lemma~\ref{lem:continuation} to each $\bs_i$.
For every $i\in[n]$, the lemma gives $\delta_i>0$, a continuous map $\bxi_i:(\alpha_0-\delta_i,\alpha_0+\delta_i)\to\Dl$ with $\bxi_i(\alpha_0)=\bs_i$ and an open neighbourhood $W_i$ of $\bs_i$ in $\Dl$ such that, for $|\alpha-\alpha_0|<\delta_i$, the vector $\bxi_i(\alpha)$ is the only equilibrium in $W_i$ at the strength $\alpha$.
Moreover $u(\bxi_i(\alpha))=u(\bs_i)$ for $|\alpha-\alpha_0|<\delta_i$, as $z(\bs_i)=0$.

Let $\delta\defeq\min_{i\in[n]}\delta_i$. Since the $\bs_i$ are distinct, we can take the $W_i$ pairwise disjoint.
Indeed, Lemma~\ref{lem:continuation} holds with a smaller neighbourhood $W_i$ and a smaller $\delta$, since $\bxi_i$ is continuous and $\bxi_i(\alpha_0)=\bs_i$.
Thus the equilibria $\bxi_1(\alpha),\ldots,\bxi_n(\alpha)$ are distinct for $|\alpha-\alpha_0|<\delta$, since $\bxi_i(\alpha)\in W_i$ which are disjoint.
We now show by contradiction that
\begin{equation*}
\exists\,\delta'\in(0,\delta),\quad\forall\,\alpha\in\R,\quad\forall\,\bx\in\Dl,\qquad\Big(|\alpha-\alpha_0|<\delta'\ \text{ and }\ \bF_\alpha(\bx)=\mathbf{0}\Big)\ \Longrightarrow\ \bx\in W_1\cup\dots\cup W_n\, .
\end{equation*}
The negation of this result, applied with $\delta'=\delta/(j+1)$ for every $j\geq1$, gives an equilibrium $\bx_j$ at the strength $\alpha_j$ such that
\begin{equation*}
|\alpha_j-\alpha_0|<\frac{\delta}{j+1}\qquad\text{and}\qquad\bx_j\in\Dl\setminus(W_1\cup\dots\cup W_n)\, .
\end{equation*}
In particular $\alpha_j\to\alpha_0$ as $j\to\infty$.
The set $\Dl\setminus(W_1\cup\dots\cup W_n)$ is compact, so by the Bolzano--Weierstrass theorem a subsequence of $(\bx_j)$ would converge to $\bx\in\Dl\setminus(W_1\cup\dots\cup W_n)$, and $\bF_{\alpha_0}(\bx)=\mathbf{0}$ by continuity of $(\alpha,\bs)\mapsto\bF_\alpha(\bs)$.
So $\bx$ would be an equilibrium at the strength $\alpha_0$ with $\bx\neq\bs_i$ for every $i\in[n]$, since $\bs_i\in W_i$, leading to a contradiction.
Hence, for $|\alpha-\alpha_0|<\delta'$, the equilibria at the strength $\alpha$ are the $n$ distinct points $\bxi_1(\alpha),\ldots,\bxi_n(\alpha)$.

\emph{Near $\alpha_0$, the equilibria $\bxi_i(\alpha)$ satisfy $z(\bxi_i(\alpha))=0$.}
We show by contradiction that there is $0<\delta''<\delta'$ such that
\begin{equation}\label{eq:z-zero}
\text{for }i\in[n]\text{ and }|\alpha-\alpha_0|<\delta''\, ,\qquad z(\bxi_i(\alpha))=0\, .
\end{equation}
As before, if no such $\delta''$ existed, there would be an index $i \in [n]$, a sequence of strengths $(\alpha_j)_{j\geq1}$ with $\alpha_j\to\alpha_0$ as $j\to\infty$, and eigenvalues $\lambda_j$ of $\bJ_{\alpha_j}(\bxi_i(\alpha_j))$ such that $\operatorname{Re}\lambda_j=0$.
The maps $\bJ_{\alpha_j}(\bxi_i(\alpha_j))$ converge to $\bJ_{\alpha_0}(\bs_i)$, since $\bxi_i$ and $(\alpha,\bs)\mapsto\bJ_\alpha(\bs)$ are continuous.
Also $|\lambda_j|$ is bounded by the operator norm of $\bJ_{\alpha_j}(\bxi_i(\alpha_j))$, which is bounded uniformly in $j$ since these maps converge.
By Bolzano-Weierstrass, a subsequence of $(\lambda_j)$ would converge to some $\lambda\in\mathbb{C}$ with $\operatorname{Re}\lambda=0$, and $\det(\lambda\,\mathrm{id}-\bJ_{\alpha_0}(\bs_i))=0$ by continuity of the determinant.
Thus $\lambda$ would be an eigenvalue of $\bJ_{\alpha_0}(\bs_i)$ with zero real part, which contradicts $z(\bs_i)=0$.

\emph{The set $\mathcal{B}$ is closed, and $n_{u,0}$ is constant on every interval $I\subset\R\setminus\mathcal{B}$.}
For $|\alpha-\alpha_0|<\delta''$, the equilibria at the strength $\alpha$ are the points $\bxi_i(\alpha)$, which satisfy Equation~\eqref{eq:z-zero}.
Thus $(\alpha_0-\delta'',\alpha_0+\delta'')\subset\R\setminus\mathcal{B}$.
Hence $\R\setminus\mathcal{B}$ is open, that is, $\mathcal{B}$ is closed.
Moreover, for $u\in\{0,\ldots,V-1\}$ and $|\alpha-\alpha_0|<\delta''$,
\begin{align*}
n_{u,0}(\alpha)&=\big|\{i:\ u(\bxi_i(\alpha))=u\}\big|\\
&=\big|\{i:\ u(\bs_i)=u\}\big|&&\text{(by Lemma~\ref{lem:continuation})}\\
&=n_{u,0}(\alpha_0)\, .
\end{align*}
Thus every strength $\alpha_0\in\R\setminus\mathcal{B}$ belongs to an open interval $O_{\alpha_0}\defeq(\alpha_0-\delta'',\alpha_0+\delta'')$ on which $n_{u,0}$ is constant, where $\delta''$ depends on $\alpha_0$.
Let $I\subset\R\setminus\mathcal{B}$ be an interval.
The interval $I$ is covered by the open intervals $O_{\alpha_0}$, with $\alpha_0\in I$, and $n_{u,0}$ is constant on each of $O_{\alpha_0}$.
As $I$ is a connected set, it cannot be covered by union of disjoint open intervals, so the intervals $O_{\alpha_0}$ must overlap, and a chain of overlapping intervals joins any two strengths of $I$.
Hence $n_{u,0}$ is constant on $I$.
\end{proof}

\begin{proofof}

\textbf{Notation.} We call \emph{definable} a subset of $\R^n$ defined by a first-order formula built from polynomials, the exponential function and real constants.
Here \emph{first-order} means that the formula combines equalities and inequalities with the connectives $\wedge$, $\vee$, $\neg$ and the quantifiers $\exists$, $\forall$ over real variables only.
A function is definable if its graph is a definable set.
The definable sets form an o-minimal structure \citep{wilkie96}, so the results of \citet[Chapter~3]{vandendries98} on o-minimal structures apply to them.
For a set $Z\subset\R^m\times\R^n$ and $\mathbf{q}\in\R^m$, the \emph{fiber} of $Z$ at $\mathbf{q}$ is the set $\{\mathbf{x}\in\R^n:\ (\mathbf{q},\mathbf{x})\in Z\}$.

\textbf{Proof of Proposition~\ref{prop:bifurcations-full}.}
\emph{The equilibria $\bs$ with given $u(\bs)$ and $z(\bs)$ form a definable set $Z_{u,z}$.}
Let $\btheta\defeq\big((\bw_a)_{a\in[V]},\bW_{QK},\bW_V,\bW,\bv\big)\in\R^m$, with $m\defeq2Vd+2d^2+d$.
By Equations~\eqref{eq:attention}, \eqref{eq:model} and~\eqref{eq:steered-kernel}, the entries of $\bK^\alpha_{\bs}$ are functions of $(\btheta,\alpha,\bs)$ computed from polynomials, the exponential function and quotients with positive denominators.
So are the coordinates of $\bpi_\alpha(\bs)=(\bI-(\bK^\alpha_{\bs})^\top+\bone\bone^\top)^{-1}\bone$, by Cramer's rule, those of $\bF_\alpha(\bs)$, and the entries of $\bJ_\alpha(\bs)$, by the rules of differentiation.
Hence these functions of $(\btheta,\alpha,\bs)$ are definable, and so is the set
\begin{equation*}
Z_1\defeq\big\{(\btheta,\alpha,\bs):\ \bs\in\Dl,\ \bF_\alpha(\bs)=\mathbf{0}\big\}\, .
\end{equation*}
Let $u,z\in\mathbb{N}$ with $u+z\leq V-1$.
The conditions $u(\bs)=u$ and $z(\bs)=z$, for $\bs \in \Delta$, can be rewritten as a polynomial condition.
Indeed, they hold if and only if $\det(t\bI-\bJ_\alpha(\bs))=\prod_{j=1}^{V-1}(t-\lambda_j)$ for some $\lambda_j \in \mathbb{C}$, with exactly $u$ of them with positive real part and exactly $z$ with zero real part.
$\det(t\bI-\bJ_\alpha(\bs))$ is a formula built from polynomials in the entries of $\bJ_\alpha(\bs)$ and in the real and imaginary parts of the $\lambda_j$.
So the set $Z_{u,z}\defeq\{(\btheta,\alpha,\bs)\in Z_1:\ u(\bs)=u,\ z(\bs)=z\}$ is definable.

\emph{The count $n_{u,z}(\alpha)$ is at most $M_{u,z}\in\mathbb{N}$ or infinite.}
The fiber of $Z_{u,z}$ at $(\btheta,\alpha)$ is
\begin{equation*}
\big\{\bs\in\R^V:\ (\btheta,\alpha,\bs)\in Z_{u,z}\big\}=\big\{\bs\in\Dl:\ \bF_\alpha(\bs)=\mathbf{0},\ u(\bs)=u,\ z(\bs)=z\big\}\, ,
\end{equation*}
and $n_{u,z}(\alpha)$ is the cardinality of this fiber.
By Corollary~\ref{lit:vdd37} (\citealp{vandendries98}, Chapter~3, 3.7), there is an integer $M_{u,z}$ such that, for every model $\btheta$ and every strength $\alpha$, the fiber of $Z_{u,z}$ at $(\btheta,\alpha)$ has at most $M_{u,z}$ elements if it is finite.
Hence $n_{u,z}(\alpha)\in\{0,1,\ldots,M_{u,z}\}\cup\{+\infty\}$ for every model $\btheta$ and every strength $\alpha$.

\emph{The set of the strengths $\alpha$ with $n_{u,z}(\alpha)=k$ is a union of at most $M_{u,z,k}\in\mathbb{N}$ points and open intervals.}
Let $k\in\{0,1,\ldots,M_{u,z}\}\cup\{+\infty\}$ and
\begin{equation*}
L_{u,z,k}\defeq\big\{(\btheta,\alpha)\in\R^m\times\R:\ n_{u,z}(\alpha)=k\ \text{for the model with parameters }\btheta\big\}\, .
\end{equation*}
The set $L_{u,z,k}$ is definable, that is, defined by a first-order formula built from polynomials, the exponential function and real constants.
Indeed, since $Z_{u,z}$ is definable, the condition $(\btheta,\alpha,\bs)\in Z_{u,z}$ is such a formula.
So is the condition $(\mathrm{P}_j)$ that the fiber of $Z_{u,z}$ at $(\btheta,\alpha)$ has at least $j$ points, for $j\in\mathbb{N}$, that is,
\begin{equation*}
\exists\,\bs_1,\ldots,\bs_j\in\R^V\ \text{pairwise distinct such that}\ (\btheta,\alpha,\bs_i)\in Z_{u,z}\ \text{for every }i\in[j]\, .\tag{$\mathrm{P}_j$}
\end{equation*}
Since $n_{u,z}(\alpha)$ is the cardinality of the fiber of $Z_{u,z}$ at $(\btheta,\alpha)$, the condition $(\mathrm{P}_j)$ means that $n_{u,z}(\alpha)\geq j$.
For $k\leq M_{u,z}$,
\begin{align*}
(\btheta,\alpha)\in L_{u,z,k}&\iff n_{u,z}(\alpha)=k&&\text{(definition of $L_{u,z,k}$)}\\
&\iff n_{u,z}(\alpha)\geq k\ \text{ and not }\ n_{u,z}(\alpha)\geq k+1\\
&\iff(\mathrm{P}_k)\ \text{holds and}\ (\mathrm{P}_{k+1})\ \text{does not}\, .
\end{align*}
For $k=+\infty$, recall that $n_{u,z}(\alpha)\in\{0,1,\ldots,M_{u,z}\}\cup\{+\infty\}$, so that
\begin{align*}
(\btheta,\alpha)\in L_{u,z,+\infty}&\iff n_{u,z}(\alpha)=+\infty&&\text{(definition of $L_{u,z,+\infty}$)}\\
&\iff n_{u,z}(\alpha)\geq M_{u,z}+1&&\text{(as a finite fiber has at most $M_{u,z}$ points)}\\
&\iff(\mathrm{P}_{M_{u,z}+1})\ \text{holds}\, .
\end{align*}
In both cases the set $L_{u,z,k}$ is defined by a first-order formula built from $(\mathrm{P}_j)$.
We can now apply Corollary~\ref{lit:vdd36} (\citealp{vandendries98}, Chapter~3, 3.6) to the fiber of $L_{u,z,k}$ at $\btheta$, which is the set $\{\alpha\in\R:\ n_{u,z}(\alpha)=k\ \text{at }\btheta\}$.
The corollary gives $M_{u,z,k} \in \mathbb{N}$ such that, for every model $\btheta$, the fiber $\{\alpha\in\R:\ n_{u,z}(\alpha)=k\ \text{at }\btheta\}$ is a union of at most $M_{u,z,k}$ points and open intervals.

\emph{A bifurcation of equilibria happens at no more than $\nu$ strengths.}
Fix a model $\btheta$, and let $\mathcal{K}$ be the set of the triples $(u,z,k)$ with $u,z\in\mathbb{N}$, $u+z\leq V-1$ and $k\in\{0,1,\ldots,M_{u,z}\}\cup\{+\infty\}$.
For every $(u,z,k)\in\mathcal{K}$, there are $r\leq M_{u,z,k}$ sets $I_1,\ldots,I_r$, each of them a point or an open interval, such that
\begin{equation*}
\{\alpha\in\R:\ n_{u,z}(\alpha)=k\}=I_1\cup\dots\cup I_r\, .
\end{equation*}
Let $\mathcal{A}$ be the set of the boundary points of these sets $I_i$, for all $(u,z,k)\in\mathcal{K}$.
Each $I_i$ gives at most two elements of $\mathcal{A}$, so
\begin{equation*}
|\mathcal{A}|\leq\nu\defeq2\sum_{(u,z,k)\in\mathcal{K}}M_{u,z,k}\, ,
\end{equation*}
and $\nu$ depends only on $V$ and $d$.
Let $\alpha^\star\in\R\setminus\mathcal{A}$, let $u,z\in\mathbb{N}$ with $u+z\leq V-1$ and let $k\defeq n_{u,z}(\alpha^\star)$.
The strength $\alpha^\star$ belongs to one of the sets $I_i$ of $(u,z,k)$.
This set $I_i$ is not a singleton, as $\alpha^\star\notin\mathcal{A}$ and a singleton is its own boundary.
So $I_i$ is an open interval $(a,b)$ which contains $\alpha^\star$, and
\begin{equation*}
n_{u,z}(\alpha)=k\qquad\text{for every }\alpha\in(a,b)\, .
\end{equation*}
Hence no bifurcation of equilibria happens at $\alpha^\star$ by definition of bifurcation.
Thus a bifurcation of equilibria can only happen at a strength $\alpha \in \mathcal{A}$, that is, at no more than $\nu$ strengths.

\emph{Every strength at which a bifurcation of equilibria happens belongs to $\mathcal{B}$.}
Let $\alpha^\star\notin\mathcal{B}$.
By Lemma~\ref{lem:B-closed}, the set $\mathcal{B}$ is closed, so there is $\delta>0$ such that $(\alpha^\star-\delta,\alpha^\star+\delta)\subset\R\setminus\mathcal{B}$.
Again by Lemma~\ref{lem:B-closed}, $n_{u,0}$ is constant on $(\alpha^\star-\delta,\alpha^\star+\delta)$ for every $u\in\{0,\ldots,V-1\}$.
For $\alpha\in(\alpha^\star-\delta,\alpha^\star+\delta)$, every equilibrium $\bs$ at the strength $\alpha$ has $z(\bs)=0$ (as $\alpha\notin\mathcal{B}$), so that $n_{u,z}(\alpha)=0$ for every $z\geq1$.
Thus no bifurcation of equilibria happens at $\alpha^\star$, as every count $n_{u,z}$ is constant on $(\alpha^\star-\delta,\alpha^\star+\delta)$.
\end{proofof}

Proposition~\ref{prop:bifurcations} is the first result of Proposition~\ref{prop:bifurcations-full}.
The second result of Proposition~\ref{prop:bifurcations-full} justifies the statement of Section~\ref{sec:steering} which says that a bifurcation can happen at a strength only if some equilibrium at this strength is not hyperbolic.
Indeed, a strength belongs to $\mathcal{B}$ when some equilibrium at this strength has an eigenvalue with zero real part, that is, is not hyperbolic.

\subsection{Proof of Theorem~\ref{thm:events}}\label{app:events}

Theorem~\ref{thm:events-full} below is our Theorem~\ref{thm:events} with its explicit technical assumptions.
We prove how the types of the equilibria of the steered ODE~\eqref{eq:ode-steered} change when the steering strength $\alpha$ varies.
We first define the two coefficients of a fold and the transversality condition of a Hopf point.

\textbf{Notation.}
We use the notation of Appendix~\ref{app:bifurcations}.
We fix an equilibrium $\bs^\star$ at a strength $\alpha^\star$.  Recall that $\bJ_{\alpha^\star}(\bs^\star)$ is the Jacobian of $\bF_{\alpha^\star}$ at $\bs^\star$ restricted to $\T$.
This Jacobian is a linear map of $\T$ to itself, where $\T$ has dimension $V-1$.

\textbf{The coefficients of a fold.}
Assume that $\bs^\star$ is a fold at the strength $\alpha^\star$, that is, $0$ is a simple eigenvalue of $\bJ_{\alpha^\star}(\bs^\star)$ and no other eigenvalue has zero real part.
Let $\br\in\T$ be an eigenvector for the $0$ eigenvalue.
Then $\T=\R\br\oplus\operatorname{Im}\bJ_{\alpha^\star}(\bs^\star)$, which is classical for a simple eigenvalue \citep[Section~5.4]{kuznetsov04}.
By this decomposition, there is a unique linear form $\ell$ on $\T$ which is zero on $\operatorname{Im}\bJ_{\alpha^\star}(\bs^\star)$ and satisfies $\ell(\br)=1$.
More precisely, for $\bx=c\,\br+\mathbf{y}$ with $c\in\R$ and $\mathbf{y}\in\operatorname{Im}\bJ_{\alpha^\star}(\bs^\star)$, we have $\ell(\bx)=c$.
In particular $\ell\circ\bJ_{\alpha^\star}(\bs^\star)=0$.
We call \emph{coefficients of the fold} the two real numbers
\begin{equation}\label{eq:ab}
\zeta_1\defeq\tfrac12\,\ell\big(\mathrm{D}^2_{\bs}\bF_{\alpha^\star}(\bs^\star)[\br,\br]\big)\qquad\text{and}\qquad
\zeta_2\defeq\ell\big(\partial_\alpha\bF_\alpha(\bs^\star)\big|_{\alpha=\alpha^\star}\big)\, .
\end{equation}
The values of $\zeta_1$ and $\zeta_2$ depend on the choice of $\br$, but whether they are zero does not.
Indeed, replacing $\br$ by $c\,\br$ with $c\neq0$ multiplies $\zeta_1$ by $c$ and $\zeta_2$ by $1/c$.

\textbf{The transversality condition of a Hopf point.}  
Assume that $\bs^\star$ is a Hopf point at the strength $\alpha^\star$.
Since the matrix $\bJ_{\alpha^\star}(\bs^\star)$ has real entries, this means that it has the two eigenvalues $i\omega$ and $-i\omega$ for some $\omega>0$, each of them being simple, and no other eigenvalue with zero real part.
Since $0$ is not an eigenvalue of $\bJ_{\alpha^\star}(\bs^\star)$, the equilibrium $\bs^\star$ is nondegenerate.
So Lemma~\ref{lem:continuation} gives a real analytic map $\bxi$ such that $\bxi(\alpha^\star)=\bs^\star$ and $\bxi(\alpha)$ is the only equilibrium near $\bs^\star$ at every strength $\alpha$ near $\alpha^\star$.
Let $\bJ(\alpha)\defeq\bJ_\alpha(\bxi(\alpha))$ be the Jacobian at this equilibrium, which is real analytic in $\alpha$, with $\bJ(\alpha^\star)=\bJ_{\alpha^\star}(\bs^\star)$.
Let $\chi_\alpha(z)\defeq\det(z\,\mathrm{id}-\bJ(\alpha))$ be the characteristic polynomial of $\bJ(\alpha)$.
As $i\omega$ is a simple eigenvalue of $\bJ(\alpha^\star)$, it is a simple root of $\chi_{\alpha^\star}$, that is,
\begin{equation*}
\chi_{\alpha^\star}(i\omega)=0\qquad\text{and}\qquad\chi_{\alpha^\star}'(i\omega)\neq0\, .
\end{equation*}
So, by the implicit function theorem (\citealp{dieudonne69}, 10.2.1 and 10.2.4) applied to $(\alpha,z)\mapsto\chi_\alpha(z)$ at $(\alpha^\star,i\omega)$, there is a complex valued function $\mu$ of $\alpha$ near $\alpha^\star$, analytic in $\alpha\in\R$, such that
\begin{equation*}
\mu(\alpha^\star)=i\omega\qquad\text{and}\qquad\chi_\alpha\big(\mu(\alpha)\big)=0\quad\text{for }\alpha\text{ near }\alpha^\star\, .
\end{equation*}
The second equality above means that $\mu(\alpha)$ is an eigenvalue of $\bJ(\alpha)$.
With this, the \emph{transversality condition} is
\begin{equation}\label{eq:crossing}
\operatorname{Re}\mu'(\alpha^\star)\neq0\, .
\end{equation}
The technical assumptions of Theorem~\ref{thm:events} are that the two coefficients~\eqref{eq:ab} of every fold are nonzero and that every Hopf point satisfies the transversality condition~\eqref{eq:crossing}.
\begin{theorem}[Equilibria dynamics w.r.t. $\alpha$, complete statement]\label{thm:events-full}
Let $\bs^\star$ be an equilibrium of ODE~\eqref{eq:ode-steered} at a strength $\alpha^\star$, and let $k\defeq u(\bs^\star)$.
\begin{itemize}[nosep,leftmargin=1.5em]
\item \textbf{(fold)} Assume that $\bs^\star$ is a fold whose coefficients $\zeta_1$ and $\zeta_2$ of Equation~\eqref{eq:ab} are nonzero.
Then there are $\sigma\in\{-1,+1\}$, $\delta>0$ and a neighbourhood $W$ of $\bs^\star$ in $\Dl$ such that, for $0<|\alpha-\alpha^\star|<\delta$, the number of equilibria in $W$ at the strength $\alpha$ is $0$ if $\sigma(\alpha-\alpha^\star)<0$ and $2$ if $\sigma(\alpha-\alpha^\star)>0$.
In the second case, the two equilibria $\bs_1(\alpha)$ and $\bs_2(\alpha)$ in $W$ are hyperbolic, with $u(\bs_1(\alpha))=k$ and $u(\bs_2(\alpha))=k+1$.
\item \textbf{(Hopf)} Assume that $\bs^\star$ is a Hopf point which satisfies the transversality condition~\eqref{eq:crossing}.
Then there is $\delta>0$ such that, for $0<|\alpha-\alpha^\star|<\delta$, the equilibrium $\bxi(\alpha)$ of Lemma~\ref{lem:continuation} is hyperbolic, with
\begin{equation*}
u(\bxi(\alpha))=\begin{cases}k&\text{if }(\alpha-\alpha^\star)\operatorname{Re}\mu'(\alpha^\star)<0\, ,\\ k+2&\text{if }(\alpha-\alpha^\star)\operatorname{Re}\mu'(\alpha^\star)>0\, .\end{cases}
\end{equation*}
\end{itemize}
Finally, a hyperbolic equilibrium $\bs$ is a hyperbolic attractor if $u(\bs)=0$, an unstable point if $u(\bs)=V-1$, and a saddle otherwise.
\end{theorem}

\textbf{Sketch of the proof.}
At a fold, the result is the saddle-node bifurcation theorem of \citet{sotomayor73}, which we apply to the field $\bF_\alpha$ written in coordinates on $\T$.
At a Hopf point, the equilibrium still exists at the nearby strengths by Lemma~\ref{lem:continuation}, and the transversality condition makes the real part of two eigenvalues change sign.

\begin{proofof}
\textbf{Proof for $\bs^\star$ a fold.}
Assume that the equilibrium $\bs^\star$ at the strength $\alpha^\star$ is a fold whose coefficients $\zeta_1$ and $\zeta_2$ of Equation~\eqref{eq:ab} are nonzero.

\emph{Near $\bs^\star$, the equilibria are the zeros of a vector field $\mathbf{f}_\alpha$ on $\R^{V-1}$.}
Let $\bQ\in\R^{V\times(V-1)}$ be a matrix whose columns form an orthonormal basis of $\T$, so that $\bQ\bQ^\top\mathbf{y}=\mathbf{y}$ for $\mathbf{y}\in\T$.
Let $\bz^\star\defeq\bQ^\top\bs^\star$, so that $\bs^\star=\frac1V\bone+\bQ\bz^\star$.
The coordinates of $\bs^\star=\bpi_{\alpha^\star}(\bs^\star)$ are positive.
Thus there is an open neighbourhood $N_0$ of $\bz^\star$ in $\R^{V-1}$ such that $\frac1V\bone+\bQ\bz\in\Dl$ for every $\bz\in N_0$.
For $\bz\in N_0$ and $\alpha\in\R$, let
\begin{equation*}
\mathbf{f}_\alpha(\bz)\defeq\bQ^\top\bF_\alpha\big(\tfrac1V\bone+\bQ\bz\big)\in\R^{V-1}\, .
\end{equation*}
The map $(\bz,\alpha)\mapsto\mathbf{f}_\alpha(\bz)$ is real analytic, by Lemma~\ref{lem:analytic}.
Let $\bz\in N_0$ and $\bs\defeq\frac1V\bone+\bQ\bz \in \Delta$.
Because $\bF_\alpha(\bs)\in\T$, we have that $\mathbf{f}_\alpha(\bz)=\mathbf{0}$ means $\bF_\alpha(\bs)=\mathbf{0}$.
Moreover, by the chain rule, $\mathrm{D}\mathbf{f}_\alpha(\bz)=\bQ^\top\,\mathrm{D}_{\bs}\bF_\alpha(\bs)\,\bQ$.
So $\mathrm{D}\mathbf{f}_\alpha(\bz)$ and $\bJ_\alpha(\bs)$ have the same eigenvalues, with the same multiplicities.

\emph{There are $\sigma$, $\delta$ and $W$ such that the number of equilibria in $W$ is $0$ or $2$.}
We apply Theorem~\ref{lit:gh341} (\citealp{guckenheimer83}, Theorem~3.4.1) to the field $\mathbf{f}_\alpha$ at the point $\bz^\star$ and the strength $\alpha^\star$.
The three assumptions of Theorem~\ref{lit:gh341} are on the matrix $\mathrm{D}\mathbf{f}_{\alpha^\star}(\bz^\star)$, which has the eigenvalues of $\bJ_{\alpha^\star}(\bs^\star)$.
The first assumption is that $0$ is a simple eigenvalue of $\mathrm{D}\mathbf{f}_{\alpha^\star}(\bz^\star)$ and that no other eigenvalue of this matrix has zero real part.
This assumption holds since $\bs^\star$ is a fold.
The two other assumptions involve a right eigenvector and a left eigenvector of the matrix $\mathrm{D}\mathbf{f}_{\alpha^\star}(\bz^\star)$ for the eigenvalue $0$.
A right eigenvector is a vector $\mathbf{q}\neq\mathbf{0}$ such that $\mathrm{D}\mathbf{f}_{\alpha^\star}(\bz^\star)\,\mathbf{q}=\mathbf{0}$, and a left eigenvector is a linear form $\psi\neq0$ such that $\psi\circ\mathrm{D}\mathbf{f}_{\alpha^\star}(\bz^\star)=0$.
For $\bJ_{\alpha^\star}(\bs^\star)$, these two eigenvectors are the vector $\br$ and the linear form $\ell$ of Equation~\eqref{eq:ab}, since $\bJ_{\alpha^\star}(\bs^\star)\br=\mathbf{0}$ and $\ell\circ\bJ_{\alpha^\star}(\bs^\star)=0$.
The matrix $\mathrm{D}\mathbf{f}_{\alpha^\star}(\bz^\star)$ is $\bJ_{\alpha^\star}(\bs^\star)$ written in the basis of $\T$ formed by the columns of $\bQ$.
So, for $\mathrm{D}\mathbf{f}_{\alpha^\star}(\bz^\star)$, we take $\br$ and $\ell$ written in the same basis, which are the vector $\bQ^\top\br$ and the linear form $\mathbf{c}\mapsto\ell(\bQ\mathbf{c})$.
Then, by the chain rule
\begin{align*}
\ell\big(\bQ\,\partial_\alpha\mathbf{f}_\alpha(\bz^\star)\big|_{\alpha=\alpha^\star}\big)&=\ell\big(\partial_\alpha\bF_\alpha(\bs^\star)\big|_{\alpha=\alpha^\star}\big)=\zeta_2\, ,\\
\ell\big(\bQ\,\mathrm{D}^2\mathbf{f}_{\alpha^\star}(\bz^\star)[\bQ^\top\br,\bQ^\top\br]\big)&=\ell\big(\mathrm{D}^2_{\bs}\bF_{\alpha^\star}(\bs^\star)[\br,\br]\big)=2\zeta_1\, .
\end{align*}
By our assumption on the fold, $\zeta_1,\zeta_2 \neq 0$, so the Theorem~\ref{lit:gh341} applies.
It gives $\sigma\in\{-1,+1\}$, $\delta>0$ and a neighbourhood $N\subset N_0$ of $\bz^\star$ such that, for $0<|\alpha-\alpha^\star|<\delta$, the number of zeros of $\mathbf{f}_\alpha$ in $N$ is $0$ if $\sigma(\alpha-\alpha^\star)<0$ and $2$ if $\sigma(\alpha-\alpha^\star)>0$.
Let $W\defeq\{\frac1V\bone+\bQ\bz:\ \bz\in N\}$, which is a neighbourhood of $\bs^\star$ in $\Dl$.
The equilibria in $W$ at the strength $\alpha$ are the points $\frac1V\bone+\bQ\bz$ such that $\bz$ is a zero of $\mathbf{f}_\alpha$ in $N$.
Hence, for $0<|\alpha-\alpha^\star|<\delta$, the number of equilibria in $W$ at the strength $\alpha$ is $0$ if $\sigma(\alpha-\alpha^\star)<0$ and $2$ if $\sigma(\alpha-\alpha^\star)>0$.

\emph{The two equilibria $\bs_1(\alpha)$ and $\bs_2(\alpha)$ in $W$ are hyperbolic, with $u(\bs_1(\alpha))=k$ and $u(\bs_2(\alpha))=k+1$.}
Fix $k=u(\bs^\star)$. Let $0<|\alpha-\alpha^\star|<\delta$ with $\sigma(\alpha-\alpha^\star)>0$.
The matrix $\mathrm{D}\mathbf{f}_{\alpha^\star}(\bz^\star)$ has $V-1$ eigenvalues.
Since $\bs^\star$ is a fold, exactly one of these eigenvalues is $0$, and the $V-2$ other eigenvalues have a nonzero real part.
Among these $V-2$ eigenvalues, $k$ have a positive real part and the $V-2-k$ remaining ones have a negative real part.
Theorem~\ref{lit:gh341} also gives that the two zeros of $\mathbf{f}_\alpha$ in $N$ are hyperbolic, and that their stable manifolds have dimensions $V-2-k$ and $V-1-k$.
Each of the two zeros $\bz$ of $\mathbf{f}_\alpha$ in $N$ gives an equilibrium $\bs=\frac1V\bone+\bQ\bz$ in $W$.
Since $\bJ_\alpha(\bs)$ has the same eigenvalues as $\mathrm{D}\mathbf{f}_\alpha(\bz)$, the two equilibria in $W$, which we call $\bs_1(\alpha)$ and $\bs_2(\alpha)$, are also hyperbolic.
The dimension of the stable manifold of a hyperbolic equilibrium is the number of its eigenvalues with negative real part, by Theorem~\ref{lit:gh132} (\citealp{guckenheimer83}, Theorem~1.3.2).
Thus one of the two equilibrium, say $\bs_1(\alpha)$, has $V-1-k$ eigenvalues with negative real part, hence $u(\bs_1(\alpha))=k$.
The other one, $\bs_2(\alpha)$, has $V-2-k$ eigenvalues with negative real part, hence $u(\bs_2(\alpha))=k+1$.
\end{proofof}

\begin{proofof}
\textbf{Proof for $\bs^\star$ a Hopf point.}
Let $\bxi$, $\bJ(\alpha)$, $\chi_\alpha$, $\omega$ and $\mu$ be as in the definition of the transversality condition, before Equation~\eqref{eq:crossing}.
By their construction, there is $\delta_0>0$ such that $\bxi(\alpha)$, $\bJ(\alpha)$ and $\mu(\alpha)$ are defined for $|\alpha-\alpha^\star|<\delta_0$.

\emph{Near $\alpha^\star$, the eigenvalues of $\bJ(\alpha)$ other than $\mu(\alpha)$ and $\overline{\mu(\alpha)}$ have a nonzero real part, and $k$ of them have a positive real part.}
The matrix $\bJ(\alpha)$ has real entries, so $\overline{\mu(\alpha)}$ is also a zero of $\chi_\alpha$.
Since $\mu$ is continuous and $\operatorname{Im}\mu(\alpha^\star)=\omega>0$, there is $0<\delta'<\delta_0$ such that $\operatorname{Im}\mu(\alpha)>0$ for $|\alpha-\alpha^\star|<\delta'$.
So, for $|\alpha-\alpha^\star|<\delta'$, $\mu(\alpha)$ and $\overline{\mu(\alpha)}$ are two distinct zeros of $\chi_\alpha$.
Thus we have the following factorization
\begin{equation*}
\chi_\alpha(z)=\big(z-\mu(\alpha)\big)\big(z-\overline{\mu(\alpha)}\big)\,q_\alpha(z)\qquad\text{for }z\in\mathbb{C}\, ,
\end{equation*}
where $q_\alpha$ is a polynomial of degree $V-3$, whose coefficients are continuous in $\alpha$. 
Since the zeros of $\chi_\alpha$ are the eigenvalues of $\bJ(\alpha)$, counted with multiplicity, the zeros of $q_\alpha$ are the $V-3$ eigenvalues of $\bJ(\alpha)$ other than $\mu(\alpha)$ and $\overline{\mu(\alpha)}$.
At $\alpha=\alpha^\star$, none of these $V-3$ eigenvalues has zero real part and $k$ of them have a positive real part, since $\bs^\star$ is a Hopf point and $k=u(\bs^\star)$.
By continuity of $\alpha\mapsto\bJ(\alpha)$, there exists $R>0$ such that every eigenvalue $\lambda$ of $\bJ(\alpha)$ satisfies $|\lambda|<R$ for $|\alpha-\alpha^\star|\leq\delta'/2$.
Let
\begin{equation*}
\mathcal{Z}\defeq\{z\in\mathbb{C}:\ |z|<R\ \text{and}\ \operatorname{Re}z>0\}\, .
\end{equation*}
The polynomial $q_{\alpha^\star}$ has $k$ zeros in $\mathcal{Z}$ and no zero on the boundary of $\mathcal{Z}$.
So, by Theorem~\ref{lit:dieudonne9174} (\citealp{dieudonne69}, 9.17.4), there exists $0<\delta''<\delta'/2$ such that, for $|\alpha-\alpha^\star|<\delta''$, the polynomial $q_\alpha$ has $k$ zeros in $\mathcal{Z}$ and no zero on the boundary of~$\mathcal{Z}$.

Finally, with $|\alpha-\alpha^\star|<\delta''$,
every root $\lambda$ of $q_\alpha$ is an eigenvalue of $\bJ(\alpha)$, thus $|\lambda|<R$.
Among the eigenvalues of $\bJ(\alpha)$ other than $\mu(\alpha)$ and $\overline{\mu(\alpha)}$, the ones with positive real part are then in $\mathcal{Z}$, so there are $k$ of them.
An eigenvalue of $\bJ(\alpha)$ other than $\mu(\alpha)$ and $\overline{\mu(\alpha)}$ with zero real part would be on the boundary of $\mathcal{Z}$, where $q_\alpha$ has no root, so there is no such eigenvalue.

\emph{For $\alpha\neq\alpha^\star$ near $\alpha^\star$, the equilibrium $\bxi(\alpha)$ is hyperbolic, with $u(\bxi(\alpha))=k$ or $u(\bxi(\alpha))=k+2$.}
Since $\mu$ is differentiable at $\alpha^\star$ and $\operatorname{Re}\mu(\alpha^\star)=0$,
\begin{equation*}
\operatorname{Re}\mu(\alpha)=(\alpha-\alpha^\star)\operatorname{Re}\mu'(\alpha^\star)+o(\alpha-\alpha^\star)\qquad\text{as }\alpha\to\alpha^\star\, .
\end{equation*}
By the transversality condition~\eqref{eq:crossing}, $\operatorname{Re}\mu'(\alpha^\star)\neq0$.
So there exists $0<\delta<\delta''$ such that, for $0<|\alpha-\alpha^\star|<\delta$, $\operatorname{Re}\mu(\alpha)\neq0$ has the sign of $(\alpha-\alpha^\star)\operatorname{Re}\mu'(\alpha^\star)$.

Let $0<|\alpha-\alpha^\star|<\delta$.
The eigenvalues of $\bJ(\alpha)=\bJ_\alpha(\bxi(\alpha))$ are $\mu(\alpha)$, $\overline{\mu(\alpha)}$ and the zeros of $q_\alpha$.
As proved previously, the polynomial $q_\alpha$ has $k$ roots with positive real part and no root with zero real part, since $|\alpha-\alpha^\star|<\delta''$.
Moreover, $\operatorname{Re}\mu(\alpha) \neq 0$, since $0<|\alpha-\alpha^\star|<\delta$.
So none of the eigenvalues of $\bJ(\alpha)$ has zero real part, that is, $\bxi(\alpha)$ is hyperbolic.
The eigenvalues with positive real part are the $k$ roots of $q_\alpha$ with positive real part, together with $\mu(\alpha)$ and $\overline{\mu(\alpha)}$ when $\operatorname{Re}\mu(\alpha)>0$.
In other words
\begin{equation*}
u(\bxi(\alpha))=\begin{cases}k&\text{if }(\alpha-\alpha^\star)\operatorname{Re}\mu'(\alpha^\star)<0\, ,\\ k+2&\text{if }(\alpha-\alpha^\star)\operatorname{Re}\mu'(\alpha^\star)>0\, .\end{cases}
\end{equation*}
\end{proofof}

\begin{proofof}
\textbf{Proof for the types of the equilibria.}
Let $\bs$ be a hyperbolic equilibrium at a strength $\alpha$.
None of the $V-1$ eigenvalues of $\bJ_\alpha(\bs)$ has zero real part.
So $u(\bs)=0$ means that all the eigenvalues of $\bJ_\alpha(\bs)$ have a negative real part, and $u(\bs)=V-1$ means that all the eigenvalues of $\bJ_\alpha(\bs)$ have a positive real part.
In other words, the last result of the theorem is just Definition~\ref{def:equilibria}.
\end{proofof}

For a Hopf point, the assumptions of Theorem~\ref{thm:events-full} are those of the Hopf bifurcation theorem \citep{hopf42}, as stated in \citet[Theorem~3.4.2]{guckenheimer83}, and Equation~\eqref{eq:crossing} is its transversality condition.
More precisely, we use only the assumptions of \citet[Theorem~3.4.2]{guckenheimer83}, and not its result.

\section{Technical results}\label{app:lit}

In this section, we prove some technical results, and, for completeness, we restate some of the results from the literature which our proofs use.
We restate here only the more elaborate results from the literature, with the definitions they require.

\subsection{The attention output as a function of the occupation}\label{app:grouping}

The following lemma rewrites the output of the self-attention layer as a function of the occupation, as stated in Section~\ref{sec:setting}.

\begin{lemma}[The attention output is a function of the occupation]\label{lem:grouping}
Let $x_1,\ldots,x_n\in[V]$.  Recall that the attention layer output for the last token $x_n$ (Definition~\ref{def:model}) is
\begin{equation}\label{eq:attention-positions}
\bh_{x_n}\defeq\sum_{i=1}^n\frac{\exp\big(\bw_{x_n}^\top\bW_{QK}\,\bw_{x_i}\big)}{\sum_{j=1}^n\exp\big(\bw_{x_n}^\top\bW_{QK}\,\bw_{x_j}\big)}\;\bW_V\bw_{x_i}\, .
\end{equation}
For a token $a\in[V]$ and an occupation $\bs\in\Dl$, Equation~\eqref{eq:attention} reads
\begin{equation*}
\bh_a(\bs)\defeq\sum_{u=1}^V\frac{\bs_u\exp(\bw_a^\top\bW_{QK}\bw_u)}{\sum_{v} \bs_{v}\exp(\bw_a^\top\bW_{QK}\bw_{v})}\,\bW_V\bw_u\, .
\end{equation*}
Then $\bh_{x_n}=\bh_{x_n}(\bS_n)$, and the next-token
probabilities are $K_{\bS_n}(x_n,\cdot)$, with $K_{\bS_n}$ the sampling kernel of Equation~\eqref{eq:model}.
\end{lemma}

\begin{proof}
Equation~\eqref{eq:attention-positions} can be rewritten as follows
\begin{align*}
\bh_{x_n}
&=\sum_{u=1}^V\frac{n\,(\bS_n)_u\exp\big(\bw_{x_n}^\top\bW_{QK}\bw_u\big)}{\sum_{v=1}^Vn\,(\bS_n)_v\exp\big(\bw_{x_n}^\top\bW_{QK}\bw_v\big)}\,\bW_V\bw_u
&&\text{(grouping by token)}\\
&=\bh_{x_n}(\bS_n)
&&\text{(the factor $n$ cancels)}\, .
\end{align*}
Hence the next-token probabilities are $\softmax(\bW\bh_{x_n})=\softmax\big(\bW\bh_{x_n}(\bS_n)\big)=K_{\bS_n}(x_n,\cdot)$, by Equation~\eqref{eq:model}.
\end{proof}
\begin{remark}[\textbf{Generality}]\label{rem:generality}
The proof of Lemma~\ref{lem:grouping} relies on two facts only.  Attention is the only operation which mixes the
token embeddings $\bw_a$, and, without positional encoding, positions holding the same token contribute the same
term to the attention sum, so that they can be grouped. 
Lemma~\ref{lem:grouping} therefore holds with $\bh_{x_N}(\bs)$ replaced by
$\Psi(\bw_{x_N},\bh^{1}_{x_N}(\bs),\ldots,\bh^{H}_{x_N}(\bs))$, where $\Psi:\Reals^d\times(\Reals^d)^H\to\Reals^d$ is
any map and $\bh^{k}_a(\bs)$ is the attention output of the $k$-th of $H$ heads, given by the expression~\eqref{eq:attention}
with the matrices $\bW_{QK}$ and $\bW_V$ of that head.  Notably, this includes a one-layer transformer with several heads, a residual
connection, a feed-forward block and layer normalization.
\end{remark}

\subsection{Properties of the ODE of a vertex-reinforced random walk}\label{app:benaim97}

\citet{benaim97} proves the following lemma on the ODE of a generalized vertex-reinforced random walk.
We state his result in our setting (Appendix~\ref{app:ode}), where the transition probabilities are given by the kernel $\bK_{\bs}$ and the vector field of the ODE is $\bF(\bs)=\bpi(\bs)-\bs$.

\begin{litlemma}[\citealp{benaim97}, Lemma~3.2(i) and~(ii)]\label{lit:benaim32}
Assume that $\bs\mapsto\bK_{\bs}$ is of class $C^k$ on $\Dl$, with $k\geq1$, and that for each $\bs\in\Dl$ the Markov chain with transition matrix $\bK_{\bs}$ has only one recurrent class.  Then
\begin{itemize}[nosep,leftmargin=2em]
\item[(i)] the vector field $\bF$ is of class $C^k$,
\item[(ii)] a solution of ODE~\eqref{eq:ode} started in $\Dl$ stays in $\Dl$.
\end{itemize}
\end{litlemma}

\subsection{Limit sets of asymptotic pseudotrajectories}\label{app:apt}

Let $(M,d)$ be a metric space and $\Phi=(\Phi_t)_{t\geq0}$ a semiflow on $M$.  For us, $M=\Dl$ with the Euclidean
distance and $\Phi_t=\varphi_t$ is the semiflow of Equation~\eqref{eq:ode} of Appendix~\ref{app:thm-ode}.  
The following definitions are those of \citet{benaim99}.
We gather them all here to make the reading of Theorem~\ref{lit:benaim57} and Lemma~\ref{lit:benaim68} below self-contained.
\begin{itemize}[nosep,leftmargin=1.5em]
\item A continuous map $X:\R_+\to M$ is an \emph{asymptotic pseudotrajectory} of $\Phi$ if, for every $T>0$,
$\lim_{t\to+\infty}\sup_{0\leq h\leq T}d\big(X(t+h),\Phi_h(X(t))\big)=0$.  The map $X$ is \emph{precompact} if its image $X(\R_+)$ has a
compact closure in $M$, which holds for $M=\Dl$.  The \emph{limit set} of $X$ is
$L(X)\defeq\bigcap_{t\geq0}\overline{X([t,+\infty))}$.
\item Let $\delta>0$ and $T>0$.  A \emph{$(\delta,T)$-pseudo-orbit} from $a\in M$ to $b\in M$ is a finite sequence of
partial trajectories $\{\Phi_t(y_i):\ 0\leq t\leq t_i\}$, $i=0,\ldots,k-1$, with $t_i\geq T$, such that $d(y_0,a)<\delta$,
$d(\Phi_{t_j}(y_j),y_{j+1})<\delta$ for $j=0,\ldots,k-1$, and $y_k=b$.  The semiflow is \emph{chain transitive} if, for
all $a,b\in M$ and all $\delta,T>0$, there is a $(\delta,T)$-pseudo-orbit from $a$ to $b$.  A nonempty compact invariant set
$\Lambda\subset M$ is \emph{internally chain transitive} if the restriction of $\Phi$ to $\Lambda$ is chain transitive.
An internally chain transitive set is connected.
\item A set $\Lambda\subset M$ is \emph{positively invariant} if $\Phi_t(\Lambda)\subset\Lambda$ for all $t\geq0$.
\item A set $A\subset M$ is an \emph{attractor} if $A$ is nonempty, compact and invariant, and has a neighborhood $W$ such
that $d(\Phi_t(x),A)\to0$ as $t\to+\infty$ uniformly in $x\in W$.  The \emph{basin} $B(A)$ of an attractor $A$ is the set of the $x\in M$ such
that $d(\Phi_t(x),A)\to0$ as $t\to+\infty$.  The basin $B(A)$ is open and positively invariant.
\end{itemize}

\begin{lit}[\citealp{benaim99}, Theorem~5.7(i)]\label{lit:benaim57}
Let $X$ be a precompact asymptotic pseudotrajectory of $\Phi$.  Then $L(X)$ is internally chain transitive.
\end{lit}
\citet{benaim99} considers an asymptotic pseudotrajectory $X$ of $\Phi$ and defines, for any $T>0$,
\begin{equation*}
d_X(T)=\sup_{k\in\mathbb{N}}d\big(\Phi_T(X(kT)),X(kT+T)\big)\, .
\end{equation*}

\begin{litlemma}[\citealp{benaim99}, Lemma~6.8]\label{lit:benaim68}
Assume $M$ is locally compact.  Let $A\subset M$ be an attractor with basin $B(A)$ and let $K\subset B(A)$ be a nonempty
compact set.  There exist $T>0$, $\delta>0$ depending only on $K$ such that,
if $X$ is an asymptotic pseudotrajectory with $X(0)\in K$ and $d_X(T)<\delta$, then $L(X)\subset A$.
\end{litlemma}

\subsection{Non-convergence to unstable equilibria of the ODE}\label{app-sub:unstable}

One of the first result of this kind is stated in \citet{brandiere96}.
\citet{raimond23} point out inaccuracies in its proof and prove the following version, which is the one we use.
\citet{raimond23} consider a sequence $(X_n)_{n\geq0}$ in $\R^d$ such that
\begin{equation*}
X_{n+1}-X_n=\gamma_{n+1}G_n+c_{n+1}\big(\varepsilon_{n+1}+r_{n+1}\big)\, ,
\end{equation*}
where $(\gamma_n)$ and $(c_n)$ are nonnegative deterministic sequences, $c_n\neq0$ infinitely often and
$\sum_nc_n^2<+\infty$, and $(\varepsilon_n)$, $(r_n)$ and $(G_n)$ are adapted to a filtration $(\F_n)$, with
$\E[\varepsilon_{n+1}\mid\F_n]=0$ and $\E[\|\varepsilon_{n+1}\|_2^2\mid\F_n]<+\infty$.  Let $f:\R^d\to\R^d$ be of class $C^1$
on a convex neighborhood $\mathcal{N}^\star$ of an unstable equilibrium $x^\star$ of $f$, that is, a point such that $f(x^\star)=0$ and $Df(x^\star)$ has an eigenvalue with a positive real part.
Here, we set $G_n=f(X_n)$.  
Let $\mathbf{P}\in\R^{d\times d}$ be an invertible matrix such that $\mathbf{P}^{-1}Df(x^\star)\mathbf{P}=\operatorname{diag}(H^+,H^-)$, where
the eigenvalues of $H^+\in\R^{q\times q}$ have a positive real part and those of $H^-\in\R^{(d-q)\times(d-q)}$ a nonpositive real part.
We introduce $\varepsilon_n^+\in\R^q$ and $\varepsilon_n^-\in\R^{d-q}$ such that
\begin{equation*}
\mathbf{P}^{-1}\varepsilon_n=\begin{pmatrix}\varepsilon_n^+\\ \varepsilon_n^-\end{pmatrix}\, .
\end{equation*}
For $\nu\in(0,1]$, the map $f$ is of class $C^{1+\nu}$ on $\mathcal{N}^\star$ if it is of class $C^1$ on $\mathcal{N}^\star$ and its differential $Df$ is H\"older continuous with exponent $\nu$ on $\mathcal{N}^\star$.

\begin{lit}[\citealp{raimond23}, Theorem~2.2.4]\label{lit:rt}
Let $\Gamma$ be an event and $x^\star \in \R^d$ be an unstable equilibrium.  Suppose that for some $a>2$, almost surely on $\Gamma$,
\begin{equation}\label{eq:rt-noise}
0<\liminf_n\E\big[\|\varepsilon^+_n\|_2^2\mid\F_{n-1}\big]\qquad\text{and}\qquad\limsup_n\E\big[\|\varepsilon_n\|_2^a\mid\F_{n-1}\big]<+\infty\, ,
\end{equation}
\begin{equation}\label{eq:rt-rem}
\sum_n\|r_n\|_2^2<+\infty\, .
\end{equation}
Set $\alpha(t)\defeq(\sum_{n>t}c_n^2)^{1/2}$ and suppose that one of the two following conditions is satisfied:
(i) $Df(x^\star)$ has only eigenvalues with a positive real part; (ii) $\sum_{n>t}\gamma_n^2=O(\alpha(t))$, and there
is $\nu\in(0,1]$ such that $f$ is of class $C^{1+\nu}$ on $\mathcal{N}^\star$ and
$\sum_{n>t}c_n^{1+\nu}\|\varepsilon_n^-\|_2^{1+\nu}=o(\alpha(t))$ on $\Gamma\cap\{\lim_nX_n=x^\star\}$.  Then
$\P(\Gamma\cap\{\lim_nX_n=x^\star\})=0$.
\end{lit}

The following corollary applies Theorem~\ref{lit:rt} to our setting, where the steps are $\gamma_n = c_n =1/n$ and the noise $\varepsilon_n$ is bounded.
\begin{corollary}[Non-convergence to an unstable equilibrium]\label{lem:nonconv}
Let $\bz^\star\in\R^p$ and let $\bh:\R^p\to\R^p$ be of class $C^2$ on a neighborhood of $\bz^\star$.
Assume that $\bh(\bz^\star)=\mathbf{0}$ and that the Jacobian of $\bh$ at $\bz^\star$ has an eigenvalue with positive real part.
Let $n_0\geq0$ be an integer, and let $(\bz_n)_{n\geq n_0}$, $(\bd_n)_{n\geq n_0+1}$ and $(\br_n)_{n\geq n_0+1}$ be random vectors of $\R^p$ such that $\bz_n$, $\bd_n$ and $\br_n$ are $\F_n$-measurable for a filtration $(\F_n)$.
Let $B,C,c_0>0$ be such that
\begin{equation*}
\text{for all }n\geq n_0\, ,\qquad\bz_{n+1}=\bz_n+\gamma_{n+1}\big(\bh(\bz_n)+\bd_{n+1}+\br_{n+1}\big)\, ,
\end{equation*}
where $\gamma_n=1/n$, $\|\bd_{n+1}\|_2\leq B$, $\E[\bd_{n+1}\mid\F_n]=\mathbf{0}$, $\E[(\bv^\top\bd_{n+1})^2\mid\F_n]\geq c_0\|\bv\|_2^2$ for all $\bv\in\R^p$, and
${\|\br_{n+1}\|_2\leq C\gamma_{n+1}}$.  Then $\P(\bz_n\to\bz^\star)=0$.
\end{corollary}
\begin{proof}
We apply Theorem~\ref{lit:rt} to the sequence $(\bz_n)_{n\geq n_0}$, with $d=p$, $c_n=\gamma_n=1/n$, $\varepsilon_n=\bd_n$, $r_n=\br_n$, $f=\bh$ and $x^\star=\bz^\star$, and with the whole probability space as the event $\Gamma$.
The assumptions of Corollary~\ref{lem:nonconv} already satisfy three hypotheses of Theorem~\ref{lit:rt}, which are $\sum_n\gamma_n^2<+\infty$, $\E[\bd_{n+1}\mid\F_n]=\mathbf{0}$ and $\|\bd_{n+1}\|_2\leq B$.
It remains to prove three hypotheses, which are Equation~\eqref{eq:rt-noise}, Equation~\eqref{eq:rt-rem} and condition~(ii) of Theorem~\ref{lit:rt}.
With the matrix $\mathbf{P}$ and the integer $q$ defined before Theorem~\ref{lit:rt}, let $\mathbf{R}_+\in\R^{q\times p}$ be the matrix made of the first $q$ rows of $\mathbf{P}^{-1}$, and $\mathbf{R}_-\in\R^{(p-q)\times p}$ be made of the remaining $p-q$ rows, so that $\varepsilon_n^+=\mathbf{R}_+\bd_n$ and $\varepsilon_n^-=\mathbf{R}_-\bd_n$.

\emph{Proving first bound of Equation~\eqref{eq:rt-noise}.}
Let $\bw_1^\top,\dots,\bw_q^\top$ be the rows of $\mathbf{R}_+$, with $\bw_1,\dots,\bw_q\in\R^p$, so that the $i$th coordinate of $\mathbf{R}_+\bd_{n+1}$ is $\bw_i^\top\bd_{n+1}$.
By the assumption of Corollary~\ref{lem:nonconv} on $\E[(\bv^\top\bd_{n+1})^2\mid\F_n]$, applied with $\bv=\bw_i$, we get, for all $n\geq n_0$,
\begin{equation*}
\E\big[\|\mathbf{R}_+\bd_{n+1}\|_2^2\mid\F_n\big]=\sum_{i=1}^q\E\big[\big(\bw_i^\top\bd_{n+1}\big)^2\mid\F_n\big]\geq c_0\sum_{i=1}^q\|\bw_i\|_2^2\, .
\end{equation*}
We have $q\geq1$, since $D\bh(\bz^\star)$ has an eigenvalue with a positive real part.
The vectors $\bw_i \neq \mathbf 0$, since the $\bw_i^\top$ are rows of the invertible matrix $\mathbf{P}^{-1}$.
Hence the right-hand side of the above display is positive, and it does not depend on $n$.

\emph{Proving the second bound of Equation~\eqref{eq:rt-noise} and Equation~\eqref{eq:rt-rem}.}
Since $\|\bd_{n+1}\|_2\leq B$ for all $n\geq n_0$ and $\|\br_n\|_2\leq C\gamma_n$ for all $n>n_0$, we get
\begin{equation*}
\E\big[\|\bd_{n+1}\|_2^4\mid\F_n\big]\leq B^4\qquad\text{and}\qquad\sum_{n>n_0}\|\br_n\|_2^2\leq C^2\sum_{n>n_0}\gamma_n^2<+\infty\, .
\end{equation*}

\emph{Condition~(ii) of Theorem~\ref{lit:rt} holds with $\nu=1$.}
Since $\bh$ is of class $C^2$ on a neighborhood of $\bz^\star$, its second differential $D^2\bh$ is continuous at $\bz^\star$.
Hence there exist $M>0$ and an open ball $\mathcal{N}^\star$ centered at $\bz^\star$ such that $\bh$ is of class $C^2$ on $\mathcal{N}^\star$ and $\|D^2\bh(\mathbf{x})\|_{\mathrm{op}}\leq M$ for all $\mathbf{x}\in\mathcal{N}^\star$.
Since the ball $\mathcal{N}^\star$ is convex, the mean value inequality gives, for all $\mathbf{x},\mathbf{y}\in\mathcal{N}^\star$,
\begin{equation*}
\|D\bh(\mathbf{x})-D\bh(\mathbf{y})\|_{\mathrm{op}}\leq M\,\|\mathbf{x}-\mathbf{y}\|_2\, .
\end{equation*}
Hence $\bh$ is of class $C^{1+\nu}$ on $\mathcal{N}^\star$ with $\nu=1$.
By the definition of $\alpha(t)$, we have $\alpha(t)^2=\sum_{n>t}\gamma_n^2$.
Since $\sum_n\gamma_n^2<+\infty$, we have $\alpha(t)\to0$ as $t\to+\infty$, so that $\alpha(t)^2=o(\alpha(t))$.
Hence the first sum of condition~(ii) of Theorem~\ref{lit:rt} satisfies $\sum_{n>t}\gamma_n^2=\alpha(t)^2=O(\alpha(t))$.
Since $\|\bd_n\|_2\leq B$ for all $n>n_0$, the second sum of condition~(ii) satisfies, for all $t\geq n_0$,
\begin{equation*}
\sum_{n>t}\gamma_n^2\,\|\mathbf{R}_-\bd_n\|_2^2\leq\|\mathbf{R}_-\|_{\mathrm{op}}^2B^2\,\alpha(t)^2=o(\alpha(t))\, .
\end{equation*}

All the assumptions of Theorem~\ref{lit:rt} hold, and it gives $\P(\bz_n\to\bz^\star)=0$.
\end{proof}

\subsection{Existence, extension, analyticity and stability of ODE solutions}

\citet{teschl12} considers the initial value problem
\begin{equation}\label{eq:teschl-ivp}
\dot x=f(t,x)\, ,\qquad x(t_0)=x_0\, ,
\end{equation}
where $f:U\to\R^n$ is continuous, $U$ is an open subset of $\R^{n+1}$ and $(t_0,x_0)\in U$.
The first result is the Cauchy--Lipschitz (or Picard--Lindel\"of) theorem.

\begin{lit}[\citealp{teschl12}, Theorem~2.2]\label{lit:teschl22}
If $f$ is locally Lipschitz continuous in its second argument, uniformly with respect to the first, then the initial value problem~\eqref{eq:teschl-ivp} has a unique local solution, of class $C^1$ on some interval around $t_0$.
\end{lit}

The second result extends a solution to the ODE which stays in a compact set.

\begin{litcorollary}[\citealp{teschl12}, Corollary~2.15]\label{lit:teschl215}
Let $\phi$ be a solution of the initial value problem~\eqref{eq:teschl-ivp} defined on an interval $(t_-,t_+)$.
Suppose that there is a compact set $C$ with $[t_0,t_+]\times C\subset U$ such that $\phi(t_m)\in C$ for a sequence $t_m\in[t_0,t_+)$ which converges to $t_+$.
Then $\phi$ extends to the interval $(t_-,t_++\varepsilon)$ for some $\varepsilon>0$.
In particular, if there is such a compact set $C$ for every $t_+>t_0$, then the solution exists for all $t>t_0$.
\end{litcorollary}

The third result gives an analytic solution when $f$ is analytic.

\begin{lit}[\citealp{teschl12}, Theorem~4.1]\label{lit:teschl41}
Let $\Omega=\{(z,w)\in\mathbb{C}\times\mathbb{C}^n:\ |z-z_0|<\varepsilon,\ |w-w_0|<\delta\}$ and suppose that
$f:\Omega\to\mathbb{C}^n$ is analytic and bounded.  Then the initial value problem $w'=f(z,w)$, $w(z_0)=w_0$, has a unique
analytic solution defined in the disc $\{z:\ |z-z_0|<\varepsilon_0\}$, where $\varepsilon_0=\min(\varepsilon,\delta/M)$ and
$M=\sup_\Omega|f|$.
\end{lit}

Let $t\mapsto\phi(t,x)$ be the solution of $\dot x=f(x)$ whose value at $t=0$ is $x$.
A fixed point $x_0$ of $\dot x=f(x)$ is \emph{exponentially stable} if there are constants $\alpha,\delta,C>0$ such that $|\phi(t,x)-x_0|\leq Ce^{-\alpha t}|x-x_0|$ for all $t\geq0$ and all $x$ such that $|x-x_0|\leq\delta$.

\begin{lit}[\citealp{teschl12}, Theorem~6.10]\label{lit:teschl610}
Suppose $f\in C^1$ has a fixed point $x_0$ and suppose that all eigenvalues of the Jacobian matrix at $x_0$ have negative
real part.  Then $x_0$ is exponentially stable.
\end{lit}

\subsection{Analyticity of ODE solutions in a parameter and zeros of analytic functions}\label{app:dieudonne}

Let $K$ be $\R$ or $\mathbb{C}$, let $E$ and $G$ be Banach spaces over $K$, and let $I\subset K$, $H\subset E$ and $P\subset G$ be open subsets.
Let $f:I\times H\times P\to E$ and $(t_0,x_0,z_0)\in I\times H\times P$.
\citet{dieudonne69} considers the differential equation $\dot x=f(t,x,z)$, where $t\in I$ is the time, $x\in H$ the unknown and $z\in P$ a parameter.
Let $J_1\subset I$ and $T_1\subset P$ be open balls of centers $t_0$ and $z_0$ such that, for every $z\in T_1$, there is a solution $t\mapsto u(t,z)$ of this equation defined in $J_1$ and such that $u(t_0,z)=x_0$.
A mapping of an open subset of $K^p$ into a Banach space is \emph{analytic} if, near every point, it is the sum of an absolutely summable power series.

\begin{lit}[\citealp{dieudonne69}, 10.7.5]\label{lit:dieudonne1075}
Suppose that $E$ and $G$ are finite dimensional and that $f$ is analytic in $I\times H\times P$.
Then, for every open ball $J$ of center $t_0$ such that $\bar J\subset J_1$, there is an open ball $T\subset T_1$ of center $z_0$ such that $u$ is analytic in $J\times T$.
\end{lit}

Let $g$ be a complex valued function which is analytic near a point $a\in\mathbb{C}$ and is not identically zero near $a$.
The point $a$ is a \emph{zero of order} $m\geq1$ of $g$ if, in the power series $\sum_{n\geq0}c_n(z-a)^n$ of $g$ at $a$, the smallest integer $n$ such that $c_n\neq0$ is $m$.
For a polynomial, the order of a zero is its multiplicity as a root.
The \emph{frontier/boundary} of a set $B\subset\mathbb{C}$ is the set $\overline{B}\cap\overline{\mathbb{C}\setminus B}$, where the bar denotes the closure in $\mathbb{C}$.

\begin{lit}[\citealp{dieudonne69}, 9.17.4]\label{lit:dieudonne9174}
Let $A$ be an open subset of $\mathbb{C}$, let $F$ be a metric space, and let $f$ be a continuous complex valued function on $A\times F$ such that, for every $\alpha\in F$, the function $z\mapsto f(z,\alpha)$ is analytic in $A$.
Let $B$ be an open subset of $A$ whose closure in $\mathbb{C}$ is compact and contained in $A$, and let $\alpha_0\in F$ be such that no zero of $z\mapsto f(z,\alpha_0)$ is on the frontier of $B$.
Then there is a neighbourhood $W$ of $\alpha_0$ in $F$ such that, for every $\alpha\in W$,
\begin{itemize}[nosep,leftmargin=2.4em]
\item[\textup{(1)}] the function $z\mapsto f(z,\alpha)$ has no zero on the frontier of $B$,
\item[\textup{(2)}] the sum of the orders of the zeros of $z\mapsto f(z,\alpha)$ in $B$ does not depend on $\alpha$.
\end{itemize}
\end{lit}

\subsection{Fibers of a definable set}\label{app:vdd}

\citet{vandendries98} works with a fixed but arbitrary o-minimal structure on an ordered set $R$, and a set which belongs to this structure is called \emph{definable}.
For a definable set $S\subseteq R^m\times R^n$ and $a\in R^m$, the \emph{fiber} of $S$ at $a$ is the set $S_a\defeq\{x\in R^n:\ (a,x)\in S\}$.
The \emph{cells} of $R^n$ are defined by induction on $n$, and we do not give this definition here, as we only use the cells of $R$, which are the one-element sets $\{r\}\subseteq R$ and the open intervals $(a,b)\subseteq R$, where $a$ may be $-\infty$ and $b$ may be $+\infty$.

\begin{litcorollary}[\citealp{vandendries98}, Chapter~3, 3.6]\label{lit:vdd36}
Let $S\subseteq R^m\times R^n$ be a definable set.
There exists $M_S\in\mathbb{N}$ such that, for every $a\in R^m$, the fiber $S_a$ has a partition into at most $M_S$ cells.
\end{litcorollary}

\begin{litcorollary}[\citealp{vandendries98}, Chapter~3, 3.7]\label{lit:vdd37}
Let $S\subseteq R^m\times R^n$ be a definable set.
There exists $M_S\in\mathbb{N}$ such that, for every $a\in R^m$, the fiber $S_a$ has at most $M_S$ isolated points.
In particular, every finite fiber $S_a$ has at most $M_S$ elements.
\end{litcorollary}

\subsection{Stable manifold and saddle-node bifurcation of an ODE equilibrium}\label{app:gh}

\citet{guckenheimer83} consider a system $\dot x=f(x)$ in $\R^n$ with $f$ smooth, and a system $\dot x=f_\mu(x)$ which depends on a parameter $\mu\in\R$.
For \citet{guckenheimer83}, smooth generally means $C^\infty$.
An \emph{equilibrium} of $\dot x=f(x)$, which they also call a fixed point, is a point $\bar x$ such that $f(\bar x)=0$.
An equilibrium $\bar x$ is \emph{hyperbolic} if the matrix $Df(\bar x)$ has no eigenvalue with zero real part.
A subset $M$ of $\R^n$ is a \emph{manifold of dimension $k$} if each $x\in M$ has a neighbourhood $U$ in $M$ for which there is a smooth invertible mapping $\phi:\R^k\to U$ with a smooth inverse.
The \emph{local stable manifold} of $\bar x$ is the set of the points $x$ of a neighbourhood $U$ of $\bar x$ such that the solution started at $x$ stays in $U$ at all positive times and converges to $\bar x$.
The \emph{stable manifold} of $\bar x$ is the union of the images of the local stable manifold by the flow at the negative times.
Let $A$ be a real $n\times n$ matrix.
A \emph{generalized eigenvector} of $A$ for an eigenvalue $\lambda$ is a nonzero vector $v\in\mathbb{C}^n$ such that $(A-\lambda\bI)^jv=0$ for some integer $j\geq1$.
The \emph{stable subspace} $E^s$ of the linear system $\dot\xi=A\xi$, with $\xi\in\R^n$, is the subspace of $\R^n$ spanned by the real parts and the imaginary parts of the generalized eigenvectors of $A$ for the eigenvalues with a negative real part.
The dimension $n_s$ of $E^s$ is the number of these eigenvalues, counted with multiplicity.

\begin{lit}[\citealp{guckenheimer83}, Theorem~1.3.2, for the stable manifold]\label{lit:gh132}
Suppose that $\dot x=f(x)$ has a hyperbolic fixed point $\bar x$.
Then $\bar x$ has a local stable manifold, whose dimension is the dimension $n_s$ of the stable subspace $E^s$ of the linearized system $\dot\xi=Df(\bar x)\xi$.
\end{lit}

For an $n\times n$ matrix $A$ with the eigenvalue $0$, a right eigenvector is a nonzero vector $v\in\R^n$ such that $Av=0$, and a left eigenvector is a nonzero linear form $w$ on $\R^n$ such that $w(Ay)=0$ for every $y\in\R^n$.

\begin{lit}[\citealp{guckenheimer83}, Theorem~3.4.1, without its last sentence]\label{lit:gh341}
Let $\dot x=f_\mu(x)$ be a system of differential equations in $\R^n$ which depends on the single parameter $\mu$.
Assume that, at $\mu=\mu_0$, the system has an equilibrium $p$ which satisfies the three hypotheses below.
\begin{itemize}[nosep,leftmargin=3.8em]
\item[\textup{(H1)}] The matrix $D_xf_{\mu_0}(p)$ has the simple eigenvalue $0$, with a right eigenvector $v$ and a left eigenvector $w$.
Counted with multiplicity, this matrix has $k$ eigenvalues with negative real part and $n-k-1$ eigenvalues with positive real part.
\item[\textup{(H2)}] $w\big((\partial f_\mu/\partial\mu)(p,\mu_0)\big)\neq0$.
\item[\textup{(H3)}] $w\big(D_x^2f_{\mu_0}(p)(v,v)\big)\neq0$.
\end{itemize}
Then a smooth curve of equilibria in $\R^n\times\R$ passes through $(p,\mu_0)$, and this curve is tangent to the hyperplane $\R^n\times\{\mu_0\}$.
According to the signs of the two numbers of \textup{(H2)} and \textup{(H3)}, either there is no equilibrium near $(p,\mu_0)$ when $\mu<\mu_0$ and there are two equilibria near $(p,\mu_0)$ for each $\mu>\mu_0$, or the same holds with $\mu<\mu_0$ and $\mu>\mu_0$ exchanged.
The two equilibria near $(p,\mu_0)$ are hyperbolic, and their stable manifolds have dimensions $k$ and $k+1$.
\end{lit}
The wording \emph{near} in the theorem above means that, for every neighbourhood $O$ of $p$, there are $\sigma\in\{-1,+1\}$, $\delta>0$ and a neighbourhood $N\subset O$ of $p$ such that, for $0<|\mu-\mu_0|<\delta$, the number of equilibria in $N$ at the parameter $\mu$ is $0$ if $\sigma(\mu-\mu_0)<0$ and $2$ if $\sigma(\mu-\mu_0)>0$.
\citet{guckenheimer83} refer to \citet{sotomayor73} for this theorem.

\subsection{A maximal inequality for the martingales in a Hilbert space}\label{app:pinelis}

\citet{pinelis94} considers a separable Banach space $(\mathcal{X},\|\cdot\|)$ and the sequences $f=(f_j)_{j\geq0}$ of Bochner-integrable random vectors in $\mathcal{X}$ with $f_0\equiv0$, adapted to a filtration $(\mathcal{F}_j)_{j\geq0}$.
The class of these sequences which are martingales is denoted by $\mathcal{M}(\mathcal{X})$.
For such a sequence, $f^\star\defeq\sup\{\|f_j\|:\ j=0,1,\ldots\}$, $d_0\equiv0$ and $d_j\defeq f_j-f_{j-1}$ for $j\geq1$, and $\|d_j\|_{\mathrm{ess}}$ is the essential supremum defined as $\inf\{c\geq0:\ \|d_j\|\leq c\text{ almost surely}\}$.
We write $\|d_j\|_{\mathrm{ess}}$ for the $L^\infty$ norm of the random variable $\|d_j\|$, denoted by $\|d_j\|_\infty$ in \citet{pinelis94}.
The space $\mathcal{X}$ is \emph{$(2,D)$-smooth}, for some $D>0$, if
\begin{equation}\label{eq:pinelis-smooth}
\|x+y\|^2+\|x-y\|^2\leq2\|x\|^2+2D^2\|y\|^2\qquad\text{for all }x,y\in\mathcal{X}\, .
\end{equation}

\begin{lit}[\citealp{pinelis94}, Theorem~3.5]\label{lit:pinelis35}
Suppose that $f\in\mathcal{M}(\mathcal{X})$, $\mathcal{X}$ is a $(2,D)$-smooth separable Banach space, and $\sum_{j=1}^\infty\|d_j\|_{\mathrm{ess}}^2\leq b_\star^2$ for some $b_\star>0$.  Then, for all $r\geq0$,
\begin{equation*}
\P(f^\star\geq r)\leq2\exp\Big(-\frac{r^2}{2D^2b_\star^2}\Big)\, .
\end{equation*}
\end{lit}

The space $\R^V$ with the Euclidean norm $\|\cdot\|_2$ is $(2,1)$-smooth, since Equation~\eqref{eq:pinelis-smooth} with $D=1$ is the parallelogram identity of this norm.
With the norm $\|\cdot\|_1$, the space $\R^V$ is not $(2,D)$-smooth for any $D>0$ when $V\geq2$, since Equation~\eqref{eq:pinelis-smooth} at $x=\be_1$ and $y= t\,\be_2$ is the inequality $2(1+t)^2\leq2+2D^2t^2$, which fails for small $t>0$.

\subsection{A discrete Gr\"onwall lemma}

Our proofs use the following form of the discrete Gr\"onwall lemma.

\begin{lemma}[Discrete Gr\"onwall lemma]\label{lit:gronwall}
Let $n\leq m$ be integers and $A\geq0$.
Consider nonnegative numbers $(b_k)_{n\leq k<m}$ and real numbers $(a_j)_{n\leq j\leq m}$ such that
\begin{equation}\label{eq:gronwall-hyp}
a_j\leq A+\sum_{k=n}^{j-1}b_ka_k\qquad\text{for }n\leq j\leq m\, .
\end{equation}
Then, for $n\leq j\leq m$,
\begin{equation}\label{eq:gronwall-concl}
a_j\leq A\prod_{k=n}^{j-1}(1+b_k)\leq A\exp\Big(\sum_{k=n}^{j-1}b_k\Big)\, .
\end{equation}
\end{lemma}
\begin{proof}
Let $P_j\defeq\prod_{k=n}^{j-1}(1+b_k)$ for $n\leq j\leq m$, so that $P_n=1$ and $P_{k+1}-P_k=b_kP_k$.  We prove by
induction on $j$ that $a_j\leq AP_j$.  For $j=n$, Equation~\eqref{eq:gronwall-hyp} gives $a_n\leq A=AP_n$.  If $a_k\leq AP_k$
for all $n\leq k<j$, then
\begin{align*}
a_j&\leq A+\sum_{k=n}^{j-1}b_kAP_k &&\text{(by Equation~\eqref{eq:gronwall-hyp}, the induction hypothesis and $b_k\geq0$)}\\
&=A\Big(1+\sum_{k=n}^{j-1}(P_{k+1}-P_k)\Big) &&\text{(since $P_{k+1}-P_k=b_kP_k$)}\\
&=AP_j &&\text{(telescoping sum and $P_n=1$)}\, .
\end{align*}
The second inequality of~\eqref{eq:gronwall-concl} follows from $1+b_k\leq e^{b_k}$ and $A\geq0$.
\end{proof}

\subsection{A contraction of the simplex}

We prove that a contraction $\mathbf{G}$ of the simplex $\Dl$ has a unique fixed point, to which every solution of the ODE $\dot\bs=\mathbf{G}(\bs)-\bs$ converges, and we bound the eigenvalues of the differential of $\mathbf{G}$ at this fixed point.
This result is a well-known fact in analysis.
Recall that $\T=\{\bz\in\R^V:\ \bone^\top\bz=0\}$ is the tangent space of $\Dl$.

\begin{lemma}[A contraction of the simplex has one fixed point]\label{lem:contraction}
Let $\mathbf{G}:\Dl\to\Dl$ and $\kappa\in[0,1)$ such that, for all $\bs,\bs'\in\Dl$,
\begin{equation*}
\|\mathbf{G}(\bs)-\mathbf{G}(\bs')\|_1\leq\kappa\,\|\bs-\bs'\|_1\, .
\end{equation*}
Then $\mathbf{G}$ has a unique fixed point $\bx\in\Dl$.
Moreover, if $\bs:[0,+\infty)\to\Dl$ is a solution of the ODE $\dot\bs=\mathbf{G}(\bs)-\bs$, then
\begin{equation}\label{eq:contraction-decay}
\|\bs(t)-\bx\|_1\leq e^{-(1-\kappa)t}\,\|\bs(0)-\bx\|_1\qquad\text{for all }t\geq0\, .
\end{equation}
Assume moreover that $\bx_a>0$ for all $a\in[V]$, and that $\mathbf{G}$ is the restriction to $\Dl$ of a map $\widetilde{\mathbf{G}}$ which is defined on an open set of $\R^V$ containing $\Dl$ and differentiable at $\bx$.
Then, for all $\mathbf{y}\in\T$,
\begin{equation*}
\mathrm{D}\widetilde{\mathbf{G}}(\bx)\,\mathbf{y}\in\T\qquad\text{and}\qquad\|\mathrm{D}\widetilde{\mathbf{G}}(\bx)\,\mathbf{y}\|_1\leq\kappa\,\|\mathbf{y}\|_1\, ,
\end{equation*}
so that every eigenvalue $\lambda$ of the restriction of $\mathrm{D}\widetilde{\mathbf{G}}(\bx)$ to $\T$ satisfies $|\lambda|\leq\kappa$.
\end{lemma}

\begin{proof}
\emph{Unique fixed point of $\mathbf{G}$.}
The map $\mathbf{G}$ has a unique fixed point $\bx\in\Dl$ by a straightforward application of the Banach fixed point theorem (\citealp{teschl12}, Theorem~2.1).

\emph{Every solution of the ODE converges to $\bx$.}
Let $\bs:[0,+\infty)\to\Dl$ be a solution to the ODE $\dot\bs=\mathbf{G}(\bs)-\bs$.
Since $\mathbf{G}(\bx)=\bx$, the ODE gives
\begin{equation*}
\frac{\mathrm{d}}{\mathrm{d}t}\big(e^t(\bs(t)-\bx)\big)=e^t\big(\mathbf{G}(\bs(t))-\mathbf{G}(\bx)\big)\, .
\end{equation*}
Integrating the above display over $[0,t]$, we get
\begin{equation*}
e^t\big(\bs(t)-\bx\big)=\bs(0)-\bx+\int_0^te^u\big(\mathbf{G}(\bs(u))-\mathbf{G}(\bx)\big)\,\mathrm{d}u\, .
\end{equation*}
Taking the $\ell^1$ norm, we get, for all $t\geq0$,
\begin{align*}
e^t\,\|\bs(t)-\bx\|_1&\leq\|\bs(0)-\bx\|_1+\int_0^te^u\,\big\|\mathbf{G}(\bs(u))-\mathbf{G}(\bx)\big\|_1\,\mathrm{d}u \\
&\leq\|\bs(0)-\bx\|_1+\kappa\int_0^te^u\,\|\bs(u)-\bx\|_1\,\mathrm{d}u
&&\text{(since $\mathbf{G}$ is $\kappa$-Lipschitz)}\, .
\end{align*}
Gr\"onwall's inequality (\citealp{teschl12}, Lemma~2.7), applied to the function $t\mapsto e^t\,\|\bs(t)-\bx\|_1$, then gives, for all $t\geq0$,
\begin{equation*}
e^t\,\|\bs(t)-\bx\|_1\leq e^{\kappa t}\,\|\bs(0)-\bx\|_1\, .
\end{equation*}
Multiplying by $e^{-t}$ gives Equation~\eqref{eq:contraction-decay}.

\emph{Bound on eigenvalues of $\mathrm{D}\widetilde{\mathbf{G}}(\bx)$.}
Let $\mathbf{y}\in\T$.
Since $\bone^\top\mathbf{y}=0$ and $\bx_a>0$ for all $a\in[V]$, we have $\bx+h\mathbf{y}\in\Dl$ for every $h \in \R$ close enough to $0$.
Since $\widetilde{\mathbf{G}}=\mathbf{G}$ on $\Dl$ and $\widetilde{\mathbf{G}}$ is differentiable at $\bx$, we get
\begin{equation*}
\mathrm{D}\widetilde{\mathbf{G}}(\bx)\,\mathbf{y}=\lim_{h\to0}\frac{\mathbf{G}(\bx+h\mathbf{y})-\mathbf{G}(\bx)}{h}\, .
\end{equation*}
For $h\neq0$ close enough to $0$, the points $\mathbf{G}(\bx+h\mathbf{y})$ and $\mathbf{G}(\bx)$ lie in $\Dl$, so the quotient in the above display lies in $\T$, and its $\ell^1$ norm is at most $\kappa\,\|\mathbf{y}\|_1$.
Since $\T$ is closed in $\R^V$ and the $\ell^1$ norm is continuous, letting $h\to0$ gives $\mathrm{D}\widetilde{\mathbf{G}}(\bx)\,\mathbf{y}\in\T$ and $\|\mathrm{D}\widetilde{\mathbf{G}}(\bx)\,\mathbf{y}\|_1\leq\kappa\,\|\mathbf{y}\|_1$.
So the restriction of $\mathrm{D}\widetilde{\mathbf{G}}(\bx)$ to $\T$ is a linear map from $\T$ to itself.
Finally, every eigenvalue $\lambda$ of $\mathrm{D}\widetilde{\mathbf{G}}(\bx)|_{\T}$ satisfies (\citealp{dieudonne69}, 11.1.3)
\begin{equation*}
|\lambda|\leq\max_{\mathbf{y}\in\T,\,\|\mathbf{y}\|_1=1}\|\mathrm{D}\widetilde{\mathbf{G}}(\bx)\,\mathbf{y}\|_1\leq\kappa\, .
\end{equation*}
\end{proof}

\end{document}